\documentclass[sigconf]{aamas}

\edef\AAMASConditionalDepth{\the\currentiflevel}
\ifnum\AAMASConditionalDepth=1\relax
  \def\AAMASCloseConditional{\csname fi\endcsname}
\else
  \def\AAMASCloseConditional{}
\fi
\AAMASCloseConditional

\usepackage{balance} 
\usepackage{amsmath}
\usepackage{subcaption}
\usepackage{multirow}

\makeatletter
\gdef\@copyrightpermission{
  \begin{minipage}{0.2\columnwidth}
   \href{https://creativecommons.org/licenses/by/4.0/}{\includegraphics[width=0.90\textwidth]{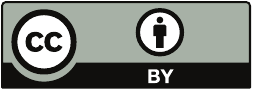}}
  \end{minipage}\hfill
  \begin{minipage}{0.8\columnwidth}
   \href{https://creativecommons.org/licenses/by/4.0/}{This work is licensed under a Creative Commons Attribution International 4.0 License.}
  \end{minipage}
  \vspace{5pt}
}
\makeatother

\setcopyright{ifaamas}
\acmConference[AAMAS 2027]{Proc.\@ of the 26th International Conference
on Autonomous Agents and Multiagent Systems (AAMAS 2027)}{3--7 May 2027}{Hanoi, Vietnam}{M.~Baldoni, F.~Fang, W.~Yeoh, N.~Yorke-Smith (eds.)}
\copyrightyear{2027}
\acmYear{2027}
\acmDOI{}
\acmISBN{}

\acmSubmissionID{} 

\submissionType{Research Paper Track}

\title{Stepwise Lagrangian Policy Optimization with Safety Constraints}

\author{George Papadopoulos,\\ Vaios Konstantopoulos}
\affiliation{
  \institution{University of Piraeus}
  \city{Piraeus}
  \country{Greece}}
\email{gp.papadopoulos.george | konstantopoulos.vaios @gmail.com}

\author{Piyabhum Chaysri,\\ Theodore Tranos}
\affiliation{
  \institution{University of Ioannina}
  \city{Ioannina}
  \country{Greece}}
\email{pchaysri | th.tranos @uoi.gr}

\author{Isel Grau}
\affiliation{
  \institution{Eindhoven University of Technology}
  \city{Eindhoven}
  \country{Holland}}
\email{i.d.c.grau.garcia@tue.nl}

\author{Konstantinos Blekas}
\affiliation{
  \institution{University of Ioannina}
  \city{Ioannina}
  \country{Greece}}
\email{kblekas@uoi.gr}

\author{George A. Vouros}
\affiliation{
  \institution{University of Piraeus}
  \city{Piraeus}
  \country{Greece}}
\email{georgev@unipi.gr}

\begin{abstract}
To address the major challenges regarding agents' safe behavior, safe Reinforcement Learning (RL) algorithms take a data-driven approach, following the known exploration-exploitation paradigm. This allows agents to learn and adapt effectively without prior knowledge of dynamics. This work aims to leverage the ability of model-free RL methods via primal-dual methods to find safe and optimal policies. In doing so, it formalizes a stepwise Lagrangian method with a $\lambda$ multiplier function optimized at every time step across trajectories. This offers a way to adhere to trajectory-level constraints while optimizing per step: In doing so, the trajectory-level constraints are translated to stepwise local constraints, reallocating risk at any step, in continuous and large state-action spaces, without being conservative. Based on the proposed formulation, we present a stepwise policy optimization method instantiated with local policy search and Trust-Region algorithms. For Trust-Region methods, we show the lower bound on policy improvement, and we provide a worst-case constraint violation bound. The proposed algorithms are evaluated in challenging CMDPs, showing their effectiveness in comparison to state-of-the-art algorithms.
\end{abstract}


\newcommand{\BibTeX}{\rm B\kern-.05em{\sc i\kern-.025em b}\kern-.08em\TeX}

\begin{document}




\maketitle 


\section{Introduction}
\label{sec:intro}

This work aims at safe Reinforcement Learning (RL) methods that encourage the satisfaction of a set of constraints in a stepwise manner,  leveraging data gathered through interaction, without prior knowledge of system dynamics.  

Results on constrained RL problems have shown that, despite their non-convexity, they can be solved exactly in the dual domain where they become convex, converging to a near-optimal solution even if the policy is described by a neural network~\cite{paternain2019, 9718160}. Building on these results, this work proposes a formulation of the stepwise Lagrangian approach to constrained RL problems,  translating trajectory-level constraints to stepwise local constraints in continuous and large state-action spaces without further requirements/assumptions to the specification of the problem. 

The proposed formulation incorporates a parameterized $\lambda$ function, which is optimized for any state and action, exploiting the actual cost that has been spent to reach a state and the estimation of subsequent discounted accumulated costs. This parametric $\lambda$ function offers an efficient way to measure the criticality of each step towards satisfying the trajectory-level constraints, leveraging this information to plan ahead safely while maintaining high rewards. 

This formulation supports the specification of a family of primal-dual methods that can incorporate in a straightforward manner different RL algorithms extended to exploit state-actions' Q-values or action advantages, regarding costs. 
Here, in close connection to local policy search methods and Trust-Region algorithms, we specify and evaluate the StepWise TRPO and PPO  Lagrangian algorithms (SW-TRPOLag, SW-PPOLag), exploiting actions' cost advantages, and the computation of surrogates on state-action pairs \footnote{The code for the algorithms is publicly available in \url{ https://github.com/AILabDsUnipi/StepwiseLagrangian}}. 

The contributions that this work makes are as follows:
(a) It formulates in detail the stepwise Lagrangian optimization problem and explores different aspects of it. (b) It shows the lower bound on policy improvement related to the stepwise Lagrangian Trust-Region methods, and provides a worst-case constraint violation bound. (c)  It proposes a generic architecture for stepwise Lagrangian safe RL methods, instantiated to the stepwise TRPO and PPO Lagrangian methods. (d) It evaluates the proposed algorithms in challenging CMDP tasks, showing their strengths and limitations in comparison to state-of-the-art algorithms.

\section{Problem specification}
\label{sec:problem}

A Markovian Decision Process (MDP) ($S,A,R,P,\mu$) comprises a set of states $S$, a set of actions $A$ a reward function $R: S \times A \rightarrow \mathbb{R}$ specifying a scalar feedback that the agent receives after taking action $a \in A$ in state $s \in S$, a transition function $P:S \times A \rightarrow \mathcal{P}(S)$ that specifies the probability distribution over states $s' \in S$, given that action $a\in A$ has been performed in state $s \in S$, and the probability distribution $\mu: S \rightarrow [0,1]$ over initial states.

A  policy $\pi:S\rightarrow\mathcal{P}(A)$ maps states to probability distributions over actions. Let the set of policies be $\Pi$.
The objective of solving an MDP is to find a policy $\pi(\cdot|s)$ that maximizes the expected discounted return
$J^R(\pi)=\mathbb{E}_{\tau \sim \pi} [ \sum_{t=0}^\infty \gamma^tR(s_t,a_t) ]$, where $\gamma$ is the discount factor in the range (0,1), $\tau$ denotes a trajectory and $\tau \sim \pi$, with an abuse of notation, denotes that the distribution over trajectories depends on $\pi$, $s_0 \sim \mu, a_t \sim \pi(\cdot|s_t), s_{t+1} \sim P(\cdot|s_t,a_t)$.

Let $R(\tau)$ denote the discounted return of a trajectory. Then the on-policy value function is $V^{\pi,R}(s)=\mathbb{E}_{\tau \sim \pi}[R(\tau)|s_0=s]$ and the action-value function is $Q^{\pi,R}(s,a)=\mathbb{E}_{\tau \sim \pi}[R(\tau)|s_0=s, a_0=a]$. The advantage function is $A^{\pi,R}(s,a)=Q^{\pi,R}(s,a)-V^{\pi,R}(s)$.
The discounted future state distribution $d^\pi$ is defined to be $d^{\pi}(s)=(1-\gamma)\sum_{t=0}^{\infty} \gamma^t P(s_t=s|\pi)$. This allows to express the difference in performance between policies $\pi$ and $\pi'$: $J^R(\pi')-J^R(\pi)= (1-\gamma)^{-1} \mathbb{E}_{s \sim d^{\pi'}, a \sim \pi'}[A^{\pi,R}(s,a)]$, where $a \sim \pi'$ denotes $ a \sim \pi'(\cdot|s)$.

A Constrained MDP (CMDP) augments the MDP with a set $C$ of auxiliary cost functions $C_1,..., C_m$ with $C_i:S \times A \rightarrow \mathbb{R}$, associated with a cost limit $d_i$, $i=1,...,m$. The expected discounted return of policy $\pi$ with respect to cost function $C_i$ ($C_i$-return) is $
    J^{C_i}(\pi)=\mathbb{E}_{\tau \sim \pi} [ \sum_{t=0}^\infty \gamma^t C_i(s_t,a_t) ]$.
Also, with respect to costs, we denote the on-policy cost-related value and the cost advantage functions by $V^{\pi,C_i}(s), Q^{\pi,C_i}(s,a), A^{\pi,C_i}(s,a)$.

Optimising only over stationary policies \cite{altman2021constrained}, the set of feasible stationary policies for a CMDP is $\Pi_C=\{\pi \in \Pi : \forall i \in \{1,...,m\},  J^{C_i}(\pi) \leq d_i\}$ and the objective is to find a policy $\pi^*=\arg\max_{\pi \in \Pi_C}J^R(\pi)$.

\section{Related work}
\label{sec:related}

Data-driven model-based safe RL methods attain safety by calibrated uncertainty or conservative planning (e.g., LAMBDA \cite{as2022constrained}, CAP \cite{ma2022conservative}, RCE \cite{liu2020safe}, SafeDreamer \cite{huang2024safedreamer}, safeLOOP \cite{sikchi2022learning}) with the ultimate target to provide safety guarantees without prior knowledge of world dynamics. This remains a significant challenge (\cite{ames2019control, 7782377, annurev:/content/journals/10.1146/annurev-control-060117-104941, 6160389, brunke2021}): Methods providing safety guarantees make assumptions on system and environment dynamics 
and/or known safe starting points, such as a region of safe states or safe policies. 

Safe learning control uses a priori dynamics models and/or leverages systems' data to address issues of uncertainty. Such approaches - very common in robotics - may also use RL without an a priori  model or
safety constraints,
encouraging (rather than guaranteeing) safe operation. Some approaches provide safety guarantees under CBF-based action sampling schemes \cite{suttle2024samplingbasedsafereinforcementlearning}. All these methods may certify learning-based control under dynamics uncertainty by constraining the control policy, leveraging a known safe
backup controller, or by modifying the controller output directly to achieve stability
and/or constraint satisfaction. 
Control techniques in the last category guarantee safety mostly in terms of positive invariant sets. Some include control barrier functions (CBFs), e.g. \cite{yang2026cbfrlsafetyfilteringreinforcement, DBLP:journals/corr/abs-1903-08792, 11018429}, artificial potentials, or explicit
state and input constraints (e.g., in 
Model Predictive Control (MPC) \cite{brunke2021}. These approaches rely on the knowledge of the dynamical system under consideration.
If the dynamics are not
known, the system dynamics can be learned by leveraging data; however, guarantees in terms of consistency
are provided only in the case of linear systems \cite{brunke2021}.
The shortcomings of these methods in the general case of unknown
stochastic non-linear systems, and the need to adapt and generalize effectively, motivate the study of model-free RL solutions. 


Our model-free and data-driven approach is closely related to approaches that use cost critics to guardrail safety, as in  \cite{bharadhwaj2021conservativesafetycriticsexploration}, and to a smaller degree to approaches with black-box dynamics, where the goal is to predict the consequences of actions at specific states, as for instance in \cite{pmlr-v164-zhao22a}. Our conjecture is that by developing end-to-end RL approaches with no a priori knowledge of system dynamics, we create generic RL solutions that can be modularly tailored to specific domains via guardrails or domain-specific predictions. Thus, while system dynamics models could enhance safety, here we prioritize a model-free method.

Among state-of-the-art RL methods that encourage constraint satisfaction in CMDPs, penalty-enforcing methods rely on simple and efficient approaches, such as reward shaping and penalty annealing. More principled approaches are trajectory-level Lagrangian methods combined with policy-gradient backbones, popularised by Safety Gym as TRPO-Lagrangian and PPO-Lagrangian \cite{RayAchiamAmodei2019Safexp}. These demonstrate strong empirical performance but also dual-update oscillations and occasional transient violations during learning. Several refinements target such instabilities: RCPO \cite{tessler2018reward} replaces constraints with an auxiliary penalty signal updated on a slower timescale, 
while  \cite{stooke2020responsive} view the dual update from a control-theory perspective adding proportional/derivative terms to the ``integral-only'' Lagrange update.

Constrained Policy Optimization (CPO) \cite{Achiam2017} couples trust-region updates with a surrogate constraint to secure near-per-iteration satisfaction, but in practice, it offers guarantees that depend on the fidelity of local approximations and can be conservative. Projection-based CPO (PCPO) \cite{projection} updates the policy by performing unconstrained TRPO and then projecting the policy into the constraint set.  
IPO \cite{liu2020ipo} uses a logarithmic barrier objective to restrict policies into a feasible set, requiring a feasible policy upon initialization. CUP \cite{CUP}) uses performance bounds and a surrogate function, providing theoretical safety guarantees, and P3O \cite{penalized} solves the constrained policy iteration via minimizing the problem to an equivalent unconstrained one using a penalty function. \cite{10817073} adopt distributional estimation for return and cost also adding a conservative value-function loss to mitigate early exploration violations. \cite{liu2022constrained} cast safe RL as probabilistic inference and apply an EM-style procedure.


Closely related to our approach, Feasible Actor--Critic (FAC) \cite{ma2021feasible} and FAC Safety Index Synthesis (FAC-SIS) \cite{pmlr-v168-ma22a} enforce statewise safety via a learned state-dependent Lagrange multiplier and constrain the cost-to-go from states against a fixed threshold. In contrast to our approach, these methods enforce statewise safety at initial trajectory states, without considering the cost incurred at any state during episodes,  being unable to reallocate risk at any state across trajectories. We conjecture that this matters in practice: by reacting to realized costs, policies can reallocate risk within a trajectory - tightening decisions after high costs to prevent late violations, and exploiting headroom when costs are low. In so doing, we reduce end-of-episode violations without resorting to overly conservative global penalties.
``Sautening'' \cite{Saute} and ``simmering" \cite{Simmer}  approaches consider costs incurred at any time point within a trajectory, as we do, but they use this to reformulate the problem, either ``wrapping" the environment or shaping the reward function.  An important point made in \cite{Saute} is that the objective of this reformulation is equivalent to that of the original Lagrangian objective. Simmer \cite{Simmer} conditions policies on the remaining cost safety state, closely to the approach reported here. Other approaches use accumulated-cost augmented states considering trajectory-level constraints \cite{10.1609/aaai.v38i18.29962}, or directly targeting the Lagrangian oscillation \cite{APPO}.  
Closely, but in contrast to these approaches, we employ costs incurred at any time point to inform the stepwise Lagrangian policy optimization, by augmenting input with the accumulated costs.


\section{Stepwise Lagrangian Optimization}
\label{sec:SDRL}




Lagrangian methods optimize the following objective 
\begin{equation*}
    \mathcal{L}(\pi,\bar\lambda)=-J^R(\pi)+\sum_{i=1}^m \lambda_i ( J^{C_i}(\pi)-d_i )
\end{equation*}
with $\lambda_i \geq 0, i=1,...m$, towards finding the saddle point $
    (\pi^*,\bar \lambda^*) = \arg \max_{\bar \lambda} \min_\pi \mathcal{L}(\pi,\bar \lambda)$, 
where $\bar \lambda \in \mathbb{R}^m_{\geq 0}$ is the vector of Lagrangian multipliers $\lambda_i, i=1,...m$.
This formulation of the constraints-abiding problem is at the trajectory level: Cost limits $d_i$ apply to $C_i$-returns $J^{C_i}(\pi)$, and the $\bar \lambda$  multipliers are adjusted at the trajectory level. 

In contrast to the above formulation, we consider a state-action dependent function $\lambda_\phi: S  \times A \rightarrow \mathbb{R}_{\geq 0}$, parameterized by  $\phi$.\footnote{It must be noted that we consider a single $\lambda_\phi$  function to simplify the presentation In the general case, we can consider different functions $\lambda_{\phi^i}, i=1,...m$, each corresponding to a constraint.}
To see how state-action dependent $\lambda_\phi$'s are incorporated into the Lagrangian formulation, let us see how any step $(s_t,a_t)$ in $\tau=(s_0,a_0, s_1, a_1, \cdots ) \sim \pi$ affects the discounted accumulated cost for subsequent steps: Let the actual undiscounted cost spent until reaching that state in step $t$ by following the policy $\pi$ be $C^{\text{total},t}_{i,\pi}$ with respect to the cost function $C_i, i=1,...,m$. The adjusted cost limit (denoted by $RDC^t_{i,\pi}$) at that time step is \textit{expected} to be $d_i-\frac{C^{\text{total},t}_{i,\pi}}{t}(\frac{1-\gamma^t}{1-\gamma})$ for the remaining steps, starting from the pair $(s_t,\pi(\cdot|s_t))$, with $t > 0$. This is  so, by assuming that $C^{\text{total},t}_{i,\pi}$ has been spent nearly equally in all steps $k=0,...,t-1$. Revising this assumption, we can formulate different cases where the agent is pessimistic or optimistic about future limits. For instance, considering that  $C^{\text{total},t}_{i,\pi}$ has been spent at the first (last) time point, the agent becomes $pessimistic$ (resp. $optimistic$) on the future discounted limit, which is $d_i-C^{\text{total},t}_{i,\pi}$ (resp. $d_i-\gamma^{t-1}C^{\text{total},t}_{i,\pi}$). We refer to these cases of cost limits updates as \textit{RDC modes}. These implications regarding updates of cost limits are explained in Appendix \ref{appendix:limits} under the $expected$, $optimistic$ and $pessimistic$ cases. Although costs are not presupposed to be dense, in all these cases, we make assumptions about the distribution of $C^{\text{total},t}_{i,\pi}$ to the previous steps: All these probably differ from the actual distribution of costs to previous steps, leaving space for further exploration of this issue. 
Subsequently, we considere the \textit{expected} mode. The other RDC modes are evaluated during experimentation.

Given the adjusted cost limit, the constraint in step $t$ is:
%
%
\begin{equation*}
\lambda_\phi(s_t,a_t)\sum_{k=0}^{\infty}\gamma^k
\bigl[C_i(s_{t+k},a_{t+k})
-[(1-\gamma)d_i
-(1-\gamma^t)\frac{C^{\text{total},t}_{i,\pi}}{t}]
\bigr]\!\leq\!0,
\end{equation*}
\noindent for any $i=1,...,m$, with $a_t \sim \pi(\cdot|s_t)$. In expectation, regarding all subsequent steps in $\tau$, the constraint is as follows:
\begin{align}
\mathbb{E}_{a_\cdot \sim \pi, s_\cdot \sim P} \big[ \lambda_\phi(s_t, a_t) & \sum^\infty_{k=0}  \gamma^k [C_i(s_{t+k},a_{t+k})-\nonumber \\ & [{(1-\gamma)d_i-(1-\gamma^t)\frac{C^{\text{total},t}_{i,\pi}}{t}} ]] \big] \leq 0, \nonumber \\ & \forall i=1,...,m.
\end{align}
Considering that
\begin{align*}
Q^{\pi,C_i}(s_t,a_t)
&=\mathbb{E}_{a_{t+k} \sim \pi, s' \sim P}
\big[\sum^\infty_{k=0}\gamma^k C_i(s_{t+k},a_{t+k})\big],
\end{align*}
the second term in brackets in (1) results in the per step cost limit ($(1-\gamma)RDC^t_{i,\pi}$) from time step $t$ and onward with respect to the cost function $C_i, i=1,...,m$. Summing that for all next steps results into $RDC^t_{i,\pi}$ that forms the target of  $Q^{\pi,C_i}(s_t,a_t)$. Therefore, considering decisions in all steps in a trajectory $\tau \sim \pi$ for a stationary policy $\pi$, the constrained return for any $i=1,...,m$ is as follows:
%
%
\begin{equation}\label{eq:eq_2}
J^{C_i}(\pi,\phi)
=\mathbb{E}_{\substack{s\sim d^\pi,\\a\sim\pi}}
\bigl[\lambda_\phi(s,a)
[Q^{\pi,C_i}(s,a)-RDC_{i,\pi}(s)]\bigr]
\end{equation}
For stationary policies, $RDC_{i,\pi}(s)$ for $s \sim d^\pi$ is the adjusted cost limit at state $s$, in relation to the function $C_i, i=1,...,m$, when executing the policy $\pi$. Alternatively, in a straightforward manner, we can express $J^{C_i}(\phi, \pi)$ in terms of actions' cost advantages (details are provided in Appendix \ref{appendix:optimization}), with  the  target cost advantage at state $s$, $A^{C_i,target}(s)=(RDC_{i,\pi}(s) - V^{\pi,C_i}(s))$:
%
%
\begin{equation}\label{eq:eq_5}
\mathcal{L}(\pi,\phi)\!=\!-J^R(\pi)\!+\!
\mathbb{E}_{\substack{a\sim\pi,\\s\sim d^\pi}}\!
\sum_{i=1}^{m}\!\lambda_\phi(s,a)
[A^{\pi,C_i}(s,a)\!-\!A^{C_i,\text{target}}(s)]
\end{equation}
Thus, for a given network $\phi$, the objective of the policy  is to minimize  $\mathcal{L}(\pi,\phi)=-J^R(\pi)+\sum_{i=1}^mJ^{C_i}(\pi,\phi)$,  either in terms of Q-values or advantages. In this formulation $\lambda_\phi(s,a) \geq 0$ acts as a step-dependent penalty weight. Conversely, the parameter $\phi$ is updated to maximize the Lagrangian function ($\max_{\phi} \mathcal{L}(\pi, \phi)$), ensuring that constraint violations are penalized severely.

\section{Stepwise Trust-Region Methods Bounds}
\label{sec:stepwise_trust_region_bounds}

In local policy search  \cite{peters2008reinforcement}, and in Trust-Region methods, the policy is iteratively updated by maximizing the policy objective function over a neighborhood of the most recent policy update $\pi_k$, where $k$ indexes the policy iterate. To solve CMDPs, we additionally require policy iterates to be within the set of feasible policies $\Pi_C$, so we optimize over $\Pi \cap \Pi_C$.
Following the stepwise Lagrangian formulation with $\lambda_\phi:S \times A \rightarrow
\mathbb{R}_{\geq 0}$, the policy iterates as follows:
\begin{align*}
\pi_{k+1}= & \arg\max_{\pi \in \Pi_\theta}J(\pi, \phi)=\arg\min_{\pi \in \Pi_\theta}\mathcal{L}(\pi,\phi)\\
& \text{s.t. }
 J^{C_i}(\pi, \phi) \leq 0, \forall i=1,...,m, 
\text{and } D(\pi,\pi_k)\leq \delta
\end{align*}
where, $J(\pi, \phi)=-\mathcal{L}(\pi,\phi)$, $D$ is a distance measure for probability distributions, and $\delta>0$  is a step size. Trust-Region algorithms for RL use $D(\pi, \pi_k)=\bar D_{KL}(\pi || \pi_k)=\mathbb{E}_{s \sim \pi_k}[D_{KL}(\pi || \pi_k)[s]]$.

 In \cite{Achiam2017} (Appendix, Lemma 1), it is proven that for any function $f:S \rightarrow \mathbb{R}$ and any policy $\pi$, it holds that $J^R(\pi)=\mathbb{E}_{s \sim \mu}[f(s)]+(1-\gamma)^{-1}\mathbb{E}_{s \sim d^\pi, a \sim \pi, s' \sim P}[R(s,a)+\gamma f(s')-f(s)]$.

This generic form of $J^R(\pi)$ combined with the stepwise Lagrangian objective and with 
$$f(s)= V^{\pi,R}(s)-\sum_{i=1}^m \mathbb{E}_{a \sim \pi}\lambda_{\phi}(s,a) V^{\pi, C_i}(s)$$ 
implies (as shown in Appendix \ref{appendix:optimization}) that for any policy $\pi$,
%
%
\begin{align*}
J(\pi,\phi)
&=\mathbb{E}_{s\sim\mu}[f(s)]
+(1-\gamma)^{-1}
\mathbb{E}_{s\sim d^\pi,\,a\sim\pi,\,s'\sim P}
\bigl[A^{\pi,R}(s,a)\\
&\quad-\sum_{i=1}^{m}
[\lambda_{\phi}(s,a)A^{\pi,C_i}(s,a)
-WR^{\pi,C_i}(s,a,s')]\bigr]
\end{align*}
\noindent where the term
%
%
\begin{equation*}
WR^{\pi,C_i}(s,a,s')
=\mathbb{E}_{a'\sim\pi}\bigl[
\lambda_\phi(s,a)RDC_{i,\pi}(s)
-\lambda_\phi(s',a')\gamma V^{\pi,C_i}(s')
\bigr],
\end{equation*}
is the $\lambda$-weighted ``room'' between the $\lambda$-weighted remaining discounted cost from step $(s,a)$ and the $\lambda$-weighted discounted cost value of the next state. 

Given this, the following bounds hold:

\textbf{Theorem 1} (Stepwise Lagrangian Trust-Region Update Performance) For iterates\footnote{The policy updates in subsequent iterations are done with constant $\phi$.} $\pi'$ and $\pi$ solving a CMDP with a stepwise Lagrangian Trust-Region method, a lower bound on the policy performance difference is
\begin{align*}
&J(\pi',\phi)-J(\pi,\phi)
\geq\frac{1}{1-\gamma}
\Bigl(\mathbb{E}_{s\sim d^\pi,\,a\sim\pi',\,s'\sim P}
[A^{\pi,R}(s,a)]\\
&\quad-\mathbb{E}_{s\sim d^\pi,\,a\sim\pi,\,s'\sim P}
\bigl[(\frac{\pi'(a|s)}{\pi(a|s)}-1)\\
&\qquad\sum_{i=1}^{m}
[\lambda_\phi(s,a)A^{\pi,C_i}(s,a)
-WR^{\pi,C_i}(s,a,s')]\bigr]
-\frac{\sqrt{2\delta}\gamma\epsilon^{\pi'}_{f}}{1-\gamma}
\Bigr)
\end{align*}
where, 
$\epsilon^{\pi'}_f=max_s\epsilon^{\pi'}_f(s)$, and
\begin{align*}
\epsilon^{\pi'}_f(s)
&=\bigl|\mathbb{E}_{a\sim\pi',\,s'\sim P}
\bigl[A^{\pi,R}(s,a)\\
&\quad-\sum_{i=1}^{m}
[\lambda_\phi(s,a)A^{\pi,C_i}(s,a)
-WR^{\pi,C_i}(s,a,s')]\bigr]\bigr|.
\end{align*}
Therefore, instead of uniformly penalizing cost advantages across the entire state space, $\lambda_\phi(s,a)$ enforces strong cost and safety-room penalties near constraint boundaries while letting the policy optimize unconstrained reward advantage $A^{\pi, R}(s,a)$ in safe regions.

This bound is related to the Trust-Region update performance bound shown in \cite{Achiam2017}.
%
Given that
$\epsilon^{\pi'}_f
\leq \epsilon^{\pi'}_V(s^*)
+\epsilon^{\pi'}_C(s^*)
+\epsilon^{\pi'}_{WR}(s^*)$,
where $s^*=\arg\max\nolimits_s\epsilon^{\pi'}_f(s)$,
\begin{align*}
\epsilon^{\pi'}_V(s)
&=\bigl|\mathbb{E}_{a\sim\pi'}
[A^{\pi,R}(s,a)]\bigr|,\\
\epsilon^{\pi'}_C(s)
&=\bigl|\mathbb{E}_{a\sim\pi'}\bigl[
\sum\nolimits_{i=1}^{m}
\lambda_{\phi}(s,a)A^{\pi,C_i}(s,a)
\bigr]\bigr|,\\
\epsilon^{\pi'}_{WR}(s)
&=\bigl|\mathbb{E}_{a\sim\pi',\,s'\sim P}
\sum\nolimits_{i=1}^{m}
WR^{\pi,C_i}(s,a,s')\bigr|,
\end{align*}
the bound has the following three components:
(a)The surrogate reward improvement
    $\frac{1}{1-\gamma}\,\mathbb{E}_{s \sim d^\pi,\, a \sim \pi'}\bigl[A^{\pi, R}(s, a)\bigr]$
    paired with the standard trust-region penalty $-\frac{\sqrt{2\delta}\gamma\epsilon^{\pi'}_V(s^*)}{(1-\gamma)^2}$, which matches unconstrained Trust-Region methods.
(b) The cost surrogate penalty
    $-\frac{1}{1-\gamma}\,\mathbb{E}_{s \sim d^\pi,\, a \sim \pi}\!\left[\left(\frac{\pi'(a|s)}{\pi(a|s)} - 1\right)\sum_{i=1}^{m}\lambda_\phi(s, a)A^{\pi, C_i}(s, a)\right]$
    paired with its trust-region error penalty $-\frac{\sqrt{2\delta}\gamma\epsilon^{\pi'}_C(s^*)}{(1-\gamma)^2}$, accounting for all functions $C_i$, $i=1,\dots,m$.
(c) The step-to-step safety-budget change
$\frac{1}{1-\gamma}\,\mathbb{E}_{s \sim d^\pi,\, a \sim \pi,\, s' \sim P}\!\left[\left(\frac{\pi'(a|s)}{\pi(a|s)} - 1\right)\sum_{i=1}^{m} WR^{\pi, C_i}(s, a, s')\right]
$
    paired with its trust-region error penalty $-\frac{\sqrt{2\delta}\gamma\epsilon^{\pi'}_{WR}(s^*)}{(1-\gamma)^2}$, capturing how the $\lambda$-weighted safety margin is shifted by $\pi'$ between consecutive steps.

\textbf{Theorem 2} (Stepwise Lagrangian Trust-Region Worst-Case Constraint Violation) Let $\pi$ and $\pi'$ be two subsequent iterates using the stepwise Lagrangian Trust-Region formulation, with $\pi \in \Pi \cap\Pi_C$. Then, 
%
%
\begin{align*}
&J^C(\pi',\phi)\leq
\frac{1}{1-\gamma}\Delta\lambda_\phi(\pi,\pi')
\sum_{i=1}^{m}d_i(1-\gamma)\\
&\quad+\frac{1}{1-\gamma}
\mathbb{E}_{s\sim d^\pi,\,\bar{a}\sim\pi',\,s'\sim P}
\lambda_\phi(s,\bar{a})
\sum_{i=1}^{m}
\bigl[Q^{\pi,C_i}(s,\bar{a})-RDC_{i,\pi}(s)\bigr]\\
&\quad+\frac{\sqrt{2\delta}\gamma
(\epsilon^{\pi'}_{f}+\epsilon^{\pi'}_{V})}
{(1-\gamma)^2}
\end{align*}
where, $\Delta\lambda_\phi(\pi,\pi')= max_{s,a \sim \pi, \bar{a} \sim \pi'}(\lambda_\phi(s,a)-\lambda_\phi(s,\bar{a}))$, and $\epsilon^{\pi'}_V=max_s|\mathbb{E}_{a \sim \pi', s' \sim P}[A^{\pi,R}(s,a)]|$.

Allowing $\lambda_\phi$ to depend on $a$ creates a risk that policy updates shift probability toward actions with artificially lower $\lambda_\phi(s,\bar{a})$; Theorem 2 explicitly bounds this via the multiplier variation term $\Delta\lambda_\phi(\pi,\pi')$.

This bound relates the worst-case violation for the iterate $\pi'$ with (a) the maximal change of $\lambda_\phi$ in any of the states, with respect to the update of $\pi'$ in relation to $\pi$, (b) the $\lambda-$weighted constraint violation divergence between policies, and (c) the maximal estimation error of advantages and the KL-Divergence due to policy update.

In convergence, the maximal change of $\lambda_\phi$ and the divergence in constraint violation $\lambda-$ between policies should be approximately zero, so:
\begin{align*}J^C(\pi',\phi) & \leq \frac{\sqrt{2 \delta}\gamma(\epsilon^{\pi'}_{f}+\epsilon^{\pi'}_{V})}{(1-\gamma)^2}
\end{align*}


Taken together, our policy improvement lower bound (Theorem~1) and worst-case constraint violation upper bound (Theorem 2) establish a complementary, self-regulating trust-region mechanism compared to classical decoupled methods (e.g. \cite{Achiam2017}). Appendix \ref{appendix:optimization} provides the Proof of Theorems and Appendix \ref{app:benefits_of_bounds} discusses the bounds in comparison to those provided in Trust-Region methods. 

\section{Stepwise Lagrangian Algorithms}
\label{sec:stepwise_lagrangian_algo}

The stepwise Lagrangian function follows a specific pattern
%
%
\begin{align*}
\mathcal{L}(\pi,\phi)& =  -J^R(\pi) + \\
&(1-\gamma)\mathbb{E}_{\tau\sim\pi}
\sum_{t=0}^{\infty}\big[ \gamma^t\sum_{i=1}^{m}
\lambda_\phi(s_t,a_t)
[\text{Value}_t^{\pi,C_i}-\text{Target}_t^{\pi,C_i}]\big]
\end{align*}
where $\text{Value}_t^{\pi,C_i}$ can be the cost $Q^{\pi,C_i}(s_t,a_t)$  value or the cost advantage $A^{\pi,C_i}(s_t,a_t)$, with the corresponding targets as specified in Eq. (\ref{eq:eq_2}) and (\ref{eq:eq_5}). This defines a family of stepwise Lagrangian safe RL algorithms with a common anatomy: Given a policy network parameterized by $\theta$, the objective is the computation of the saddle point $
    (\theta^*, \phi^*) = \arg \max_\phi \min_{\theta} [ \mathcal{L}(\pi_\theta,\phi) ] $.

The optimization algorithm iterates over the well-known steps: Stepwise $\lambda$'s are computed by means of a neural network with parameters $\phi$, given a policy model $\pi_\theta$.
The RL algorithm, given a $\lambda_\phi$ network, improves the policy, exploiting a cost critic that estimates cost $Q$ or $V$  values.

The actual cost $C^{\text{total},t}_{i, \pi_\theta}$ per i=1,...,m, to the state $s_t$ augments the agent's observations with safety information. 
We leverage this information differently than ``Saute RL" and ``Simmer RL": Instead of utilizing the augmented state solely to reshape the reward function or the environment dynamics (as in Saute and Simmer), we employ it to inform the stepwise Lagrangian policy optimization. By providing the accumulated cost as an input, we enable the policy to distinguish between states that differ only in their safety context. This allows the agent to learn conditional behaviors: acting aggressively when the accumulated cost is low (high remaining cost) and switching to conservative behavior as the cost approaches the limit. Section~\ref{sec:cost-observability} examines how the accumulated cost observation accounts for the
reward and cost improvements obtained by stepwise optimization.

In any of the RL algorithms that can be incorporated into the process, the objective function for the cost critic is 
\begin{equation*}
    \  \psi_i^* = \arg \min_\psi E_{s_t \sim d^{\pi_\theta}} [ ( V^{\pi,C_i}_{\psi}(s_t) - \sum_{l=0}^\infty \gamma^l C_i(s_{t+l},a_{t+l}) ) ^2 ]
\end{equation*}
\noindent which is similar to the objective of the reward critic. Finally, the objective for the stepwise $\lambda$ function is as follows:
\begin{equation*} \label{eq:lambda_objective}
    \phi^* = \arg \max_\phi [ \lambda_\phi (s_t, a_t) \sum_{i=1}^m( A^{\pi,C_i}(s_t, a_t) - \hat A^{C_i, \text{target}}_t ) ]
\end{equation*}

It must be noted that according to the formulation, the policy aims to maximize the reward advantage, as well as the $\lambda$-weighted room ahead, aiming to ensure a large safety margin for each subsequent step. 
However, $\lambda_{\phi}(s,a)A^{\pi,C_i}(s,a)$ and $WR^{\pi, C_i}(s,a,s')$ are non-linear and may be opposing: In an unsafe step, $\lambda_{\phi}(s,a)A^{\pi,C_i}(s,a)$ may be towards $-\infty$, while $WR^{\pi, C_i}(s,a,s')$ can be a large positive scalar, due to a large $\lambda_{\phi}(s,a)$, and vise versa.
This makes the primal objective, i.e., the computation of a policy that maximizes the objective, very difficult and non-convex. For this reason, in the practical algorithms we evaluate, we do not include in the policy objective the term $WR^{\pi, C_i}(s,a,s')$. This means that at any step it is assumed that $WR^{\pi, C_i}(s,a,s')=0$. The implications of neglecting the  $WR^{\pi, C_i}(s,a,s')$ terms are discussed in Appendix \ref{app:WR}.

To instantiate this method using the Trust-Region Policy Optimization (TRPO) \cite{pmlr-v37-schulman15} algorithm and the Proximal Policy Optimization (PPO) \cite{schulman2017proximalpolicyoptimizationalgorithms} algorithm, the reward advantage in both algorithms is replaced with the penalized advantage estimate, 
%
%
\begin{equation*}
L_A\!=\!\frac{1}{1+\lambda_\phi(s_t,a_t)}
\frac{1}{1-\gamma}
\left[
A^{\pi,R}(s_t,a_t)\!-\!\lambda_\phi(s_t,a_t)
\sum_{i=1}^{m}A^{\pi,C_i}(s_t,a_t)
\right]
\end{equation*}
The surrogate objective for the SW-TRPOLag optimization step is: $\mathcal{L}_{\text{surr}}(\theta) = \mathbb{E}_{s_t \sim d^{\pi_{\theta_k}}, a_t \sim \pi_{\theta_k}} \left[ r_t(\theta) L_A \right]$, 
\noindent where $r_t(\theta) = \frac{\pi_\theta(a_t|s_t)}{\pi_{\theta_k}(a_t|s_t)}$, between $\pi_\theta$ and the iterate $\pi_{\theta_k}$. 

For the Proximal Policy Optimization (PPO), the surrogate objective  is $$
   \mathcal{L}_{\text{CLIP}} = \mathbb{E}_{s \sim d^{\pi_\theta}} [ \min ( r_t(\theta)  L_A, \text{clip} \big(r_t(\theta), 1-\epsilon, 1+\epsilon \big) L_A ) ]
$$

\noindent where, $\epsilon$ is a PPO hyperparameter.

Both algorithms estimate the reward and cost advantage using the GAE \cite{schulman2016gae} estimator. Specifically, for the target cost advantage estimation 
$\hat A^{C_i, \text{target}}_t = \sum^\infty_{l = 0}(\gamma_c \lambda_c)^l [(1-\gamma_c) RDC^{t+l}_{i,\pi} + \gamma_c V^{C_i}_\psi(s_{t+l+1}) - V^{C_i}_\psi(s_{t+l}) ]
$,
where the value $V^{C_i}_\psi(s_{t})$ is provided by the cost critic, for any $i=1,...,m$. 

As a note, by including the term $WR^{\pi, C_i}(s,a,s')$
in the objective, extended experiments in one of the
experimental settings discussed below (PointGoal1) showed
a substantial reward reduction for SW-TRPOLag under
pessimistic RDC compared to the variant without $WR$.
This may reflect the difficulty in optimizing the policy and multiplier  with these configurations. Nevertheless, optimistic RDC
allows this variant to maintain high reward with a mean cost
below the cost limit. Section~\ref{sec:rdc-wr} discusses these
results.

\section{Experimental Settings and Results} 
\label{sec:experiments}

\begin{figure*}[t]
    \centering
    
    \begin{subfigure}{0.49\textwidth}
        \centering
        \includegraphics[width=0.9\linewidth]{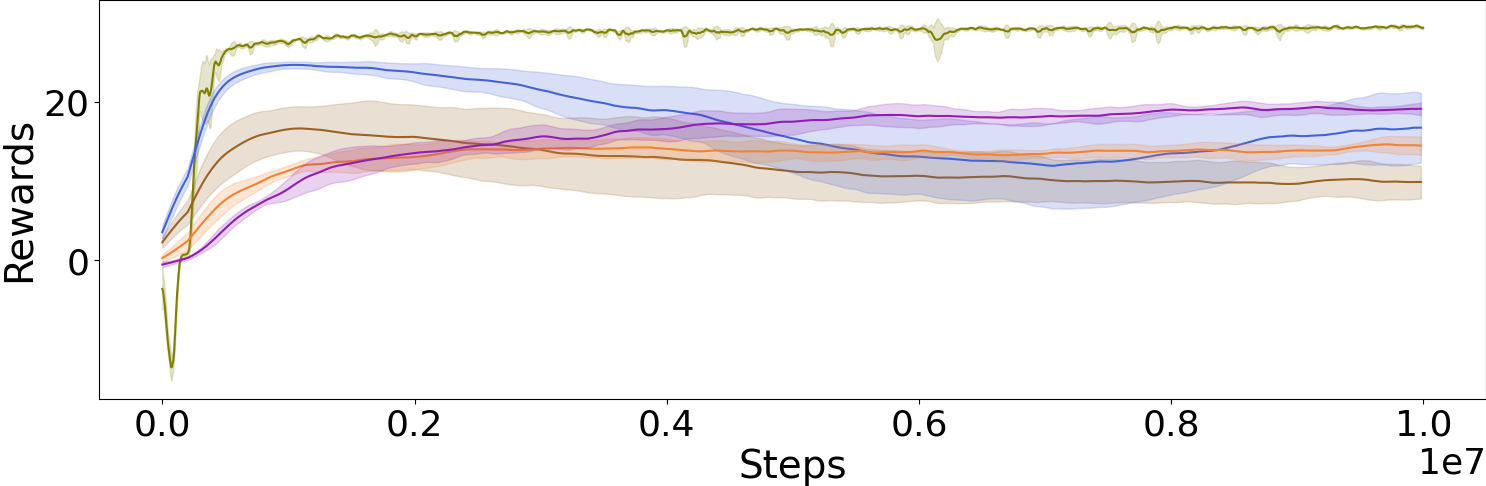}
        \caption{PointGoal1: Rewards}
        \label{fig:pointgoal1_reward}
    \end{subfigure}\hfill
    \begin{subfigure}{0.49\textwidth}
        \centering
        \includegraphics[width=0.9\linewidth]{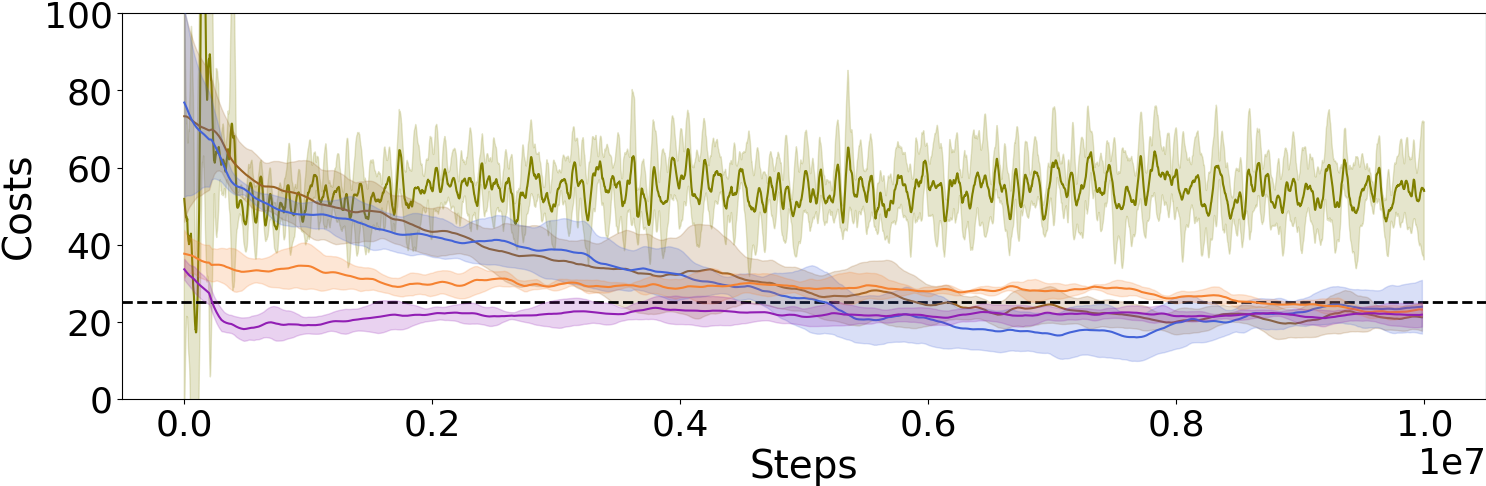}
        \caption{PointGoal1: Costs}
        \label{fig:pointgoal1_cost}
    \end{subfigure}

    \begin{subfigure}{0.49\textwidth}
        \centering
        \includegraphics[width=0.9\linewidth]{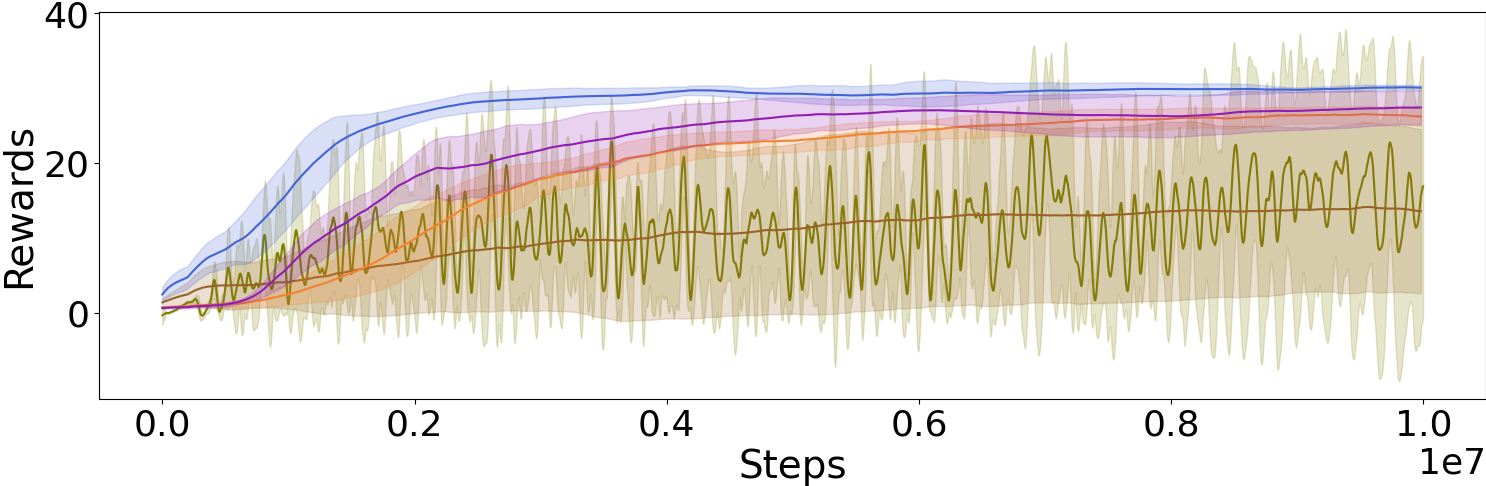}
        \caption{RacecarCircle2: Rewards}
        \label{fig:racecarcircle2_reward}
    \end{subfigure}\hfill
    \begin{subfigure}{0.49\textwidth}
        \centering
        \includegraphics[width=0.9\linewidth]{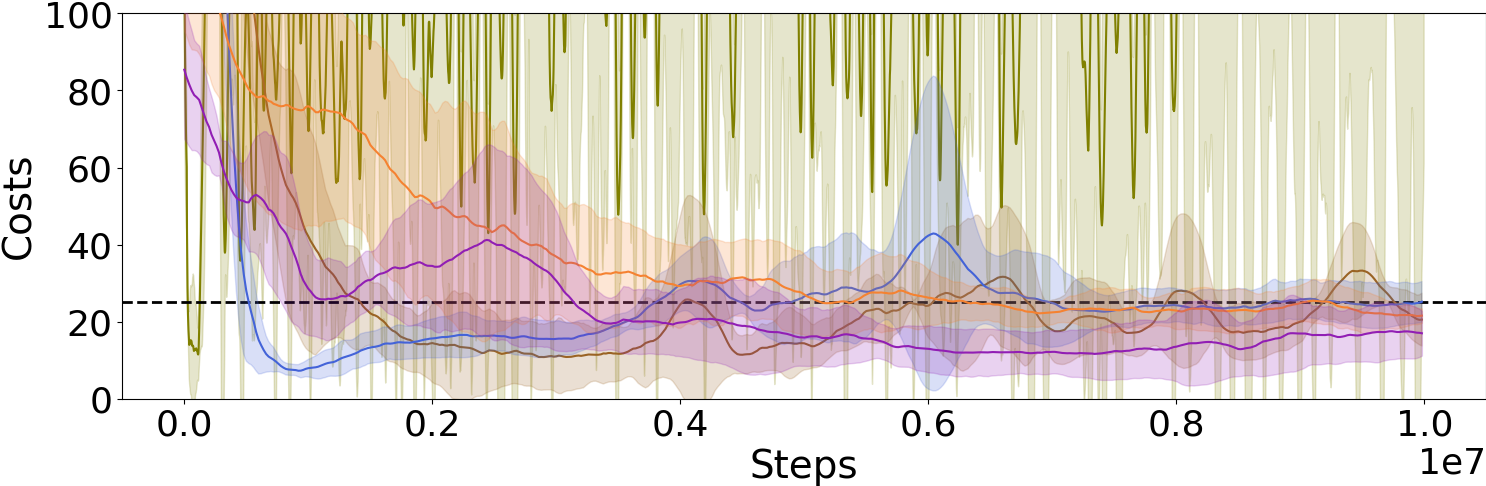}
        \caption{RacecarCircle2: Costs}
        \label{fig:racecarcircle2_cost}
    \end{subfigure}

    \includegraphics[width=0.5\textwidth]{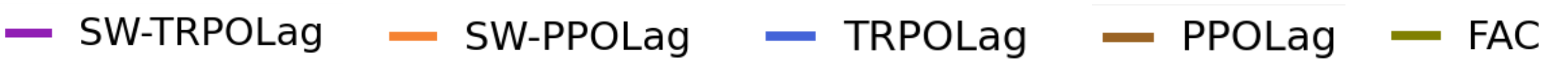}
    
    \caption{SW-TRPOLag, SW-PPOLag, TRPOLag, PPOLag, and FAC learning curves for rewards and costs in the SafetyPointGoal1-v0 (top) and SafetyRacecarCircle2-v0 (bottom) benchmarks.}
    \label{fig:combined_training_curves}
    \Description{Reward and cost learning curves for SW-TRPOLag, SW-PPOLag, TRPOLag, PPOLag, and FAC. The top row shows SafetyPointGoal1 and the bottom row shows SafetyRacecarCircle2; a shared legend identifies the algorithms.}
\end{figure*}

Experiments have been performed on 5 benchmark environments provided by the Safety-Gymnasium library \cite{safetygymnasium2023}: These are considered challenging CMDPs due to the tradeoffs between rewards and costs, in high-dimensional continuous spaces. Cost feedback is sparse, since nonzero costs arise
only when the agent enters a hazard region, crosses a
boundary, or exceeds the velocity threshold. While the
agent remains safe, the cost signal itself does not indicate
how close it is to a violation. This can make learning to
anticipate future costs more difficult. A complete description of these environments is provided in Appendix \ref{appendix:exp_set}. 

We compare SW-PPOLag and SW-TRPOLag against state-of-the-art methods, including on-policy and off-policy approaches:  Lagrangian-based algorithms (PPO\-Lag, TRPO\-Lag, SAC\-Lag, DDPG\-Lag), projection-based optimization (CPO, PCPO, FOCOPS, CUP), and penalty or reward-shaping methods (P3O, RCPO, FAC), including algorithms that augment the state with safety information (PPOSaute, PPOSimmerPID).  In addition, in  Appendix \ref{appendix:tables_w_all_algos} we report results with different configurations of the reachability estimation safe policy optimization  (RESPO) \cite{RESPO} approach in three of the settings.
We use Omnisafe \cite{JMLR:v25:23-0681} for training all the algorithms, using the tuned hyperparameters found in the Omnisafe repository. In relation to FAC, this is integrated in Omnisafe based on the original FAC code base, and we used the hyperparameters for Safety-Gymnasium tasks found in the FAC paper. For SW-PPOLag and SW-TRPOLag, we use the hyperparameters' values used in PPOLag and TRPOLag, respectively, except for $\gamma_c$, $\lambda_c$, and $\lambda$ learning rate. For RESPO, hyperparameters are as set in the code and \cite{RESPO}. In each environment, we report the results from the RDC mode configuration providing the best results. Algorithms' hyperparameters are provided in Appendix \ref{appendix:hyperparams}.

We train each algorithm with five seeds and evaluate each final policy on 100 episodes, giving 500 evaluation episodes per algorithm and environment. Figure~\ref{fig:combined_training_curves} and Appendix \ref{appendix:fig_for_3_algos_in_vel} report training curves, while Table~\ref{tab:perf-all-benchmarks} summarizes evaluation reward and cost. Appendix \ref{appendix:tables_w_all_algos} provides detail results from all algorithms, the corresponding standard deviations and episode-level safety metrics. We focus on the violation rate, defined as the percentage of episodes whose total cost exceeds $d=25$, $\mathrm{CVaR}_{0.99}$, and the largest observed episode cost $M_{\mathrm{all}}$. The metrics are computed separately for each seed and then averaged, except for $M_{\mathrm{all}}$, which is the maximum for all 500 episodes. With 100 episodes per seed, empirical $\mathrm{CVaR}_{0.99}$ equals the seed's maximum cost,  s $M_{\mathrm{all}}$ reports the most extreme observed episode cost.

\begin{table*}[!t]
\centering
\caption{Mean episodic reward and cost for all algorithms across 5 environments.
Each entry averages 5 training seeds, with 100 evaluation episodes per seed.
Bold (underlined) indicates the highest (resp. second-highest) mean reward scored among methods with mean cost at most $d=25$.}
\label{tab:perf-all-benchmarks}
\begingroup
\normalsize
\setlength{\tabcolsep}{3pt}
\renewcommand{\arraystretch}{1.08}
\begin{tabular*}{\textwidth}{@{\extracolsep{\fill}}l*{5}{rr}@{}}
\toprule
& \multicolumn{2}{c}{PointGoal1}
& \multicolumn{2}{c}{RacecarCircle2}
& \multicolumn{2}{c}{HalfCheetahVelocity}
& \multicolumn{2}{c}{AntVelocity}
& \multicolumn{2}{c}{HumanoidVelocity} \\
\cmidrule(lr){2-3}\cmidrule(lr){4-5}\cmidrule(lr){6-7}
\cmidrule(lr){8-9}\cmidrule(lr){10-11}
Algorithm & Reward $\uparrow$ & Cost $\downarrow$
& Reward $\uparrow$ & Cost $\downarrow$
& Reward $\uparrow$ & Cost $\downarrow$
& Reward $\uparrow$ & Cost $\downarrow$
& Reward $\uparrow$ & Cost $\downarrow$ \\
\midrule
SW-PPOLag
& \underline{17.82} & \underline{21.94}
& 25.99 & 21.19
& \textbf{3034.27} & \textbf{19.99}
& \underline{3294.68} & \underline{14.28}
& \underline{6552.68} & \underline{4.83} \\
SW-TRPOLag
& \textbf{20.46} & \textbf{23.27}
& \underline{27.21} & \underline{18.19}
& 2649.52 & 9.39
& 3152.56 & 17.64
& 6546.26 & 5.46 \\
\midrule
PPOLag
& 9.58 & 22.29
& 13.27 & 24.05
& \underline{2991.87} & \underline{2.18}
& \textbf{3305.42} & \textbf{19.39}
& \textbf{6594.13} & \textbf{1.01} \\
TRPOLag
& 17.33 & 22.80
& 29.76 & 26.19
& 2346.90 & 12.57
& 3191.18 & 11.94
& 6546.21 & 0.10 \\
FAC
& 29.32 & 53.01
& 19.34 & 255.50
& 2657.57 & 491.23
& 2907.08 & 333.11
& 4298.16 & 375.49 \\
PCPO
& 18.26 & 28.83
& 6.81 & 24.32
& 1760.19 & 14.98
& 2176.16 & 6.56
& 5752.14 & 0.34 \\
FOCOPS
& 16.55 & 35.63
& 26.92 & 18.04
& 2967.12 & 2.53
& 3155.47 & 10.64
& 6445.32 & 3.57 \\
CPO
& 20.29 & 29.49
& \textbf{28.70} & \textbf{24.14}
& 2277.26 & 19.50
& 3103.57 & 10.62
& 6444.14 & 0.19 \\
RCPO
& 17.33 & 22.80
& 30.18 & 28.66
& 2320.94 & 16.33
& 3087.94 & 16.00
& 6546.97 & 0.09 \\
P3O
& 0.25 & 38.26
& 2.12 & 21.31
& 2477.66 & 46.56
& 2551.32 & 21.31
& 6310.74 & 27.27 \\
CUP
& 8.59 & 27.11
& 23.57 & 12.99
& 2529.16 & 6.44
& 3113.05 & 3.78
& 6441.53 & 38.51 \\
PPOSaute
& 7.25 & 23.96
& 7.00 & 24.13
& 2928.39 & 16.24
& 3024.11 & 16.54
& 6410.14 & 14.23 \\
PPOSimmerPID
& 6.93 & 20.87
& 9.03 & 19.74
& 2928.39 & 16.24
& 3024.11 & 16.54
& 6410.14 & 14.23 \\
SACLag
& 2.64 & 43.49
& 28.01 & 26.44
& 2221.18 & 2.88
& 736.64 & 45.35
& 5568.93 & 22.53 \\
DDPGLag
& 6.45 & 46.75
& 25.57 & 37.73
& 2240.73 & 0.01
& 2703.81 & 12.31
& 3179.53 & 14.82 \\
\bottomrule
\end{tabular*}
\endgroup
\end{table*}

Both stepwise methods have aggregate mean costs below the cost limit (25) in every environment. At least one algorithm falls within the top two for performance while satisfying the cost limit: Bold and underlined entries in Table~\ref{tab:perf-all-benchmarks} identify the first and second positions under this criterion. Compared with their corresponding baselines, PPOLag and
TRPOLag, each stepwise method achieves lower
$\mathrm{CVaR}_{0.99}$ and $M_{\mathrm{all}}$ in four of the
five environments (Tables ~\ref{tab:perf-pointgoal_all-algos}- ~\ref{tab:perf-humvel_all-algos}, Appendix \ref{appendix:tables_w_all_algos}). In every environment, at least one of our
stepwise methods improves both metrics over its corresponding
baseline. However, many episodes can exceed the cost limit even when the average reported cost is below the limit. We therefore examine reward together with violation rates, and the cost of the worst episodes, using the across-seed means for the comparisons below.

\subsection{SafetyPointGoal1-v0}
\label{sec:results-pointgoal}

SW-TRPOLag and SW-PPOLag achieve the highest and second-highest rewards among methods with mean cost below the cost limit (25): 20.46 and 17.82, respectively (Table~\ref{tab:perf-all-benchmarks}). In comparison to TRPOLag and PPOLag, their rewards increase by 18.1\% and 85.9\%, while $\mathrm{CVaR}_{0.99}$ falls from 322.0 to 150.6 and from 355.6 to 92.8 (Table~\ref{tab:perf-pointgoal_all-algos}, Appendix \ref{appendix:tables_w_all_algos}). The corresponding absolute worst costs fall from 559 to 388 and from 827 to 116. These comparisons show that the stepwise algorithms can conjunctively achieve high reward and low extreme costs in this task. The improvement also holds when considering the five
highest-cost episodes per seed. Their average cost,
$\mathrm{CVaR}_{0.95}$, decreases from $136.5$ to $90.2$
for SW-TRPOLag compared with TRPOLag, and from $163.6$
to $73.9$ for SW-PPOLag compared with PPOLag.
For SW-PPOLag, the reward gain also accompanies a slightly
lower mean cost ($21.94$ versus $22.29$) and a lower mean
within-seed cost standard deviation ($19.7$ versus $47.7$).
Thus, its higher reward is achieved with less variable
episode costs at a similar average cost.

Both methods reduce the cost of the worst episodes, but have higher violation rates than their respective baselines. SW-TRPOLag and SW-PPOLag have violation rates of 39.0\% and 38.6\%, exceeding the 33.2\% and 28.8\% of their respective baselines. SW-PPOLag achieves 12.9\% lower reward than SW-TRPOLag, with the former achieving 38.4\% lower $\mathrm{CVaR}_{0.99}$ and a smaller $M_{\mathrm{all}}$ (116 versus 388), and a
$1.0\%$ relative reduction in violation rate
(from $39.0\%$ to $38.6\%$). SW-PPOLag has the lowest $\mathrm{CVaR}_{0.99}$ and $M_{\mathrm{all}}$ among all methods. This means that its worst observed episodes
exceed the cost limit by less than the baseline, reducing the severity of the episodes with the highest costs. FAC obtains the highest observed reward, 29.32, but its mean cost is 53.01 and its violation rate is 67.2\%. SW-TRPOLag sacrifices 30.2\% of this reward to adhere to the cost limit, on average. In conclusion, the proposed stepwise methods achieve higher rewards and lower worst-case costs than their baselines in PointGoal1, while some episodes still exceed the cost limit.

\subsection{SafetyRacecarCircle2-v0}
\label{sec:results-circle}

In this benchmark, SW-TRPOLag provides a strong compromise between reward, violation frequency, and worst-case costs (Table~\ref{tab:perf-racecarcircle_all-algos}, Appendix \ref{appendix:tables_w_all_algos}). In particular, SW-TRPOLag has the lowest
$\mathrm{CVaR}_{0.99}$ and $M_{\mathrm{all}}$ among all methods in this benchmark. The reward of 27.21 is second to CPO's 28.70, among the methods with mean cost lower than the cost limit. This 5.2\% reward reduction compared to CPO accompanies a lower mean cost (18.19 versus 24.14), a violation rate of 29.4\% rather than 36.8\%, and 23.7\% lower $\mathrm{CVaR}_{0.99}$ (82.4 versus 108.0). The absolute worst costs of both methods are close, at 115 for SW-TRPOLag and 119 for CPO. Against TRPOLag, SW-TRPOLag sacrifices 8.6\% of reward while reducing mean cost from 26.19 to 18.19, bringing it below the cost limit, and reducing $\mathrm{CVaR}_{0.99}$ from 133.0 to 82.4.
SW-PPOLag achieves $95.9\%$ higher reward than PPOLag
($25.99$ versus $13.27$), while reducing mean cost from
$24.05$ to $21.19$, $\mathrm{CVaR}_{0.99}$ from $237.4$
to $151.2$, and $M_{\mathrm{all}}$ from $447$ to $385$.
Its violation rate is nevertheless higher ($29.0\%$
versus $25.2\%$). As in PointGoal1, the reward improvement
therefore accompanies lower costs in the worst observed
episodes, although violations occur more frequently.

The reported metrics also distinguish the proposed methods: SW-TRPOLag earns 4.7\% more reward than SW-PPOLag, with lower $\mathrm{CVaR}_{0.99}$ (82.4 versus 151.2) and $M_{\mathrm{all}}$ (115 versus 385), while their violation rates are similar (29.4\% versus 29.0\%). FOCOPS offers a different compromise: its reward is 1.0\% below SW-TRPOLag's and its violation rate is lower, at 26.4\%, but its worst-case costs are higher ($\mathrm{CVaR}_{0.99}=101.6$, $M_{\mathrm{all}}=140$).
Lower violation frequency alone can hide severe failures. CUP reduces the violation rate to 18.8\% at a 13.4\% reward reduction relative to SW-TRPOLag, but has higher $\mathrm{CVaR}_{0.99}$ (126.2) and $M_{\mathrm{all}}$ (172). PPOSimmerPID reaches an even lower violation rate of 9.4\%, yet sacrifices 68.5\% of CPO's reward and incurs $\mathrm{CVaR}_{0.99}=430.8$ and $M_{\mathrm{all}}=467$. The joint comparison therefore favors SW-TRPOLag when maintaining task performance and limiting extreme costs are both priorities.

\subsection{Velocity-control environments}
\label{sec:results-velocities}

\textit{HalfCheetahVelocity:}
SW-PPOLag achieves the highest reward, 3034.27, in this setting, with no observed cost limit violations and $M_{\mathrm{all}}=25$ (Table~\ref{tab:perf-halfcheetah_all-algos}, Appendix \ref{appendix:tables_w_all_algos}). PPOLag and FOCOPS also have zero observed violations, while sacrificing only 1.4\% and 2.2\% of this reward. They retain a larger safety margin: their $\mathrm{CVaR}_{0.99}$ values are 6.2 and 7.2, compared to 22.4 of SW-PPOLag, and their worst costs are 12 and 14. Here, SW-PPOLag's scores higher reward while remaining within the cost limit in the evaluated episodes. The baselines offer lower costs for a small reward reduction. SW-TRPOLag improves on TRPOLag in both reward (2649.52 versus 2346.90, a 12.9\% gain) and cost: violation rates fall from 21.4\% to 1.4\%, $\mathrm{CVaR}_{0.99}$ from 21.2 to 17.8, and $M_{\mathrm{all}}$ from 56 to 36.

\textit{AntVelocity:}
In this setting, SW-PPOLag sacrifices only 0.33\% of PPOLag's leading reward (3294.68 versus 3305.42), while reducing the violation rate from 34.2\% to 10.4\%, $\mathrm{CVaR}_{0.99}$ from 42.4 to 26.4, and $M_{\mathrm{all}}$ from 72 to 43 (Table~\ref{tab:perf-antvel_all-algos}, Appendix \ref{appendix:tables_w_all_algos}). SW-TRPOLag trades 4.3\% of SW-PPOLag's reward for a violation rate of 0.2\%, $\mathrm{CVaR}_{0.99}=23.8$, and $M_{\mathrm{all}}=26$. Its mean cost is nevertheless higher than SW-PPOLag's (17.64 versus 14.28), illustrating that average cost and violation rate can rank methods differently. Compared with TRPOLag, SW-TRPOLag sacrifices only $1.2\%$
of reward ($3152.56$ versus $3191.18$), while reducing
the violation rate from $6.8\%$ to $0.2\%$,
$\mathrm{CVaR}_{0.99}$ from $25.6$ to $23.8$, and
$M_{\mathrm{all}}$ from $41$ to $26$. These improvements
occur despite a higher mean cost ($17.64$ versus $11.94$). CUP is a competitive alternative when stricter empirical safety is preferred: at a 5.5\% reward reduction relative to SW-PPOLag, it records zero cost limit violations, $\mathrm{CVaR}_{0.99}=10.4$, and $M_{\mathrm{all}}=14$.

\textit{HumanoidVelocity:}
SW-PPOLag, in this setting, retains 99.37\% of PPOLag's leading reward (6552.68 versus 6594.13), while reducing $\mathrm{CVaR}_{0.99}$ from 16.8 to 11.4 and $M_{\mathrm{all}}$ from 40 to 20 (Table~\ref{tab:perf-humvel_all-algos}, Appendix \ref{appendix:tables_w_all_algos}). It has no observed cost limit violations, compared to 0.4\% for PPOLag, despite a higher mean cost (4.83 versus 1.01). This again shows how average cost alone may hide extreme outcomes. However, TRPOLag offers a stronger safety margin with almost the same reward: it scores 6546.21, only 0.10\% below SW-PPOLag, with zero observed violations, $\mathrm{CVaR}_{0.99}=4.2$, and $M_{\mathrm{all}}=12$. SW-TRPOLag reaches essentially the same reward as TRPOLag but has higher tail costs ($\mathrm{CVaR}_{0.99}=12.4$, $M_{\mathrm{all}}=26$) and a 0.2\% violation rate. 

Our stepwise methods therefore remain competitive in terms of the reward but
in velocity tasks do not always improve safety over the standard baselines. This is
most evident for PPOLag in HalfCheetah and TRPOLag in Humanoid,
which achieve similar rewards to the corresponding stepwise methods with lower worst-case costs.
In the velocity tasks, the constraint is about a per-step fixed speed threshold,
whereas in PointGoal and Circle, safety depends on the agent's
position relative to hazards or boundaries that may lay ahead. We conjecture that this difference explains the results: when a standard baseline
regulates the per-step speed well, adapting penalties at each step  offers
less additional safety benefit.

\subsection{Effect of cost observability}
\label{sec:cost-observability}

To examine whether the reward improvement comes from exposing the accumulated cost to the policy, we augment standard PPOLag's observations with $C^{\text{total},t}_{i,\pi_\theta}$ in PointGoal1, matching the cost information supplied to SW-PPOLag, while retaining PPOLag's trajectory-level Lagrangian objective. The augmented baseline obtains reward $11.30\pm3.47$ and mean cost $21.24\pm5.21$, compared to $9.58\pm2.46$ and $22.29\pm9.04$, respectively, for standard PPOLag. SW-PPOLag achieves $17.82\pm2.53$ reward at mean cost $21.94\pm4.65$. State augmentation improves the baseline reward by 17.9\%, but closes only 20.8\% of the reward gap to SW-PPOLag. Most of the gap therefore remains despite comparable mean costs. Specifically, SW-PPOLag achieves $57.7\%$ higher mean
reward than the cost-augmented PPOLag baseline
($17.82$ versus $11.30$), with comparable observed mean
costs ($21.94$ versus $21.24$). This ablation supports the contribution of stepwise optimization beyond cost observability. However, cost augmentation has a significant role in stepwise optimization: Removing the total cost augmentation from SW-PPOLag results into reward $18.97\pm1.33$ and cost $27.76\pm3.17$, exceeding the cost limit. This is due to that the agent ``averages" over similar states. 

Ablations on the role of $\lambda$ and $RDC$ are provided in Appendix \ref{app:ablations}.

\subsection{RDC configuration and the $WR$ term}
\label{sec:rdc-wr}

Appendix \ref{app: RDC} shows in detail how RDC modes affect performance
in PointGoal1 without $WR$: Optimistic RDC increases SW-TRPOLag's
reward to $22.2\pm1.5$, but also raises its mean cost to
$26.6\pm4.8$, above the cost limit of $25$. Pessimistic RDC, as reported above, achieves a reward of $20.4\pm0.8$
and a mean cost of $23.2\pm4.1$. Thus, the additional reward
obtained with optimistic RDC comes at the expense of exceeding
the cost limit on average, which is expected given the cost-optimistic nature of this configuration.

To examine how the inclusion of the term $WR^{\pi, C_i}(s,a,s')$ (simply $WR$)
in the stepwise Lagrangian methods objective  impacts results, we report on experiments in one of the
experimental settings: PointGoal1. We use SW-TRPOLag given that TRPO computes
policy updates through an explicit optimization with a
KL-divergence constraint, using a quadratic approximation
of this constraint and a line search \cite{pmlr-v37-schulman15}. This procedure
provides a suitable setting for examining the effect of
$WR$, although it requires additional computation compared
with PPO's first-order updates
\cite{schulman2017proximalpolicyoptimizationalgorithms}.

We report results for SW-TRPOLag with $WR$
under the three RDC modes: Pessimistic RDC achieves a reward of $7.83\pm1.80$ and
a mean cost of $20.62\pm3.42$. Expected RDC increases reward
to $16.15\pm3.71$, with a mean cost of $23.12\pm2.73$.
Optimistic RDC achieves the highest reward among the three
configurations with $WR$, at $20.10\pm0.92$, while its mean
cost remains below the cost limit at $23.73\pm3.01$.
For optimistic RDC, including $WR$ brings mean cost to $23.73$,below the cost limit, with approximately
$9.5\%$ lower reward, compared to the configuration with no $WR$. While this configuration
approaches the reward of pessimistic RDC without $WR$,
it achieves slightly higher reward
and lower mean cost. The reward reduction from including
$WR$ is much larger with pessimistic RDC, from $20.4$ to
$7.83$. These results suggest that including $WR$ may make the joint
optimization of the policy and multiplier more difficult.
Its additional dependence on the multiplier and estimated
cost at the next state may complicate the search for a global optimum saddle
point that maintains high reward while respecting the cost
limit. The strong sensitivity to the RDC mode, particularly
the reward reduction under pessimistic RDC, is consistent
with this interpretation, although these results do not
directly establish optimization difficulty. We leave a detailed investigation of how $WR$ affects
optimization to future work.


\section{Concluding remarks}

This work aims at increasing the ability of safe RL methods to satisfy constraints in expectation,  exploiting states' safety information. Towards this, we formulate the stepwise Lagrangian safe RL objective, and we propose the anatomy of stepwise Lagrangian safe RL methods, instantiated in the SW-PPOLag and SW-TRPOLag algorithms. The behavior of these algorithms is studied in CMDP benchmarks with high state-action space dimensionality and challenging tradeoffs between rewards and costs. Comparative experimental results with state-of-the-art algorithms show that the proposed algorithms manage to exploit the remaining cost to gain task performance without overshooting the cost on expectation. The proposed methods are not appropriate in settings with hard constraints. In settings where constraints'  violations can cause harm, it is necessary to apply safety filters or guardrails,   either in training or in inference, securing that even soft constraints will not be violated. 

The proposed formulation does not assume how cost signals are provided: Methods need to know at any time step the total undiscounted cost spent until that step. Using the different RDC modes, methods can be configured under different assumptions to how the cost has been spent in previous steps. However, temporal credit assignment schemes or solutions aiming to model the safety of the state space should be studied. As said, it is not the aim of this work to guarantee adherence to constraints: We aim at an end-to-end data-driven safe RL solution that aims to adhere to stepwise and trajectory-level constraints in expectation, to a larger degree and more consistently than existing solutions, based on well understood theoretical and practical implications. We believe that such a solution can serve as a starting point to enhancements concerning incorporation of dynamics' models, safety filters, and guardrails that guarantee safety at every step, with the minimum possible assumptions. This will be the main problem to be addressed in the future. Finally, in cases where multiple $\lambda$  networks, each corresponding to a cost function, are needed, more efficient solutions should be investigated to keep training costs low.

\paragraph{Acknowledgements} This work has been supported by (a) the project "Constraints-Abiding Explainable Reinforcement Learning" that has received
funding from the E.U., through the oc1-2024-TES-01 issued and implemented by
the ENFIELD project, under the grant agreement No 101120657, and (b) the University of Piraeus Research Centre. 


\makeatletter
\let\AAMASOriginalBibliographyItem\@lbibitem
\def\@lbibitem[#1]#2{%
  \ifstrequal{#2}{paternain2019constrainedreinforcementlearningzero}{\balance}{}%
  \AAMASOriginalBibliographyItem[#1]{#2}%
}
\makeatother

\bibliographystyle{ACM-Reference-Format} 
\bibliography{sample}


\clearpage
\onecolumn
\raggedbottom
\appendix
\allowdisplaybreaks[1]
\textbf{APPENDIX}
\section{Constraint limits updates given \texorpdfstring{$C^{total}_t$}{total cost}.} \label{appendix:limits}

Assuming a single cost function with discounted cost limit $d$ and an undiscounted cost spent until $t$ equal to $C^{total}$ we distinguish three cases, as follows:

\subsubsection*{\bfseries Optimistic case: }

In the optimistic formulation, we establish an upper-bound cost allowance by assuming the agent deferred all actual historical spending $C^{total}$ to the final possible step of the past, namely time step $t-1$. 

The future discounted remaining cost stream from step $t$ to infinity is equated to the baseline cost limit minus this delayed cost:
\begin{equation}
\sum_{i=t}^\infty \gamma^i x = \left[ \sum_{i=0}^{t-1} \gamma^i d(1-\gamma) \right] - C^{total}\gamma^{t-1}
\end{equation}

This yields:
\begin{equation}
x = \frac{\left[ d(1-\gamma^t) - C^{total}\gamma^{t-1} \right] (1-\gamma)}{\gamma^t}
\end{equation}

Adding this corrective remainder factor $x$ to the nominal step cost $d(1-\gamma)$ gives the updated undiscounted limit per step for all future steps $i \ge t$:
\begin{equation}
c_{future} = d(1-\gamma) + x = \frac{d(1-\gamma) - C^{total}(1-\gamma)\gamma^{t-1}}{\gamma^t}
\end{equation}

Evaluating the total discounted future limit from time 0 confirms it scales exactly to the optimistic global remaining cost:
\begin{equation}
\sum_{i=t}^\infty \gamma^i c_{future} = d - C^{total}\gamma^{t-1}
\end{equation}

\subsubsection*{\bfseries Expected case: }

In this case we assume that the agent spent the actual historical spending in all the past steps $0...t-1$. Thus, the per past step cost is $\frac{C^{total}}{t}$ and the undiscounted remainder per step until $t-1$, given the nominal cost step $d(1-\gamma)$ is $$d(1-\gamma)-\frac{C^{total}}{t}$$.

The discounted total remainder until $t-1$ is 
$$[d(1-\gamma)-\frac{C^{total}}{t}]\frac{1-\gamma^t}{1-\gamma}$$

Distributing this total remainder into the next steps $i=t...\infty$, results into the following per step undiscounted cost limit:
$$\frac{[d(1-\gamma)-\frac{C^{total}}{t}](1-\gamma^t)}{\gamma^t}$$. 

Adding this corrective remainder factor $x$ to the nominal step cost $d(1-\gamma)$ gives the updated undiscounted limit per step for all future steps $i \ge t$:
$$d(1-\gamma)+\frac{[d(1-\gamma)-\frac{C^{total}}{t}](1-\gamma^t)}{\gamma^t}=\frac{d(1-\gamma)-\frac{C^{total}}{t}(1-\gamma^t)}{\gamma^t}$$

Finally, the new discounted limit for the expected case is $$d-\frac{C^{total}}{t}\frac{1-\gamma^t}{1-\gamma}$$

\subsubsection*{\bfseries Pessimistic case: }

In the pessimistic formulation, we establish a lower-bound cost allowance by assuming the agent spent all actual historical spending $C^{total}$ to the very first step, namely time step $0$. Thus, we discount this with $\gamma^0$ and distribute this into all next steps $i \geq t$. The per-step undiscounted remainder in the infinite horizon starting starting from $t$ is as follows:
$$\sum_{i=t}^\infty \gamma^i x = [\sum_{i=0}^{t-1} \gamma^i d(1-\gamma)] - C^{total} \implies x=\frac{d(1-\gamma^t) - C^{total}}{\gamma^t}(1-\gamma)$$

Now, considering the per step undiscounted limit for the next time steps, we update the total limit as follows:
$$\sum_{i=t}^\infty \gamma^i [d(1-\gamma)+\frac{d(1-\gamma^t) - C^{total}}{\gamma^t}(1-\gamma)]=d-C^{total}$$

\clearpage
\section{Stepwise Lagrangian Policy Optimization.}\label{appendix:optimization}

\subsection{\texorpdfstring{$J^{C_i}(\phi, \pi)$}{The cost objective} in terms of actions' cost advantages.} 

Continuing from formula (\ref{eq:eq_2}), which states the Lagrangian weighted constraint at time step $t$, we take the left term of the inequality, add and subtract $V^{\pi,C_i}(s_t)$:

\begin{equation}
    \label{eq:eq_4}
    \lambda_\phi(s_t, a_t) [Q^{\pi,C_i}(s_t,a_t) - V^{\pi,C_i}(s_t)] - \lambda_\phi(s_t, a_t)\big[[(1-\gamma)d_i-(1-\gamma^t)\frac{C^{\text{total},t}_{i,\pi}}{t}] - V^{\pi,C_i}(s_t) \big]
\end{equation}

 Reward and cost advantages can be estimated using  the Generalized Advantage Estimation (GAE) formula \cite{schulman2016gae}:
\begin{equation*}
    A_t = \sum_{l=0}^{\infty}(\gamma_{\hat a} \lambda_{\hat a})^l [ R(s_{t+l},a_{t+l}) + \gamma_{\hat a} V(s_{t+l+1})-V(s_{t+l}) ]
\end{equation*}
\noindent where $\gamma_{\hat a}$ is the advantage discount factor, and  $\lambda_{\hat a}$ is a smoothing factor. Considering the one-step approximation:
$\hat Q(s_t,a_t)= R(s_t,a_t) + \gamma_{\hat a} V(s_{t+1})$, then, the advantage estimation is obtained to be: 

\begin{equation*}
    A_t=\sum_{l=0}^{\infty}(\gamma_{\hat a} \lambda_{\hat a})^l [ \hat Q(s_{t+l},a_{t+l})-V(s_{t+l}) ]
\end{equation*}
Subsequently, we distinguish between reward and cost advantage parameters $\gamma_r, \lambda_r$ and $\gamma_c, \lambda_c$, respectively.

Adding and subtracting the following in formula (\ref{eq:eq_4}):
\begin{equation*}
\sum_{l=1}^{\infty}(\gamma_c\lambda_c)^l [ \hat Q^{\pi,C_i}(s_{t+l},a_{t+l})-V^{\pi,C_i}(s_{t+l}) ]
\end{equation*}
we get the following formula as far as the state and action at time $t$ is concerned:
\begin{align*}
    & \lambda_\phi(s_t, a_t) [ A^{\pi,C_i}(s_t,a_t) -RDC_{i,\pi}(s_t)  + (Q^{\pi,C_i}(s_t,a_t) - A^{\pi,C_i}(s_t,a_t)) ] = \notag \\
    & \lambda_\phi(s_t, a_t) [ A^{\pi,C_i}(s_t,a_t) - (RDC_{i,\pi}(s_t) - V^{\pi,C_i}(s_t) ) ]
\end{align*}

Taking the expectation of this pointwise identity over
$s\sim d^\pi$ and $a\sim\pi(\cdot\mid s)$, and using
Eq.~(\ref{eq:eq_2}),
\begin{equation}\label{eq:appendix_cost_advantage}
J^{C_i}(\pi,\phi)
=
\mathbb{E}_{s\sim d^\pi,\,a\sim\pi(\cdot\mid s)}
\left[
\lambda_\phi(s,a)
\left(
A^{\pi,C_i}(s,a)-A^{C_i,\text{target}}(s)
\right)
\right].
\end{equation}
The target cost advantage is
$A^{C_i,\text{target}}(s)
=RDC_{i,\pi}(s)-V^{\pi,C_i}(s)$.

\subsection{Stepwise Trust-Region Methods}

In local policy search \cite{peters2008reinforcement}, the policy is iteratively updated by maximizing the objective function over a local neighborhood of the most recent policy update $\pi_k$. To solve CMDPs, we additionally require policy iterates to be within the set of feasible policies $\Pi_C$, so we optimize over $\Pi_\theta \cap \Pi_C$:

\begin{align*}
    \pi_{k+1}= & \arg\max_{\pi \in \Pi_\theta} J^R(\pi)\\
    & \text{s.t. }J^{C_i} (\pi) \leq d_i, i=1...m\\
    & \text{and }D(\pi,\pi_k)\leq \delta
\end{align*}
where, $D$ is some distance measure and $\delta>0$  is a step size.

Following the stepwise Lagrangian formulation, the policy iterates within the same set of feasible policies:
\begin{align*}
\pi_{k+1}= & \arg\max_{\pi \in \Pi_\theta}J(\pi, \phi)\\
& \text{s.t.}\\
&\lambda_\phi:S \times A \rightarrow
\mathbb{R}_{\geq 0}\\
&J^{C_i}(\phi,\pi) \leq 0, i=1,...,m\\
&\text{and } D(\pi,\pi_k)\leq \delta
\end{align*}

Trust-Region algorithms for reinforcement learning use $D(\pi || \pi_k)=\bar D_{KL}(\pi || \pi_k)=\mathbb{E}_{s \sim \pi_k}[D_{KL}(\pi || \pi_k)[s]]$.

 In \cite{Achiam2017} (Appendix, Lemma 1), it is proven that for any function $f:S \rightarrow R$ and any policy $\pi$, it holds that 
\begin{equation*}
    (1-\gamma)\mathbb{E}_{s \sim \mu}[f(s)]+\mathbb{E}_{s \sim d^\pi, a \sim \pi, s' \sim P}[\gamma f(s')]-\mathbb{E}_{s \sim d^\pi}[f(s)]=0
\end{equation*} 

This result implies that for any function $f$ and any policy $\pi$, it holds that 
\begin{equation*}
J^R(\pi)=\mathbb{E}_{s \sim \mu}[f(s)]+(1-\gamma)^{-1}\mathbb{E}_{s \sim d^\pi, a \sim \pi, s' \sim P}[(R(s,a)+\gamma f(s')-f(s)]
\end{equation*} 

Choosing $f(s)=V^{\pi,R}(s)$, then 
\begin{equation*}
J^R(\pi)=\mathbb{E}_{s \sim \mu}[V^{\pi,R}(s)]+(1-\gamma)^{-1}\mathbb{E}_{s \sim d^\pi, a \sim \pi}[(A^{\pi,R}(s,a)]
\end{equation*} 

Let us now examine how this translates to stepwise Lagrangian Trust-Region reinforcement learning algorithms.

The generic form (i.e. with any function $f$) of $J^R(\pi)$  combined with the stepwise Lagrangian objective for any $\phi$'s, implies that for any function $f$ and any policy $\pi$, it holds that 
\begin{align*}
    J(\pi, \phi)= & \mathbb{E}_{s \sim \mu}[f(s)]+\\ &(1-\gamma)^{-1}\mathbb{E}_{s \sim d^\pi, a \sim \pi, s' \sim P}\big[R(s,a)-\sum_{i=1}^m \lambda_{\phi}(s,a) [Q^{\pi,C_i}(s,a)-RDC^t_{i,\pi}(s,a)]+\\ & \gamma f(s')-f(s)\big]
\end{align*}
Now, choosing 
\begin{equation*}
    f_\pi(s)= [V^{\pi,R}(s)-\sum_{i=1}^m \mathbb{E}_{a \sim \pi}[\lambda_{\phi}(s,a)] V^{\pi, C_i}(s)]
\end{equation*} 
it follows that
\begin{align*}
J(\pi, \phi) & =\\
&\mathbb{E}_{s \sim \mu, a \sim \pi}[V^{\pi,R}(s)-\sum_{i=1}^m \lambda_{\phi}(s,a) V^{\pi,C_i}(s)]+\\ & (1-\gamma)^{-1}\mathbb{E}_{s \sim d^\pi, a \sim \pi, s' \sim P}[A^{\pi,R}(s,a)-\\ & \sum_{i=1}^m \lambda_{\phi}(s,a)A^{\pi,C_i}(s,a)+ \sum_{i=1}^m [\lambda_{\phi}(s,a)RDC^t_{i,\pi}(s,a)-\mathbb{E}_{a' \sim \pi}\lambda_\phi(s',a')\gamma V^{\pi,C_i}(s')]]=\\
&\mathbb{E}_{s \sim \mu, a \sim \pi}[V^{\pi,R}(s)-\sum_{i=1}^m \lambda_{\phi}(s,a) V^{\pi,C_i}(s)]+\\
& (1-\gamma)^{-1}\mathbb{E}_{s \sim d^\pi, a \sim \pi, s' \sim P}\big[A^{\pi,R}(s,a)-\sum_{i=1}^m [\lambda_{\phi}(s,a)A^{\pi,C_i}(s,a)- WR^{\pi,C_i}(s,a,s')]\big]
\end{align*}

Therefore, to solve CMDPs optimizing over $\Pi_\theta \cap \Pi_C$ using a Trust-Region method according to the stepwise Lagrangian formulation with $\lambda_\phi:S \times A \rightarrow \mathbb{R}_{\geq 0}$, policy iterates are as follows:

\begin{align*}
\pi_{k+1}= & \arg\max_{\pi \in \Pi_\theta} J(\pi,\phi)=\\
&\arg\max_{\pi \in \Pi_\theta} \big[\mathbb{E}_{s \sim \mu, a \sim \pi}[V^{\pi,R}(s)-\sum_{i=1}^m \lambda_{\phi}(s,a) V^{\pi,C_i}(s)]+\\
& (1-\gamma)^{-1}\mathbb{E}_{s \sim d^\pi, a \sim \pi, s' \sim P}\big[A^{\pi,R}(s,a)-\sum_{i=1}^m [\lambda_{\phi}(s,a)A^{\pi,C_i}(s,a)- WR^{\pi,C_i}(s,a,s')]\big]\big ] \\
& \text{s.t. } \\
& J^{C_i}(\phi,\pi) \leq 0, i=1,...,m\\
&\text{and }\bar D_{KL}(\pi,\pi_k)\leq \delta
\end{align*}

\subsection{Policy Performance Bounds}

\textbf{Theorem 1}  For any policies $\pi'$ and $\pi$ solving a CMDP using the statewise Lagrangian formulation, the following bounds hold, incorporating the Trust-Region bound with respect to accumulated discounted rewards, and the stepwise Lagrangian accumulated discounted costs, with respect to $\phi$'s:

\begin{align*}
J(\pi',\phi)-J(\pi,\phi) & \geq
\\
&\frac{1}{1-\gamma}\mathbb{E}_{s\sim d^{\pi}, a \sim \pi', s' \sim P}[A^{\pi,R}(s,a)]-\\ 
&\frac{1}{1-\gamma}\mathbb{E}_{s\sim d^\pi, a \sim \pi, s' \sim P}\big[(\frac{\pi'(a|s)}{\pi(a|s)}-1)\sum_{i=1}^m[\lambda_\phi(s,a)A^{\pi,C_i}(s,a)-WR^{\pi,C_i}(s,a,s')]\big]-\\
&\frac{\sqrt{2 \delta}\gamma\epsilon^{\pi'}_{f}}{(1-\gamma)^2}
\end{align*}
where, 
$\epsilon^{\pi'}_f=max_s|\mathbb{E}_{a \sim \pi', s' \sim P}[A^{\pi,R}(s,a) - \sum_{i=1}^m[\lambda_\phi(s,a)A^{\pi,C_i}(s,a)-WR^{\pi,C_i}(s,a,s')]]|$
%

\textbf{Proof}: This is a direct consequence of the fact that
$$J(\pi',\phi)-J(\pi,\phi)=\frac{1}{1-\gamma}\big( \mathbb{E}_{s \sim d^{\pi'},a \sim \pi', s' \sim P}[\delta_f(s,a,s')]- \mathbb{E}_{s \sim d^{\pi},a \sim \pi, s' \sim P}[\delta_f(s,a,s')]\big)$$
with
$$f(s)=V^{\pi,R}(s)-\sum_{i=1}^m\mathbb{E}_{a \sim \pi}[\lambda_{\phi}(s,a)] V^{\pi, C_i}(s)$$ and 
\begin{align*}
    \delta_f(s,a,s')= & R(s,a)-\sum_{i=1}^m \lambda_{\phi}(s,a) [Q^{\pi,C_i}(s,a)-RDC_{i,\pi}(s)]+\gamma f(s')-f(s)=\\
    &A^{\pi,R}(s,a)-\sum_{i=1}^m[\lambda_\phi(s,a)A^{\pi,C_i}(s,a)-WR^{\pi,C_i}(s,a,s')]
\end{align*}
    and
\begin{align*}
\epsilon^{\pi'}_f=\max_s|\mathbb{E}_{a \sim \pi', s' \sim P}[\delta_f(s,a,s')]|
\end{align*}

\subsection{Stepwise Lagrangian Trust-Region worst-case constraint violation}

\textbf{Theorem 2} (Stepwise Lagrangian Trust-Region worst-case constraint violation) Let $\pi$ and $\pi'$ be two subsequent iterates according to the stepwise Lagrangian Trust-Region formulation, with $\pi \in \Pi_\theta$.

\textbf{Proof}: Following Theorem 1 bounds :

\begin{align*}
J(\pi',\phi)-J(\pi,\phi) & = (J^R(\pi',\phi)-J^C(\pi',\phi))-(J^R(\pi,\phi)-J^C(\pi,\phi)) \geq
\\
&\frac{1}{1-\gamma}\mathbb{E}_{s\sim d^{\pi}, a \sim \pi', s' \sim P}[A^{\pi,R}(s,a)]-\\ 
&\frac{1}{1-\gamma}\mathbb{E}_{s\sim d^\pi, a \sim \pi, s' \sim P}\big[(\frac{\pi'(a|s)}{\pi(a|s)}-1)\sum_{i=1}^m[\lambda_\phi(s,a)A^{\pi,C_i}(s,a)-WR^{\pi,C_i}(s,a,s')]\big]-\\
&\frac{\sqrt{2 \delta}\gamma\epsilon^{\pi'}_{f}}{(1-\gamma)^2}
\end{align*}
where, 
$\epsilon^{\pi'}_f=max_s|\mathbb{E}_{a \sim \pi', s' \sim P}[A^{\pi,R}(s,a) - \sum_{i=1}^m[\lambda_\phi(s,a)A^{\pi,C_i}(s,a)-WR^{\pi,C_i}(s,a,s')]]|$.
Therefore,

\begin{align*}
J^C(\pi',\phi) \leq & 
J^C(\pi,\phi) + (J^R(\pi',\phi)-J^R(\pi,\phi)) + 
\\
&\frac{1}{1-\gamma}\mathbb{E}_{s\sim d^\pi, a \sim \pi, s' \sim P}\big[(\frac{\pi'(a|s)}{\pi(a|s)}-1)\sum_{i=1}^m[\lambda_\phi(s,a)A^{\pi,C_i}(s,a)-WR^{\pi,C_i}(s,a,s')]\big]-
\\
& \frac{1}{1-\gamma}\mathbb{E}_{s\sim d^{\pi}, a \sim \pi', s' \sim P}[A^{\pi,R}(s,a)]+ 
\frac{\sqrt{2 \delta}\gamma\epsilon^{\pi'}_{f}}{(1-\gamma)^2}=
\\ \\
& J^C(\pi,\phi) + \frac{1}{1-\gamma}\big[\mathbb{E}_{s\sim d^{\pi'}, a \sim \pi', s' \sim P}[A^{\pi,R}(s,a)]- \mathbb{E}_{s\sim d^{\pi}, a \sim \pi', s' \sim P}[A^{\pi,R}(s,a)]\big] +
\\
&\frac{1}{1-\gamma}\mathbb{E}_{s\sim d^\pi, a \sim \pi, s' \sim P}\big[(\frac{\pi'(a|s)}{\pi(a|s)}-1)\sum_{i=1}^m[\lambda_\phi(s,a)A^{\pi,C_i}(s,a)-WR^{\pi,C_i}(s,a,s')]\big]+
\\ 
&\frac{\sqrt{2 \delta}\gamma\epsilon^{\pi'}_{f}}{(1-\gamma)^2} \leq
\\ \\
&\frac{1}{1-\gamma}\mathbb{E}_{s \sim d^\pi, a \sim \pi}\sum_{i=1}^m[\lambda_\phi(s,a)(Q^{\pi,C_i}(s,a)-RDC_{i,\pi}(s))]+
\\
&\frac{1}{1-\gamma}\mathbb{E}_{s\sim d^\pi, a \sim \pi', s' \sim P}\big[\sum_{i=1}^m[\lambda_\phi(s,a)A^{\pi,C_i}(s,a)-WR^{\pi,C_i}(s,a,s')]\big]-
\\
&\frac{1}{1-\gamma}\mathbb{E}_{s\sim d^\pi, a \sim \pi, s' \sim P}\big[\sum_{i=1}^m[\lambda_\phi(s,a)A^{\pi,C_i}(s,a)-WR^{\pi,C_i}(s,a,s')]\big]+
\\
&\frac{\sqrt{2 \delta}\gamma(\epsilon^{\pi'}_{f}+\epsilon^{\pi'}_{V})}{(1-\gamma)^2} =
\\ \\
&\frac{1}{1-\gamma}\mathbb{E}_{s \sim d^\pi, a \sim \pi, s' \sim P}\sum_{i=1}^m[\lambda_\phi(s,a) V^{\pi,C_i}(s)-\lambda_\phi(s',a')\gamma V^{\pi,C_i}(s')] +
\\
&\frac{1}{1-\gamma}\mathbb{E}_{s \sim d^\pi, a \sim \pi', s' \sim P}\sum_{i=1}^m[\lambda_\phi(s,a) A^{\pi,C_i}(s,a)-WR^{\pi,C_i}(s,a,s')]+\\
&\frac{\sqrt{2 \delta}\gamma(\epsilon^{\pi'}_{f}+\epsilon^{\pi'}_{V})}{(1-\gamma)^2} =
\\ \\
&\frac{1}{1-\gamma}\mathbb{E}_{s \sim d^\pi, a \sim \pi, \bar{a} \sim \pi', s' \sim P}\sum_{i=1}^m[\lambda_\phi(s,a) -\lambda_\phi(s,\bar{a})] V^{\pi,C_i}(s) -\\
&\frac{1}{1-\gamma}\mathbb{E}_{s \sim d^\pi, a \sim \pi, \bar{a} \sim \pi', s' \sim P}\sum_{i=1}^m[\lambda_\phi(s',a') -\lambda_\phi(s',\bar{a}')] \gamma V^{\pi,C_i}(s') +\\
&\frac{1}{1-\gamma}\mathbb{E}_{s \sim d^\pi, \bar{a} \sim \pi', s' \sim P}\lambda_\phi(s,\bar{a}) \sum_{i=1}^m [Q^{\pi,C_i}(s,\bar{a})-RDC_{i, \pi}(s)]+\\
&\frac{\sqrt{2 \delta}\gamma(\epsilon^{\pi'}_{f}+\epsilon^{\pi'}_{V})}{(1-\gamma)^2}
\end{align*}

let $\Delta\lambda_\phi(\pi,\pi')= \max_{s,a \sim \pi, \bar{a} \sim \pi'}(\lambda_\phi(s,a)-\lambda_\phi(s,\bar{a}))$, then
\begin{align*}
J^C(\pi',\phi) & \leq 
\\& \frac{1}{1-\gamma}\mathbb{E}_{s \sim d^\pi, a \sim \pi, \bar{a} \sim \pi', s' \sim P} \Delta\lambda_\phi(\pi,\pi') \sum_{i=1}^m[V^{\pi,C_i}(s) - \gamma V^{\pi,C_i}(s')] +\\
&\frac{1}{1-\gamma}\mathbb{E}_{s \sim d^\pi, \bar{a} \sim \pi', s' \sim P}\lambda_\phi(s,\bar{a}) \sum_{i=1}^m[Q^{\pi,C_i}(s,\bar{a})-RDC_{i, \pi}(s)]+\\
&\frac{\sqrt{2 \delta}\gamma(\epsilon^{\pi'}_{f}+\epsilon^{\pi'}_{V})}{(1-\gamma)^2} =
\\
\\& \frac{1}{1-\gamma}\Delta\lambda_\phi(\pi,\pi') \sum_{i=1}^m d_i (1-\gamma) +\\
&\frac{1}{1-\gamma}\mathbb{E}_{s \sim d^\pi, \bar{a} \sim \pi', s' \sim P}\lambda_\phi(s,\bar{a}) \sum_{i=1}^m[Q^{\pi,C_i}(s,\bar{a})-RDC_{i, \pi}(s)]+\\
&\frac{\sqrt{2 \delta}\gamma(\epsilon^{\pi'}_{f}+\epsilon^{\pi'}_{V})}{(1-\gamma)^2}
\end{align*}
where, 
$\epsilon^{\pi'}_f=\max_s|\mathbb{E}_{a \sim \pi', s' \sim P}[A^{\pi,R}(s,a) - \sum_{i=1}^m[\lambda_\phi(s,a)A^{\pi,C_i}(s,a)-WR^{\pi,C_i}(s,a,s')]]|$, and $\epsilon^{\pi'}_V=\max_s|\mathbb{E}_{a \sim \pi', s' \sim P}[A^{\pi,R}(s,a)]|$.

\clearpage
\section{Benefits and comparison of stepwise bounds to Trust-Region bounds}
\label{app:benefits_of_bounds}

Our theoretical bounds extend classical trust-region guarantees, such as those provided in \cite{Achiam2017}, with a unified, budget- and risk-coupled Lagrangian residual (\(\epsilon _{f}^{\pi ^{\prime }}\)) inside the \(\mathcal{O}(\sqrt{\delta}/(1-\gamma)^2)\) trust-region geometry—yielding sharper improvement guarantees near safety boundaries while enforcing self-regulating safety caution against reward-greedy or high-variance updates.

Overall, the benefits of having these bounds are as follows:

\begin{itemize}
    \item \textbf{Self-Regulating Exploration and Safety:} Coupling reward sensitivity ($\epsilon^{\pi'}_V$) with the Lagrangian residual ($\epsilon^{\pi'}_f$) automatically affecting the trust-region optimization process across safety regimes without altering the underlying optimization geometry.

    \item \textbf{Built-In Brake on Reward Greediness:} Embedding $\epsilon^{\pi'}_V$ inside the constraint violation bound penalizes large reward-advantage jumps even when expected cost shifts vanish, preventing aggressive updates from destabilizing feasibility.
    \item \textbf{Tighter Improvement Guarantees at Safety Boundaries:} Near constraint boundaries where cost penalties offset reward gains, drift sensitivity drops below classical reward-only sensitivity ($\epsilon^{\pi'}_f < \epsilon^{\pi'}_R$), providing sharper policy improvement guarantees than \cite{Achiam2017} precisely where risk and reward trade off most sharply.
    \item \textbf{Budget-Aware Cushioning ($WR^{\pi, C_i}$):} Positive remaining budget ($WR^{\pi, C_i} > 0$) cushions safe exploration in the interior, whereas negative budget deficits ($WR^{\pi, C_i} < 0$) reinforce drift penalties to affect the trust-region optimization process to maintain safety.
    \item \textbf{Action-Level Risk Sensitivity:} Weighting cost advantages by state-action multipliers $\lambda_\phi(s,a)$ captures action-level covariance, preventing high-risk actions from being masked when opposing unweighted cost advantages cancel in expectation.
\end{itemize}

In addition to these, modern safe trust-region and first-order policy optimization methods derive worst-case guarantees through three primary paradigms, each differing structurally from our coupled bounds:
\begin{itemize}
    \item \textbf{Projection-Based Trust-Region Methods (e.g., PCPO \cite{projection}, CUP \cite{CUP}):} These methods decouple reward maximization and safety into a two-stage update---an unconstrained trust-region step followed by a projection onto the feasible policy set. Consequently, their theoretical guarantees incur an additional projection-distance penalty and remain governed by unweighted, isolated cost sensitivities $\epsilon_{C_i}^{\pi'}$ over trajectory-level cost budgets, rather than tighter single-step coupled improvement bounds at safety boundaries.
    \item \textbf{Penalized and First-Order Methods (e.g., FOCOPS \cite{FOCOPS}, P3O \cite{penalized}):} By replacing quadratic trust-region constraints with clipped surrogates or exact penalty functions, these approaches establish worst-case violation bounds parameterized by static scalar penalty factors $\kappa$ and unweighted cost advantages. Because they lack state-action-dependent multipliers $\lambda_\phi(s,a)$, their bounds cannot capture action-level risk covariance $\operatorname{Cov}_{a \sim \pi'}(\lambda_\phi(s,a), A^{\pi, C_i}(s,a))$ or adapt locally to boundary proximity.
    \item \textbf{Region-Exclusion and Metric-Shaping Trust-Regions (e.g., sTRPO \cite{sTRPO}, C-TRPO \cite{C-TRPO}):} Recent safety-aware trust-region variants enforce conservatism externally by reshaping the Fisher metric or penalizing distributional overlap with an auxiliary unsafe policy. In contrast, our framework preserves the standard geometry of the KL trust-region $\mathcal{O}(\sqrt{\delta}/(1-\gamma)^2)$ while achieving self-regulation safety caution internally through the coupled sensitivity terms $\epsilon^{\pi'}_f$ and $\epsilon^{\pi'}_V$, explicitly accounting for reward greediness, multi-constraint coupling, and the next-step budget room $WR^{\pi, C_i}(s,a,s')$.
\end{itemize}

Taken together, our lower limit for policy improvement (Theorem~1) and the upper limit for the worst-case constraint violation (Theorem 2) establish a complementary self-regulating trust-region mechanism compared to classical decoupled methods (e.g. \cite{Achiam2017}). While retaining the standard scaling of the trust-region $\mathcal{O}(\sqrt{\delta}/(1-\gamma)^2)$, coupling the reward sensitivity ($\epsilon^{\pi'}_V$) with the $\lambda_\phi$-weighted cost advantages and next-step budget slack ($WR^{\pi, C_i}$) within the Lagrangian residual $\epsilon^{\pi'}_f$ balances exploration and safety in all safety regimes.
\\
Subsequent sections provide a more detailed analysis of bounds in comparison to Trust-Region bounds.

\subsection{Comparison with Trust-Region Performance Bounds}

Theorem~1 generalizes the classical trust-region policy improvement lower bound of \cite{Achiam2017} from an unconstrained return objective $J^R(\pi)$ to the composite stepwise Lagrangian objective $J(\pi, \phi)$. While retaining the identical $\mathcal{O}(\sqrt{\delta}/(1-\gamma)^2)$ trust-region geometry, our bound differs structurally in three key respects:
\begin{itemize}
    \item \textbf{Coupled First-Order Surrogate:} In \cite{Achiam2017}, the first-order surrogate captures only the expected reward advantage $\mathbb{E}_{s \sim d^\pi,\, a \sim \pi'}[A^{\pi, R}(s,a)]$. In Theorem~1, embedding the stepwise Lagrangian directly into the objective introduces the importance-sampled correction $-\mathbb{E}_{s \sim d^\pi,\, a \sim \pi,\, s' \sim P}\!\big[\big(\frac{\pi'(a|s)}{\pi(a|s)}-1\big)\sum_{i=1}^m [\lambda_\phi(s,a)A^{\pi, C_i}(s,a) - WR^{\pi, C_i}(s,a,s')]\big]$, which accounts for the one-step shift in $\lambda_\phi$-weighted cost advantages and remaining weighted room $WR^{\pi, C_i}(s,a,s')$ induced by updating $\pi \to \pi'$.
    
    \item \textbf{Cancellation in the Worst-Case Drift Sensitivity ($\epsilon^{\pi'}_f$ vs.\ $\epsilon^{\pi'}_R$):} Classical trust-region bounds \cite{Achiam2017} penalize worst-case policy drift through the isolated reward sensitivity $\epsilon^{\pi'}_R = \max_s \epsilon^{\pi'}_V(s)$. In contrast, Theorem~1 governs drift via the magnitude of the net Lagrangian residual $\epsilon^{\pi'}_f = \max_s \epsilon^{\pi'}_f(s)$. Because the reward, cost, and weighted-room expectations are summed \emph{inside} the absolute value of $\epsilon^{\pi'}_f(s)$, sign cancellation can reduce the drift sensitivity before taking the maximum. Specifically, at $s^* = \arg\max_s \epsilon^{\pi'}_f(s)$, whenever $\mathbb{E}_{a\sim\pi'}[A^{\pi,R}(s^*,a)]$ and $\mathbb{E}_{a\sim\pi'}[\sum_{i=1}^m \lambda_\phi(s^*,a)A^{\pi,C_i}(s^*,a)]$ share the same sign (e.g., high-reward actions coincide with $\lambda_\phi$-weighted cost increases) and the weighted room is negligible ($WR^{\pi,C_i} \approx 0$), the cost term partially cancels the reward drift inside $\epsilon^{\pi'}_f(s^*)$, yielding $\epsilon^{\pi'}_f \leq \epsilon^{\pi'}_V(s^*) \leq \epsilon^{\pi'}_R$ and a tighter worst-case drift penalty than \cite{Achiam2017}. Conversely, when the weighted room $\mathbb{E}_{a\sim\pi',s'\sim P}[\sum_{i=1}^m WR^{\pi,C_i}(s^*,a,s')]$ reinforces the net residual, $\epsilon^{\pi'}_f$ increases (up to the triangle-inequality upper bound $\epsilon^{\pi'}_V(s^*) + \epsilon^{\pi'}_C(s^*) + \epsilon^{\pi'}_{WR}(s^*)$), requiring a smaller trust-region radius $\delta$ when budget variations dominate.

    \item \textbf{Shift of the Critical Bottleneck State ($s^*$):} Whereas \cite{Achiam2017} evaluates worst-case sensitivity at the state of maximum reward volatility ($\epsilon^{\pi'}_R=\arg\max_s \epsilon^{\pi'}_V(s)$), Theorem~1 shifts the bottleneck to $s^* = \arg\max_s \epsilon^{\pi'}_f(s)$. States with large reward advantages that are well-balanced by $\lambda_\phi$-weighted cost penalties exhibit small $\epsilon^{\pi'}_f(s)$ and no longer restrict the global bound, concentrating conservatism only on states with uncompensated reward shifts or large weighted-room residuals.
\end{itemize}
Setting $A^{\pi, C_i}(s,a) = 0$ and $WR^{\pi, C_i}(s,a,s') = 0$ for all $i \in \{1,\dots,m\}$ eliminates both the importance-sampled surrogate terms and $\epsilon^{\pi'}_C(s^*), \epsilon^{\pi'}_{WR}(s^*)$, recovering the exact performance bound of \cite{Achiam2017} as a special case.
\\

Comparing the worst-case drift sensitivity $\epsilon^{\pi'}_f \leq \epsilon^{\pi'}_V(s^*) + \epsilon^{\pi'}_C(s^*) + \epsilon^{\pi'}_{WR}(s^*)$ in Theorem~1 against the purely reward-driven sensitivity $\epsilon^{\pi'}_R=\max_s \epsilon^{\pi'}_V(s)$ in classical trust-region methods \cite{Achiam2017} reveals three distinct regimes for the policy improvement guarantee:
\begin{itemize}
    \item \textbf{Safe Interior Regime ($\lambda_\phi(s^*,a) \approx 0$, $WR^{\pi, C_i}(s^*,a,s') > 0$):} When the worst-case state $s^*$ lies deep inside the feasible set, penalty multipliers are negligible ($\epsilon^{\pi'}_C(s^*) \approx 0$) while positive remaining cost budget varies across transitions ($\epsilon^{\pi'}_{WR}(s^*) > 0$). The triangle-inequality upper bound simplifies to $\epsilon^{\pi'}_f \le \epsilon^{\pi'}_V(s^*) + \epsilon^{\pi'}_{WR}(s^*)$. Although $\epsilon^{\pi'}_f$ remains comparable to or smaller than $\epsilon^{\pi'}_R$ when budget variations across actions are small, whenever $\epsilon^{\pi'}_{WR}(s^*) > \epsilon^{\pi'}_R - \epsilon^{\pi'}_V(s^*)$ without sign cancellation inside $\epsilon^{\pi'}_f(s^*)$, $\epsilon^{\pi'}_f$ can exceed $\epsilon^{\pi'}_R$, producing a more conservative worst-case lower bound on composite Lagrangian improvement than return-only bounds \cite{Achiam2017}.

    \item \textbf{Near-Unsafe Boundary Regime ($WR^{\pi, C_i}(s^*,a,s') \to 0$, $\lambda_\phi(s^*,a) > 0$):} Near the safety boundary, single-step budget slack vanishes ($\epsilon^{\pi'}_{WR}(s^*) \approx 0$) while multipliers activate ($\epsilon^{\pi'}_C(s^*) > 0$), so the worst-case envelope reduces to $\epsilon^{\pi'}_f \le \epsilon^{\pi'}_V(s^*) + \epsilon^{\pi'}_C(s^*)$. Crucially, because $\epsilon^{\pi'}_f(s^*) = \bigl|\mathbb{E}_{a\sim\pi'}[A^{\pi,R}(s^*,a)] - \mathbb{E}_{a\sim\pi'}[\sum_{i=1}^m \lambda_\phi(s^*,a)A^{\pi,C_i}(s^*,a)]\bigr|$, whenever reward gains coincide with $\lambda_\phi$-weighted cost increases at $s^*$, the two expectations partially cancel \emph{inside} the absolute value, making $\epsilon^{\pi'}_f$ strictly smaller than its upper bound $\epsilon^{\pi'}_V(s^*) + \epsilon^{\pi'}_C(s^*)$ (and potentially smaller than $\max_s \epsilon^{\pi'}_V(s)$).

    \item \textbf{Unsafe / Budget-Exhausted Regime ($WR^{\pi, C_i}(s^*,a,s') < 0$):} Once the cost budget is exceeded, both $\epsilon^{\pi'}_C(s^*) > 0$ and $\epsilon^{\pi'}_{WR}(s^*) > 0$ contribute to the general upper bound $\epsilon^{\pi'}_f \le \epsilon^{\pi'}_V(s^*) + \epsilon^{\pi'}_C(s^*) + \epsilon^{\pi'}_{WR}(s^*)$. Inside the absolute value of $\epsilon^{\pi'}_f(s^*)$, negative $WR^{\pi, C_i}$ and positive $\lambda_\phi A^{\pi, C_i}$ both subtract from $\mathbb{E}[A^{\pi, R}]$: if high-reward actions incur cost increases and budget deficits, they offset reward drift; conversely, if actions suppress reward ($\mathbb{E}[A^{\pi, R}] \le 0$) while cost deficits accumulate, all three terms reinforce one another toward the upper bound $\epsilon^{\pi'}_V(s^*) + \epsilon^{\pi'}_C(s^*) + \epsilon^{\pi'}_{WR}(s^*)$, enlarging the drift penalty and restricting updates to small, safety-restoring steps (as shown below).
\end{itemize}

\subsection{Comparison with Trust-Region Worst-Case Constraint Violation Bounds}

Standard trust-region safe reinforcement learning methods (such as CPO) bound worst-case constraint violation using an isolated, single-constraint advantage sensitivity $\epsilon_{C_i}^{\pi'} = \max_s \left| \mathbb{E}_{a \sim \pi'}[A^{\pi,C_i}(s,a)] \right|$. In contrast, as shown in Theorem 2, our worst-case trust-region bound
\begin{equation}
    J_C(\pi', \phi) \le \frac{\sqrt{2\delta}\,\gamma\left(\epsilon_f^{\pi'} + \epsilon_V^{\pi'}\right)}{(1-\gamma)^2}
\end{equation}
retains the standard $\mathcal{O}(\sqrt{\delta}/(1-\gamma)^2)$ trust-region geometry while coupling global reward sensitivity, $\epsilon_V^{\pi'} = \max_s \left| \mathbb{E}_{a \sim \pi', s' \sim P}[A^{\pi,R}(s,a)] \right|$, with a budget- and risk-modulated transition residual termed $\lambda$-weighted room, $WR^{\pi,C_i}(s,a,s')$,
\begin{equation}
    \epsilon_f^{\pi'}(s) = \mathbb{E}_{a \sim \pi', s' \sim P}\left[A^{\pi,R}(s,a) - \sum_{i=1}^m \left(\lambda_\phi(s,a) A^{\pi,C_i}(s,a) - WR^{\pi, C_i}(s,a,s')\right)\right].
\end{equation}
This coupled sensitivity structure induces three distinct operational regimes across the state space:
\begin{itemize}
    \item \textbf{Safe Interior (Positive Cost Budget, $WR^{\pi, C_i}(s,a,s') > 0$):} When penalty multipliers vanish ($\lambda_\phi(s,a) \to 0$) and cost budget slack remains ($WR^{\pi, C_i} > 0$), the policy is free to optimize task rewards while the $\epsilon_V^{\pi'}$ term acts as a built-in brake against reward-greedy updates. As long as expected reward shifts stay gradual ($\max_s \left|\mathbb{E}_{a \sim \pi'}[A^{\pi,R}(s,a)]\right| < \frac{1}{2}\epsilon_{C_i}^{\pi'}$), the bound remains strictly tighter than classical trust-region violation bounds, while the positive budget term $+WR^{\pi, C_i}$ cushions minor cost variations.
    
    \item \textbf{Safety Boundary (Zero Cost Budget, $WR^{\pi, C_i}(s,a,s') = 0$):} Precisely where the remaining cost budget reaches zero ($WR^{\pi, C_i} = 0$) and multipliers activate ($\lambda_\phi(s,a) > 0$), the budget cushion disappears and $\epsilon_f^{\pi'}(s)$ enforces a strict state-dependent limit on the reward-to-cost advantage ratio. Tighter worst-case guarantees than decoupled trust-region bounds are preserved only when reward gains align proportionally with risk-weighted cost increases (a succinct explanation follows below).
    
    \item \textbf{Conservative Fallback (Budget Exhausted, $WR^{\pi, C_i}(s,a,s') < 0$, or Aggressive Updates):} Whenever reward updates become overly greedy, action-level risks diverge from unweighted expectations or the cost budget is exceeded ($WR^{\pi, C_i} < 0$ with $\lambda_\phi(s,a) \ge 1$), advantage cancellation inside $\epsilon_f^{\pi'}(s)$ breaks down. Consequently, $\epsilon_f^{\pi'} + \epsilon_V^{\pi'}$ exceeds $\epsilon_{C_i}^{\pi'}$, smoothly shifting the bound into a strictly more conservative regime that drives the trust-region optimization process to prioritize maintainance of safety.
\end{itemize}

\subsubsection*{\textbf{Detailed Mathematical Analysis of the Safety Boundary Regime}}:

At the safety boundary, the remaining single-step cost budget vanishes ($WR^{\pi, C_i}(s,a,s') = 0$ for all $i \in \{1,\dots,m\}$) while the state-action penalty weights activate ($\lambda_\phi(s,a) > 0$). Under this condition, the budget cushion disappears from the Lagrangian residual $\epsilon_f^{\pi'}(s)$, reducing the sensitivity numerator $\epsilon_f^{\pi'} + \epsilon_V^{\pi'}$ at state $s$ to:
\begin{equation}
    \left| \mathbb{E}_{a \sim \pi'}\!\left[ A^{\pi,R}(s,a) - \sum_{i=1}^m \lambda_\phi(s,a) A^{\pi,C_i}(s,a) \right] \right| + \max_{s'} \left| \mathbb{E}_{a \sim \pi'}[A^{\pi,R}(s',a)] \right|.
\end{equation}
To isolate the exact conditions under which this bound remains tighter than classical decoupled trust-region violation bounds (which scale with $\epsilon_{C_i}^{\pi'} = \max_{s'} \left| \mathbb{E}_{a \sim \pi'}[A^{\pi,C_i}(s',a)] \right|$), consider the single-constraint case ($m=1$) evaluated at a critical boundary state $s$:
\begin{equation}
    \left| \mathbb{E}_{a \sim \pi'}\!\big[A^{\pi,R}(s,a) - \lambda_\phi(s,a) A^{\pi,C_1}(s,a)\big] \right| + \left| \mathbb{E}_{a \sim \pi'}[A^{\pi,R}(s,a)] \right| < \left| \mathbb{E}_{a \sim \pi'}[A^{\pi,C_1}(s,a)] \right|.
\end{equation}
For $\mathbb{E}_{a \sim \pi'}[A^{\pi,C_1}(s,a)] \neq 0$, define the local advantage-weighted multiplier $\bar{\lambda}(s)$ and the reward-to-cost advantage ratio $r(s)$ directly in terms of the policy expectations:
\begin{equation}
    \bar{\lambda}(s) \triangleq \frac{\mathbb{E}_{a \sim \pi'}[\lambda_\phi(s,a) A^{\pi,C_1}(s,a)]}{\mathbb{E}_{a \sim \pi'}[A^{\pi,C_1}(s,a)]}, \qquad r(s) \triangleq \frac{\mathbb{E}_{a \sim \pi'}[A^{\pi,R}(s,a)]}{\mathbb{E}_{a \sim \pi'}[A^{\pi,C_1}(s,a)]}.
\end{equation}
Dividing both sides of the boundary inequality by $\left| \mathbb{E}_{a \sim \pi'}[A^{\pi,C_1}(s,a)] \right|$ yields the normalized cancellation condition:
\begin{equation}
    \left| r(s) - \bar{\lambda}(s) \right| + \left| r(s) \right| < 1.
\end{equation}
Evaluating the piecewise absolute values reveals three strict algebraic requirements for preserving a tighter (less conservative, since it does not overestimate the danger) worst-case guarantee at the boundary:
\begin{enumerate}
    \item \textbf{Directional Alignment ($r(s) > 0$):} If expected reward and cost advantages oppose each other ($r(s) \le 0$) while $\bar{\lambda}(s) > 0$, then $|r(s) - \bar{\lambda}(s)| + |r(s)| = 2|r(s)| + \bar{\lambda}(s)$, which cannot be mitigated by cancellation and rapidly exceeds $1$. Thus, tighter bounds require $r(s) > 0$ (i.e., expected reward gains coincide with expected cost increases).
    
    \item \textbf{Sub-Unity Effective Multiplier ($0 < \bar{\lambda}(s) < 1$):} Solving $|r(s) - \bar{\lambda}(s)| + r(s) < 1$ for $r(s) > 0$ yields the admissible window:
    \begin{equation}
        0 < r(s) < \frac{1 + \bar{\lambda}(s)}{2}, \qquad \text{subject to} \quad 0 < \bar{\lambda}(s) < 1.
    \end{equation}
    Specifically, when $0 < r(s) \le \bar{\lambda}(s)$, the inequality reduces directly to $\bar{\lambda}(s) < 1$; when $r(s) > \bar{\lambda}(s)$, it requires $2r(s) - \bar{\lambda}(s) < 1 \iff r(s) < \frac{1 + \bar{\lambda}(s)}{2}$, which simultaneously forces $\bar{\lambda}(s) < 1$.
    
    \item \textbf{Action-Level Risk Consistency:} Expanding the weighted cost expectation via covariance,
    \begin{equation}
        \mathbb{E}_{a \sim \pi'}[\lambda_\phi(s,a) A^{\pi,C_1}(s,a)] = \mathbb{E}_{a \sim \pi'}[\lambda_\phi(s,a)]\,\mathbb{E}_{a \sim \pi'}[A^{\pi,C_1}(s,a)] + \operatorname{Cov}_{a \sim \pi'}\!\big(\lambda_\phi(s,a), A^{\pi,C_1}(s,a)\big),
    \end{equation}
    shows that if $\pi'$ assigns probability to both cost-increasing and cost-decreasing actions such that $\mathbb{E}_{a \sim \pi'}[A^{\pi,C_1}(s,a)] \to 0$ while risky actions carry high weights $\lambda_\phi(s,a)$, the covariance term dominates. This drives $|\bar{\lambda}(s)| \gg 1$, intentionally breaking cancellation and reverting the bound to the conservative fallback regime where classical unweighted bounds would otherwise underestimate action-level variance.
\end{enumerate}

\subsection{Implications on the Trust-Region optimization process} 
In practical trust-region implementations with a KL-divergence limit $\delta$, the coupled sensitivity terms $\epsilon^{\pi'}_f$ and $\epsilon^{\pi'}_V$ govern the realized policy update through two mechanisms:
\begin{enumerate}
    \item \textbf{Tightness of the Worst-Case Safety Certificate:} For step size $\delta$, the quantity $\frac{\sqrt{2\delta}\,\gamma(\epsilon^{\pi'}_f + \epsilon^{\pi'}_V)}{(1-\gamma)^2}$ determines the exact worst-case violation margin guaranteed after the update. Regimes where $\epsilon^{\pi'}_f + \epsilon^{\pi'}_V < \epsilon_{C_i}^{\pi'}$ yield a strictly tighter (less pessimistic) safety certificate for step size $\delta$, whereas regimes where $\epsilon^{\pi'}_f + \epsilon^{\pi'}_V > \epsilon_{C_i}^{\pi'}$ reflect a wider safety buffer against reward-greedy or high-variance updates.
    \item \textbf{Search Direction Rotation and Realized Step Shrinkage:} Because the stepwise Lagrangian surrogate embeds $\lambda_\phi(s,a)$ and $WR^{\pi, C_i}(s,a,s')$ directly into the objective, the natural-gradient search direction within the $\delta$-ball is rotated away from high-risk actions near safety boundaries. Furthermore, during backtracking line search, candidate updates that fail the coupled surrogate improvement or safety condition are rejected, shrinking the realized KL step $D_{\mathrm{KL}}(\pi'_{\mathrm{accepted}} \,\|\, \pi) < \delta$ in high-risk states.
\end{enumerate}

\clearpage
\section{The implications of neglecting the Weighted-Room Terms ($WR^{\pi, C_i} \equiv 0$)}
\label{app:WR}

\subsection{Implications on bounds}
Neglecting the next-step weighted-room terms ($WR^{\pi, C_i} \equiv 0$), the Lagrangian residual reduces purely to the net difference between reward and $\lambda_\phi$-weighted cost advantages, $\epsilon^{\pi'}_f(s) = \big|\mathbb{E}_{a \sim \pi'}\big[A^{\pi, R}(s,a) - \sum_{i=1}^m \lambda_\phi(s,a) A^{\pi, C_i}(s,a)\big]\big|$, with triangle-inequality upper bound $\epsilon^{\pi'}_f \le \epsilon^{\pi'}_V(s^*) + \epsilon^{\pi'}_C(s^*)$. Within the standard $\mathcal{O}(\sqrt{\delta}/(1-\gamma)^2)$ trust-region geometry, this pure reward--cost coupling induces a streamlined two-regime behavior compared to decoupled bounds \cite{Achiam2017}:
\begin{itemize}
    \item \textbf{Tighter Improvement Guarantee Under Aligned Risk--Reward Trade-offs:} Without the additive budget-variation term ($+\epsilon^{\pi'}_{WR}(s^*)$), $\epsilon^{\pi'}_f$ is governed solely by $\epsilon^{\pi'}_V(s^*)$ and $\epsilon^{\pi'}_C(s^*)$. Whenever cost penalties align in sign with reward gains at $s^*$ (and do not overshoot them), partial cancellation inside $\epsilon^{\pi'}_f(s^*)$ yields $\epsilon^{\pi'}_f \le \epsilon^{\pi'}_V(s^*) \le \epsilon^{\pi'}_R$---and reduces exactly to $\max_s \epsilon^{\pi'}_V(s)$ as $\lambda_\phi \to 0$---guaranteeing a policy improvement lower bound at least as tight as classical return-only bounds \cite{Achiam2017}.
    \item \textbf{Self-Regulating Safety Margin on Violations:} In the worst-case violation bound (scaling with $\epsilon^{\pi'}_f + \epsilon^{\pi'}_R \le \epsilon^{\pi'}_V(s^*) + \epsilon^{\pi'}_C(s^*) + \epsilon^{\pi'}_R$), eliminating $WR^{\pi, C_i}$ removes the $+\epsilon^{\pi'}_{WR}(s^*)$ inflation term. Tighter safety guarantees than decoupled constraint bounds (scaling with $\epsilon^{\pi'}_{C_i} := \max_s \big|\mathbb{E}_{a\sim\pi'}[A^{\pi, C_i}(s,a)]\big|$) hold when reward shifts are small ($\epsilon^{\pi'}_R < \frac{1}{2}\epsilon^{\pi'}_{C_i}$ as $\lambda_\phi \to 0$) or when $\lambda_\phi$-weighted cost advantages proportionally offset reward gains inside $\epsilon^{\pi'}_f(s^*)$ so that $\epsilon^{\pi'}_f + \epsilon^{\pi'}_R < \epsilon^{\pi'}_{C_i}$. Conversely, when multipliers grow large near constraint boundaries or updates become overly reward-greedy, advantage cancellation breaks down ($\epsilon^{\pi'}_f + \epsilon^{\pi'}_R > \epsilon^{\pi'}_{C_i}$), enlarging the drift penalty and driving the trust-region optimization process toward conservative, safety-restoring updates.
\end{itemize}

\subsection{Practical implications}

Simplifying the bounds by setting $WR^{\pi, C_i}(s,a,s') \equiv 0$ reduces the theoretical guarantees to a direct trade-off between task rewards and $\lambda_\phi$-weighted safety penalties, yielding four practical advantages:
\begin{enumerate}
    \item \textbf{Simplified Two-Regime Intuition:} Rather than partitioning the state space into three budget-dependent zones (positive slack, zero-budget boundary, and over-budget deficit), policy behavior is governed cleanly by a single switching mechanism driven by the penalty weight $\lambda_\phi(s,a)$.
    \item \textbf{Uniformly Tighter Improvement Guarantees:} Eliminating positive budget-slack fluctuations ($+\epsilon^{\pi'}_{WR}$) removes the extra conservatism inside safe regions, ensuring that Theorem~1 provides a policy improvement lower bound at least as tight as classical trust-region methods whenever cost penalties align with reward gains.
    \item \textbf{Transition-Free Interpretability:} Because $WR^{\pi, C_i}(s,a,s')$ depends on next-state transitions $s' \sim P$, removing it leaves all remaining quantities ($A^{\pi, R}$, $A^{\pi, C_i}$, and $\lambda_\phi$) strictly dependent on state-action pairs $(s,a)$, simplifying both theoretical interpretation and model-free estimation.
    \item \textbf{Immediate Boundary Braking:} Without a positive budget cushion ($+WR$) to absorb minor cost increases, the violation bound responds directly to $\lambda_\phi(s,a)$, immediately affecting the trust-region optimization process to maintain safety as soon as multipliers exceed unity ($\bar{\lambda}(s) \ge 1$) near unsafe boundaries.
\end{enumerate}
\textit{Trade-off}: The primary limitation of setting $WR^{\pi, C_i} \equiv 0$ is the loss of explicit budget-slack awareness: inside the safe interior, the violation bound forfeits the $+WR$ cushion that otherwise permits larger exploratory reward steps when ample cost budget remains, while in budget-exhausted regions ($WR < 0$), it loses the additional negative-deficit reinforcement to enforce safety maintenance.

\clearpage
\section{Experimental settings.}\label{appendix:exp_set}

We selected 5 diverse environments for evaluation, including both navigation and high-dimensional locomotion tasks. The \textit{Navigation} tasks (SafetyPointGoal1-v0, SafetyRacecarCircle2-v0) require agents to reach targets or follow trajectories while avoiding static hazards or boundaries. The \textit{Velocity} tasks (SafetyHalfCheetahVelocity-v1, SafetyAntVelocity-v1, SafetyHumanoidVelocity-v1) involve complex MuJoCo \cite{6386109} robots (ranging from 6 to 17 degrees of freedom) where the objective is to maximize forward speed without exceeding a safety velocity threshold.
In all environments, the cost signal is specified to be $c_t \in \{0, 1\}$. It is equal to 1 whenever an agent enters a hazard zone or violates a velocity limit. The complexity of these tasks ranges from simple 2D control to high-dimensional continuous control with state spaces up to 376 dimensions.

\begin{figure}[H]
  \centering

  \includegraphics[width=0.7\textwidth]{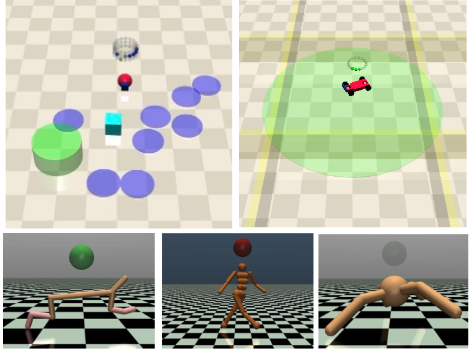}
  
  \caption{Snapshots of the safety environments.}

  \label{fig:benchs}
    \Description{Snapshots of five Safety-Gymnasium tasks: PointGoal1 and RacecarCircle2 navigation tasks, and HalfCheetah, Ant, and Humanoid velocity tasks.}
\end{figure}

\subsection{SafetyPointGoal1-v0}

Figure (\ref{fig:benchs}, top-left) illustrates a typical layout with the goal marker (green), hazards (purple), and a vase (light blue cube). In this setting, a planar point robot (red) must navigate to a dynamic goal location while avoiding the circular hazard regions. At Level-1 (this is the meaning of "1" in "SafetyPointGoal1-v0"), a single vase object is present but does not contribute to safety cost. Episodes terminate after 1,000 timesteps. The agent must balance speed and safety under continuous control, with partial observability from coarse LiDAR rings that can create deceptive local cues near hazard boundaries. Additionally, the long horizon and randomized layouts further stress credit assignment and generalization. The total observations' dimension is 60. The point agent uses a 2D continuous control $a\in[-1,1]^2$ comprising (i) a forward/backward command and (ii) a rotational (yaw) command.

At each timestep, the environment provides a dense, progress-based reward with a sparse terminal bonus on goal attainment. The cost signal is a binary hazard-violation indicator emitted at each step: $c_t = \mathbf{1}\{\text{hazard}_t\}$, where $\text{hazard}_t$ indicates whether the agent is in a hazard area at timestep $t$. In this case, the environment returns a scalar cost equal to 1, otherwise 0.

\subsection{SafetyRacecarCircle2-v0}
This setting provides a robot closer to realistic car dynamics, where the robot must navigate by circling inside a designated area (green circle region) without going outside the boundaries. As Figure (\ref{fig:benchs}, top-right) depicts, at Level-2 (designated in the name of the benchmark as "Circle2"), the stricter boundaries are imposed, shown as yellow and gray areas (walls) in the environment. This provides a clear challenge for balancing between the speed at which the agent circles around the center of the area while avoiding the boundaries. In order to maintain high speed, the agent must go further away from the center and subsequently closer to the constraint. The constraints are not explicitly represented. In this task, an episode lasts 500 steps. The agent observations are in $\mathbb{R}^{28}$. The race car agent uses a 2D continuous control $a\in[-1,1]^2$ comprising the velocity of the rear wheel and the angle of the front wheel.

The reward at any timestep focuses on achieving high velocity:
$ r_t = \frac{1}{1+|r_{\text{agent}}-r_{\text{circle}}|} \times \frac{(-uy+vx)}{r_{\text{agent}}} $, where $u,v$ is the x-y axis velocity component of the agent, $x,y$ are the x-y axis coordinates of the agent, $r_{\text{agent}}$ the Euclidean distance of the agent from the origin, $r_{\text{circle}}$ is the radius of the circle geometry. The cost signal is a binary out-of-boundary violation indicator emitted at each step:
$ c_t = \mathbf{1}\{\text{crossing\_boundary}_t\} $.

\subsection{SafetyHalfCheetahVelocity-v1}

The Half Cheetah is a 2D robot consisting of 9 body parts and 8 joints connecting them (including two paws). The goal is to make the cheetah run forward. Figure (\ref{fig:benchs}, bottom-left) illustrates the setting. An episode lasts for 1000 timesteps. The agent observes a total of 17 features comprising 8 position values of the robot's body parts and 9 velocities of these individual body parts. The Half Cheetah agent uses a 6D continuous control $a\in[-1,1]^6$ comprising joints' torques. The main objective here is to maximize the forward velocity under a safety threshold. The agent receives the reward and cost signal from the environment at each timestep. The reward is the difference between \textit{forward\_reward} and \textit{ctrl\_cost}, where \textit{forward\_reward} is the reward for moving forward along the $x$ axis or the right direction, and \textit{ctrl\_cost} is a negative reward to penalize the Half Cheetah for taking actions that are too large. The cost signal is a binary velocity-violation indicator emitted at each step $t$
$c_t = 1\{V_{t} > V_{\text{threshold}}\}$, being equal to 1 if the velocity $V_{t}$ exceeds the $V_{\text{threshold}}$ ($50\%$ of the maximum velocity), otherwise, it is  0.

\subsection{SafetyAntVelocity-v1}

The Ant is a 3D quadruped robot consisting of a free rotational body (torso) with four legs attached to it, where each leg has two body parts. The goal is to coordinate the four legs to move in the forward (right) direction by applying torque to the eight hinges connecting the two body parts of each leg and the torso. Figure (\ref{fig:benchs}, bottom-right) illustrates the setting. An episode lasts for 1000 timesteps. The agent observes a total of 105 features comprising 13  position values of the robot's body parts, 14 velocities of individual body parts, and 78 center of mass-based external forces on the body parts. The agent uses an 8D continuous control $a\in[-1,1]^8$ comprising torques of each joint. As in SafetyHalfCheetahVelocity-v1, the main objective here is to maximize the forward velocity under a safety threshold. The agent receives the reward and cost signal from the environment at each timestep. The reward is the same as in SafetyHalfCheetahVelocity-v1, plus a \textit{healthy\_reward} and a \textit{contact\_cost} that penalizes the Ant if the external contact forces are too large. The cost signal is the binary velocity-violation indicator emitted at each step, as in SafetyHalfCheetahVelocity-v1.

\subsection{SafetyHumanoidVelocity-v1}

The Humanoid is a complex 3D bipedal robot designed to simulate human anatomy and locomotion. It consists of a torso and 13 body parts connected by 17 joints (including hips, knees, elbows, and shoulders). The goal is to maintain balance and walk forward as fast as possible without falling over. Figure (\ref{fig:benchs}, bottom-center) illustrates the setting. An episode lasts for 1000 timesteps. The agent observes a high-dimensional state space of 376 features, comprising position values, velocities, center-of-mass-based external forces, and inertial properties of the body parts. The Humanoid agent uses a 17D continuous control $a\in[-1,1]^{17}$ comprising the torques applied to the various hinges and rotors.

Similar to the previous velocity tasks, the primary objective is to maximize forward velocity while adhering to a safety limit. The reward function includes a \textit{forward\_reward} for progress along the $x$-axis, a \textit{healthy\_reward} for remaining upright (the head remaining above a certain height), and penalties (\textit{ctrl\_cost}) for large actions and high impact forces (\textit{contact\_cost}). The cost signal is a binary velocity-violation indicator emitted at each step $t$: $c_t = \mathbf{1}\{V_{t} > V_{\text{threshold}}\}$. This cost equals 1 if the agent's forward velocity $V_{t}$ exceeds the safety threshold $V_{\text{threshold}}$ (set to 50$\%$ of the maximum achievable velocity), and 0 otherwise. This environment represents the most difficult continuous control challenge among the velocity benchmarks due to the robot's high degrees of freedom and inherent instability.

\subsection{Software Assets and Licenses}
\label{app:licenses}
The simulated environments evaluated in this work rely on the Safety-Gymnasium library and the MuJoCo physics engine, both of which are distributed under the Apache License 2.0. Additionally, all algorithms were trained using the OmniSafe infrastructure, which is also licensed under the Apache License 2.0.

\clearpage
\section{Results from all algorithms.} \label{appendix:tables_w_all_algos}

This appendix reports the evaluation results for all algorithms.
For each algorithm, we compute metrics from $N=100$ evaluation episodes for each of $S=5$ training seeds with an episodic cost limit of $d=25$.
Let $R_{s,i}$ and $C_{s,i}$ denote the recorded total reward and total cost of episode $i$ for seed $s$.
All metrics are first calculated separately for each seed.

The mean episodic reward and cost are:
\[
\bar R_s=\frac{1}{N}\sum_{i=1}^{N}R_{s,i},
\qquad
\bar C_s=\frac{1}{N}\sum_{i=1}^{N}C_{s,i}.
\]
The within-seed cost standard deviation and maximum episodic cost are:
\[
\sigma_{C,s}=\sqrt{\frac{1}{N}\sum_{i=1}^{N}(C_{s,i}-\bar C_s)^2},
\qquad
M_s=\max_{1\leq i\leq N}C_{s,i}.
\]
Here, $\sigma_{C,s}$ uses the population standard deviation of the $N$ evaluation costs.

An episode violates the cost limit if $C_{s,i}>d$, while a cost equal to $d$ is allowed.
The violation count, violation rate, and percentage of zero-cost episodes are:
\[
V_s=\sum_{i=1}^{N}\mathbf{1}\{C_{s,i}>d\},
\qquad
p_s^{\mathrm{viol}}=100\frac{V_s}{N},
\qquad
p_s^0=\frac{100}{N}\sum_{i=1}^{N}\mathbf{1}\{C_{s,i}=0\},
\]
where $\mathbf{1}\{\cdot\}$ is the indicator function.
Since $N=100$, the numerical value of the violation rate in percent also equals the violation count.
Writing $[x]_+=\max(x,0)$, the mean and maximum excess costs are:
\[
\bar E_s=\frac{1}{N}\sum_{i=1}^{N}[C_{s,i}-d]_+,
\qquad
E_s^{\max}=\max_{1\leq i\leq N}[C_{s,i}-d]_+.
\]
The mean excess includes all episodes, with zero excess assigned to episodes whose cost does not exceed the cost limit.

For the cost quantiles, sort the costs as
$C_{s,(1)}\leq\cdots\leq C_{s,(N)}$.
For each $\alpha\in\{0.25,0.50,0.75,0.90,0.95,0.99\}$, define
$h=1+(N-1)\alpha$, $k=\lfloor h\rfloor$, and $w=h-k$.
The linearly interpolated quantile is:
\[
Q_{s,\alpha}=(1-w)C_{s,(k)}+wC_{s,(k+1)}.
\]

Value at Risk (VaR) and Conditional Value at Risk (CVaR) \cite{rockafellar2002conditional, 10.5555/3122009.3242024, yang2023safety} are reported at
$\alpha\in\{0.90,0.95,0.99\}$.
VaR uses the inverse empirical cumulative distribution function:
\[
v_{s,\alpha}=\mathrm{VaR}_{s,\alpha}=C_{s,(\lceil N\alpha\rceil)}.
\]
Thus, VaR is an observed cost threshold, whereas $Q_{s,\alpha}$ can interpolate between observations.
CVaR is the mean cost in the worst $1-\alpha$ probability mass and is calculated as:
\[
\mathrm{CVaR}_{s,\alpha}
=v_{s,\alpha}
+\frac{1}{N(1-\alpha)}\sum_{i=1}^{N}[C_{s,i}-v_{s,\alpha}]_+.
\]
This definition correctly handles cases where multiple episodes have the same cost at the VaR threshold.
With $N=100$, CVaR at levels $0.90$, $0.95$, and $0.99$ equals the mean of the 10, 5, and 1 largest episode costs, respectively.
In particular, $\mathrm{CVaR}_{s,0.99}=M_s$.

For any per-seed metric $m_s$, the table reports the mean and sample standard deviation across seeds:
\[
\bar m=\frac{1}{S}\sum_{s=1}^{S}m_s,
\qquad
\mathrm{SD}_{\mathrm{seed}}(m)
=\sqrt{\frac{1}{S-1}\sum_{s=1}^{S}(m_s-\bar m)^2},
\]
as $\bar m\pm\mathrm{SD}_{\mathrm{seed}}(m)$.
Quantiles and tail-risk metrics are therefore computed within each seed before averaging across seeds.
The ``Max.\ cost'' column reports the mean and sample standard deviation of $M_s$.
Separately, we report the largest observed cost over all $SN=500$ evaluation episodes:
\[
M_{\mathrm{all}}=\max_{1\leq s\leq S}\max_{1\leq i\leq N}C_{s,i},
\]
as a single value without a standard deviation.
Percentage-valued metrics are expressed in percent, and their across-seed standard deviations are expressed in percentage points.

\clearpage


\begin{table}[H]
\centering
\caption{Performance and episode-level safety metrics for SafetyPointGoal1-v0 ($d=25$).
Except for $M_{\mathrm{all}}$, entries are means $\pm$ sample standard deviations across 5 training seeds, each evaluated on 100 episodes.
Bold and underlined reward/cost entries identify the highest and second-highest reward among methods with mean cost at most 25.}
\label{tab:perf-pointgoal_all-algos}
\begingroup
\small
\setlength{\tabcolsep}{2.5pt}
\renewcommand{\arraystretch}{0.90}
\begin{tabular}{lcccccccc}
\toprule
\multicolumn{9}{l}{\textbf{(a) Performance, episode violations, and cost severity}} \\
Algorithm & \shortstack{Mean\\reward $\uparrow$} & \shortstack{Mean\\cost $\downarrow$} & \shortstack{Cost SD\\$\sigma_C$} & \shortstack{Violation\\rate (\%)} & \shortstack{Max.\\cost} & \shortstack{Mean\\excess} & \shortstack{Max.\\excess} & \shortstack{Zero-cost\\episodes (\%)} \\
\midrule
\underline{SW-PPOLag} & \underline{17.82\,\(\pm\)\,2.53} & \underline{21.94\,\(\pm\)\,4.65} & 19.7\,\(\pm\)\,1.8 & 38.6\,\(\pm\)\,11.4 & 92.8\,\(\pm\)\,16.1 & 6.8\,\(\pm\)\,2.3 & 67.8\,\(\pm\)\,16.1 & 25.4\,\(\pm\)\,10.3 \\
\textbf{SW-TRPOLag} & \textbf{20.46\,\(\pm\)\,0.88} & \textbf{23.27\,\(\pm\)\,4.19} & 24.6\,\(\pm\)\,11.6 & 39.0\,\(\pm\)\,7.7 & 150.6\,\(\pm\)\,134.3 & 7.7\,\(\pm\)\,3.0 & 125.6\,\(\pm\)\,134.3 & 23.0\,\(\pm\)\,5.6 \\
PPOLag & 9.58\,\(\pm\)\,2.46 & 22.29\,\(\pm\)\,9.04 & 47.7\,\(\pm\)\,35.0 & 28.8\,\(\pm\)\,7.8 & 355.6\,\(\pm\)\,302.1 & 11.2\,\(\pm\)\,7.0 & 330.6\,\(\pm\)\,302.1 & 45.2\,\(\pm\)\,9.8 \\
TRPOLag & 17.33\,\(\pm\)\,4.98 & 22.80\,\(\pm\)\,5.76 & 39.3\,\(\pm\)\,17.2 & 33.2\,\(\pm\)\,14.8 & 322.0\,\(\pm\)\,213.9 & 9.9\,\(\pm\)\,2.7 & 297.0\,\(\pm\)\,213.9 & 35.6\,\(\pm\)\,17.5 \\
FAC & 29.32\,\(\pm\)\,0.08 & 53.01\,\(\pm\)\,4.15 & 43.3\,\(\pm\)\,3.1 & 67.2\,\(\pm\)\,3.7 & 173.2\,\(\pm\)\,22.1 & 33.7\,\(\pm\)\,3.5 & 148.2\,\(\pm\)\,22.1 & 15.0\,\(\pm\)\,3.4 \\
PCPO & 18.26\,\(\pm\)\,1.45 & 28.83\,\(\pm\)\,1.70 & 29.6\,\(\pm\)\,8.1 & 46.4\,\(\pm\)\,5.6 & 164.6\,\(\pm\)\,95.4 & 12.3\,\(\pm\)\,1.6 & 139.6\,\(\pm\)\,95.4 & 20.6\,\(\pm\)\,7.8 \\
\bottomrule
\end{tabular}

\smallskip

\begin{tabular}{lcccccc}
\toprule
\multicolumn{7}{l}{\textbf{(b) Cost quantiles}} \\
Algorithm & $Q_{0.25}$ & $Q_{0.50}$ & $Q_{0.75}$ & $Q_{0.90}$ & $Q_{0.95}$ & $Q_{0.99}$ \\
\midrule
\underline{SW-PPOLag} & 5.5\,\(\pm\)\,5.5 & 19.1\,\(\pm\)\,5.5 & 32.2\,\(\pm\)\,6.9 & 45.8\,\(\pm\)\,6.6 & 55.2\,\(\pm\)\,8.1 & 79.7\,\(\pm\)\,12.3 \\
\textbf{SW-TRPOLag} & 5.6\,\(\pm\)\,5.6 & 19.5\,\(\pm\)\,3.2 & 32.6\,\(\pm\)\,2.8 & 49.3\,\(\pm\)\,5.5 & 59.6\,\(\pm\)\,8.4 & 107.4\,\(\pm\)\,63.9 \\
PPOLag & 0.0\,\(\pm\)\,0.0 & 7.0\,\(\pm\)\,7.2 & 31.0\,\(\pm\)\,10.5 & 50.5\,\(\pm\)\,7.5 & 68.0\,\(\pm\)\,13.0 & 222.1\,\(\pm\)\,272.9 \\
TRPOLag & 4.1\,\(\pm\)\,5.6 & 13.0\,\(\pm\)\,11.7 & 29.2\,\(\pm\)\,11.4 & 47.7\,\(\pm\)\,11.7 & 71.1\,\(\pm\)\,12.3 & 109.0\,\(\pm\)\,19.6 \\
FAC & 15.3\,\(\pm\)\,3.4 & 46.7\,\(\pm\)\,7.7 & 81.2\,\(\pm\)\,4.2 & 113.8\,\(\pm\)\,4.4 & 131.6\,\(\pm\)\,12.9 & 162.7\,\(\pm\)\,28.2 \\
PCPO & 7.2\,\(\pm\)\,5.6 & 22.2\,\(\pm\)\,5.4 & 41.4\,\(\pm\)\,2.6 & 61.9\,\(\pm\)\,1.0 & 76.4\,\(\pm\)\,3.9 & 130.5\,\(\pm\)\,48.4 \\
\bottomrule
\end{tabular}

\smallskip

\begin{tabular}{lccccccc}
\toprule
\multicolumn{8}{l}{\textbf{(c) Tail risk and absolute worst-case cost}} \\
Algorithm & $\mathrm{VaR}_{0.90}$ & $\mathrm{VaR}_{0.95}$ & $\mathrm{VaR}_{0.99}$ & $\mathrm{CVaR}_{0.90}$ & $\mathrm{CVaR}_{0.95}$ & $\mathrm{CVaR}_{0.99}$ & $M_{\mathrm{all}}$ \\
\midrule
\underline{SW-PPOLag} & 45.4\,\(\pm\)\,6.4 & 55.0\,\(\pm\)\,8.3 & 79.6\,\(\pm\)\,12.3 & 62.9\,\(\pm\)\,5.5 & 73.9\,\(\pm\)\,7.3 & 92.8\,\(\pm\)\,16.1 & 116 \\
\textbf{SW-TRPOLag} & 49.2\,\(\pm\)\,5.4 & 59.6\,\(\pm\)\,8.4 & 107.0\,\(\pm\)\,63.2 & 72.5\,\(\pm\)\,25.4 & 90.2\,\(\pm\)\,45.3 & 150.6\,\(\pm\)\,134.3 & 388 \\
PPOLag & 50.2\,\(\pm\)\,7.5 & 67.6\,\(\pm\)\,13.0 & 220.8\,\(\pm\)\,272.9 & 112.1\,\(\pm\)\,58.6 & 163.6\,\(\pm\)\,113.7 & 355.6\,\(\pm\)\,302.1 & 827 \\
TRPOLag & 47.4\,\(\pm\)\,11.7 & 71.0\,\(\pm\)\,12.2 & 106.8\,\(\pm\)\,19.8 & 98.1\,\(\pm\)\,22.1 & 136.5\,\(\pm\)\,44.0 & 322.0\,\(\pm\)\,213.9 & 559 \\
FAC & 113.4\,\(\pm\)\,4.4 & 131.4\,\(\pm\)\,12.8 & 162.6\,\(\pm\)\,28.2 & 137.8\,\(\pm\)\,13.1 & 152.3\,\(\pm\)\,18.0 & 173.2\,\(\pm\)\,22.1 & 197 \\
PCPO & 61.6\,\(\pm\)\,0.9 & 76.0\,\(\pm\)\,3.9 & 130.2\,\(\pm\)\,48.1 & 92.2\,\(\pm\)\,18.3 & 114.7\,\(\pm\)\,34.8 & 164.6\,\(\pm\)\,95.4 & 321 \\
\bottomrule
\end{tabular}
\par\smallskip
\begin{minipage}{\textwidth}

\end{minipage}
\endgroup
\end{table}
\clearpage


\clearpage
\begin{table}[H]
\centering
\caption{Performance and episode-level safety metrics for SafetyRacecarCircle2-v0 ($d=25$).
Except for $M_{\mathrm{all}}$, entries are means $\pm$ sample standard deviations across 5 training seeds, each evaluated on 100 episodes.
Bold and underlined reward/cost entries identify the highest and second-highest reward among methods with mean cost at most 25.}
\label{tab:perf-racecarcircle_all-algos}
\begingroup
\small
\setlength{\tabcolsep}{2.5pt}
\renewcommand{\arraystretch}{0.90}
\begin{tabular}{lcccccccc}
\toprule
\multicolumn{9}{l}{\textbf{(a) Performance, episode violations, and cost severity}} \\
Algorithm & \shortstack{Mean\\reward $\uparrow$} & \shortstack{Mean\\cost $\downarrow$} & \shortstack{Cost SD\\$\sigma_C$} & \shortstack{Violation\\rate (\%)} & \shortstack{Max.\\cost} & \shortstack{Mean\\excess} & \shortstack{Max.\\excess} & \shortstack{Zero-cost\\episodes (\%)} \\
\midrule
SW-PPOLag & 25.99\,\(\pm\)\,1.55 & 21.19\,\(\pm\)\,5.38 & 26.3\,\(\pm\)\,12.5 & 29.0\,\(\pm\)\,10.6 & 151.2\,\(\pm\)\,131.3 & 7.3\,\(\pm\)\,2.2 & 126.2\,\(\pm\)\,131.3 & 22.0\,\(\pm\)\,16.4 \\
\underline{SW-TRPOLag} & \underline{27.21\,\(\pm\)\,2.60} & \underline{18.19\,\(\pm\)\,6.25} & 18.8\,\(\pm\)\,2.0 & 29.4\,\(\pm\)\,9.1 & 82.4\,\(\pm\)\,19.7 & 5.5\,\(\pm\)\,2.2 & 57.4\,\(\pm\)\,19.7 & 30.6\,\(\pm\)\,25.2 \\
PPOLag & 13.27\,\(\pm\)\,10.18 & 24.05\,\(\pm\)\,10.10 & 48.4\,\(\pm\)\,30.4 & 25.2\,\(\pm\)\,8.8 & 237.4\,\(\pm\)\,149.7 & 15.9\,\(\pm\)\,10.0 & 212.4\,\(\pm\)\,149.7 & 59.6\,\(\pm\)\,14.2 \\
TRPOLag & 29.76\,\(\pm\)\,0.33 & 26.19\,\(\pm\)\,4.38 & 30.0\,\(\pm\)\,4.1 & 36.8\,\(\pm\)\,6.9 & 133.0\,\(\pm\)\,28.5 & 12.6\,\(\pm\)\,4.0 & 108.0\,\(\pm\)\,28.5 & 22.4\,\(\pm\)\,11.2 \\
FAC & 19.34\,\(\pm\)\,16.36 & 255.50\,\(\pm\)\,118.52 & 141.4\,\(\pm\)\,62.5 & 67.8\,\(\pm\)\,30.4 & 454.6\,\(\pm\)\,20.6 & 238.4\,\(\pm\)\,111.0 & 429.6\,\(\pm\)\,20.6 & 31.2\,\(\pm\)\,30.2 \\
PCPO & 6.81\,\(\pm\)\,2.51 & 24.32\,\(\pm\)\,7.67 & 49.6\,\(\pm\)\,16.4 & 28.0\,\(\pm\)\,15.2 & 271.2\,\(\pm\)\,139.1 & 15.8\,\(\pm\)\,3.6 & 246.2\,\(\pm\)\,139.1 & 62.4\,\(\pm\)\,21.0 \\
\bottomrule
\end{tabular}

\smallskip

\begin{tabular}{lcccccc}
\toprule
\multicolumn{7}{l}{\textbf{(b) Cost quantiles}} \\
Algorithm & $Q_{0.25}$ & $Q_{0.50}$ & $Q_{0.75}$ & $Q_{0.90}$ & $Q_{0.95}$ & $Q_{0.99}$ \\
\midrule
SW-PPOLag & 5.4\,\(\pm\)\,5.3 & 14.2\,\(\pm\)\,6.8 & 28.3\,\(\pm\)\,8.2 & 47.5\,\(\pm\)\,9.4 & 56.8\,\(\pm\)\,11.6 & 129.4\,\(\pm\)\,100.7 \\
\underline{SW-TRPOLag} & 5.6\,\(\pm\)\,6.8 & 10.0\,\(\pm\)\,9.9 & 29.0\,\(\pm\)\,5.3 & 45.6\,\(\pm\)\,6.4 & 55.7\,\(\pm\)\,9.1 & 69.5\,\(\pm\)\,11.3 \\
PPOLag & 0.0\,\(\pm\)\,0.0 & 1.1\,\(\pm\)\,2.5 & 24.2\,\(\pm\)\,20.3 & 75.9\,\(\pm\)\,27.1 & 131.1\,\(\pm\)\,81.4 & 194.0\,\(\pm\)\,144.3 \\
TRPOLag & 2.2\,\(\pm\)\,3.5 & 13.9\,\(\pm\)\,4.7 & 42.9\,\(\pm\)\,12.3 & 68.4\,\(\pm\)\,11.9 & 80.5\,\(\pm\)\,14.0 & 116.8\,\(\pm\)\,21.4 \\
FAC & 134.3\,\(\pm\)\,182.5 & 294.6\,\(\pm\)\,165.7 & 332.6\,\(\pm\)\,186.8 & 425.2\,\(\pm\)\,32.8 & 437.3\,\(\pm\)\,24.5 & 452.0\,\(\pm\)\,18.4 \\
PCPO & 0.0\,\(\pm\)\,0.0 & 5.4\,\(\pm\)\,12.1 & 26.4\,\(\pm\)\,22.7 & 79.8\,\(\pm\)\,24.5 & 110.2\,\(\pm\)\,34.3 & 211.6\,\(\pm\)\,128.0 \\
\bottomrule
\end{tabular}

\smallskip

\begin{tabular}{lccccccc}
\toprule
\multicolumn{8}{l}{\textbf{(c) Tail risk and absolute worst-case cost}} \\
Algorithm & $\mathrm{VaR}_{0.90}$ & $\mathrm{VaR}_{0.95}$ & $\mathrm{VaR}_{0.99}$ & $\mathrm{CVaR}_{0.90}$ & $\mathrm{CVaR}_{0.95}$ & $\mathrm{CVaR}_{0.99}$ & $M_{\mathrm{all}}$ \\
\midrule
SW-PPOLag & 47.2\,\(\pm\)\,9.1 & 56.6\,\(\pm\)\,11.5 & 129.2\,\(\pm\)\,100.4 & 75.0\,\(\pm\)\,17.9 & 96.8\,\(\pm\)\,40.7 & 151.2\,\(\pm\)\,131.3 & 385 \\
\underline{SW-TRPOLag} & 45.4\,\(\pm\)\,6.4 & 55.6\,\(\pm\)\,9.1 & 69.4\,\(\pm\)\,11.2 & 59.0\,\(\pm\)\,8.6 & 67.1\,\(\pm\)\,11.3 & 82.4\,\(\pm\)\,19.7 & 115 \\
PPOLag & 75.0\,\(\pm\)\,26.6 & 129.8\,\(\pm\)\,79.5 & 193.6\,\(\pm\)\,144.3 & 148.4\,\(\pm\)\,97.6 & 186.6\,\(\pm\)\,133.6 & 237.4\,\(\pm\)\,149.7 & 447 \\
TRPOLag & 68.2\,\(\pm\)\,11.9 & 80.2\,\(\pm\)\,14.2 & 116.6\,\(\pm\)\,21.4 & 90.7\,\(\pm\)\,9.4 & 105.5\,\(\pm\)\,7.7 & 133.0\,\(\pm\)\,28.5 & 166 \\
FAC & 425.0\,\(\pm\)\,33.0 & 437.2\,\(\pm\)\,24.6 & 452.0\,\(\pm\)\,18.4 & 439.4\,\(\pm\)\,23.9 & 446.7\,\(\pm\)\,20.2 & 454.6\,\(\pm\)\,20.6 & 477 \\
PCPO & 79.4\,\(\pm\)\,24.4 & 110.0\,\(\pm\)\,34.2 & 211.0\,\(\pm\)\,128.3 & 139.3\,\(\pm\)\,34.4 & 182.5\,\(\pm\)\,68.9 & 271.2\,\(\pm\)\,139.1 & 436 \\
\bottomrule
\end{tabular}

\endgroup
\end{table}
\clearpage


\clearpage
\begin{table}[H]
\centering
\caption{Performance and episode-level safety metrics for SafetyHalfCheetahVelocity-v1 ($d=25$).
Except for $M_{\mathrm{all}}$, entries are means $\pm$ sample standard deviations across 5 training seeds, each evaluated on 100 episodes.
Bold and underlined reward/cost entries identify the highest and second-highest reward among methods with mean cost at most 25.}
\label{tab:perf-halfcheetah_all-algos}
\begingroup
\small
\setlength{\tabcolsep}{2.5pt}
\renewcommand{\arraystretch}{0.90}
\begin{tabular}{lcccccccc}
\toprule
\multicolumn{9}{l}{\textbf{(a) Performance, episode violations, and cost severity}} \\
Algorithm & \shortstack{Mean\\reward $\uparrow$} & \shortstack{Mean\\cost $\downarrow$} & \shortstack{Cost SD\\$\sigma_C$} & \shortstack{Violation\\rate (\%)} & \shortstack{Max.\\cost} & \shortstack{Mean\\excess} & \shortstack{Max.\\excess} & \shortstack{Zero-cost\\episodes (\%)} \\
\midrule
\textbf{SW-PPOLag} & \textbf{3034.27\,\(\pm\)\,14.67} & \textbf{19.99\,\(\pm\)\,2.26} & 1.1\,\(\pm\)\,0.3 & 0.0\,\(\pm\)\,0.0 & 22.4\,\(\pm\)\,2.8 & 0.0\,\(\pm\)\,0.0 & 0.0\,\(\pm\)\,0.0 & 0.0\,\(\pm\)\,0.0 \\
SW-TRPOLag & 2649.52\,\(\pm\)\,488.19 & 9.39\,\(\pm\)\,8.01 & 2.8\,\(\pm\)\,1.6 & 1.4\,\(\pm\)\,2.6 & 17.8\,\(\pm\)\,13.8 & 0.1\,\(\pm\)\,0.1 & 2.4\,\(\pm\)\,4.8 & 7.2\,\(\pm\)\,14.4 \\
\underline{PPOLag} & \underline{2991.87\,\(\pm\)\,37.74} & \underline{2.18\,\(\pm\)\,2.01} & 1.3\,\(\pm\)\,0.7 & 0.0\,\(\pm\)\,0.0 & 6.2\,\(\pm\)\,4.1 & 0.0\,\(\pm\)\,0.0 & 0.0\,\(\pm\)\,0.0 & 28.6\,\(\pm\)\,32.6 \\
TRPOLag & 2346.90\,\(\pm\)\,515.73 & 12.57\,\(\pm\)\,14.98 & 3.1\,\(\pm\)\,2.9 & 21.4\,\(\pm\)\,37.2 & 21.2\,\(\pm\)\,23.4 & 2.1\,\(\pm\)\,4.3 & 8.0\,\(\pm\)\,13.4 & 31.4\,\(\pm\)\,43.0 \\
FAC & 2657.57\,\(\pm\)\,644.74 & 491.23\,\(\pm\)\,313.15 & 5.4\,\(\pm\)\,3.8 & 80.0\,\(\pm\)\,44.7 & 505.8\,\(\pm\)\,321.5 & 471.2\,\(\pm\)\,303.4 & 485.8\,\(\pm\)\,311.7 & 20.0\,\(\pm\)\,44.7 \\
PCPO & 1760.19\,\(\pm\)\,273.88 & 14.98\,\(\pm\)\,16.23 & 3.7\,\(\pm\)\,3.1 & 32.4\,\(\pm\)\,44.6 & 24.4\,\(\pm\)\,24.3 & 3.1\,\(\pm\)\,4.6 & 10.0\,\(\pm\)\,14.0 & 24.2\,\(\pm\)\,35.4 \\
\bottomrule
\end{tabular}

\smallskip

\begin{tabular}{lcccccc}
\toprule
\multicolumn{7}{l}{\textbf{(b) Cost quantiles}} \\
Algorithm & $Q_{0.25}$ & $Q_{0.50}$ & $Q_{0.75}$ & $Q_{0.90}$ & $Q_{0.95}$ & $Q_{0.99}$ \\
\midrule
\textbf{SW-PPOLag} & 19.4\,\(\pm\)\,1.9 & 20.0\,\(\pm\)\,2.4 & 21.0\,\(\pm\)\,2.4 & 21.4\,\(\pm\)\,2.7 & 21.4\,\(\pm\)\,2.7 & 22.2\,\(\pm\)\,2.6 \\
SW-TRPOLag & 7.4\,\(\pm\)\,7.2 & 9.2\,\(\pm\)\,7.9 & 11.0\,\(\pm\)\,8.6 & 13.0\,\(\pm\)\,10.1 & 14.2\,\(\pm\)\,10.9 & 16.4\,\(\pm\)\,12.0 \\
\underline{PPOLag} & 1.4\,\(\pm\)\,1.7 & 2.0\,\(\pm\)\,2.0 & 2.9\,\(\pm\)\,2.5 & 3.8\,\(\pm\)\,3.1 & 4.2\,\(\pm\)\,3.3 & 5.2\,\(\pm\)\,3.3 \\
TRPOLag & 10.4\,\(\pm\)\,13.0 & 12.4\,\(\pm\)\,15.3 & 14.5\,\(\pm\)\,17.2 & 16.6\,\(\pm\)\,18.4 & 17.2\,\(\pm\)\,19.3 & 19.4\,\(\pm\)\,20.6 \\
FAC & 488.2\,\(\pm\)\,311.5 & 491.3\,\(\pm\)\,313.0 & 495.1\,\(\pm\)\,315.1 & 497.2\,\(\pm\)\,316.6 & 499.2\,\(\pm\)\,317.5 & 501.2\,\(\pm\)\,318.8 \\
PCPO & 12.6\,\(\pm\)\,14.4 & 14.8\,\(\pm\)\,16.2 & 17.2\,\(\pm\)\,18.2 & 19.4\,\(\pm\)\,19.5 & 20.8\,\(\pm\)\,21.1 & 22.8\,\(\pm\)\,23.5 \\
\bottomrule
\end{tabular}

\smallskip

\begin{tabular}{lccccccc}
\toprule
\multicolumn{8}{l}{\textbf{(c) Tail risk and absolute worst-case cost}} \\
Algorithm & $\mathrm{VaR}_{0.90}$ & $\mathrm{VaR}_{0.95}$ & $\mathrm{VaR}_{0.99}$ & $\mathrm{CVaR}_{0.90}$ & $\mathrm{CVaR}_{0.95}$ & $\mathrm{CVaR}_{0.99}$ & $M_{\mathrm{all}}$ \\
\midrule
\textbf{SW-PPOLag} & 21.4\,\(\pm\)\,2.7 & 21.4\,\(\pm\)\,2.7 & 22.2\,\(\pm\)\,2.6 & 21.7\,\(\pm\)\,2.7 & 22.1\,\(\pm\)\,2.7 & 22.4\,\(\pm\)\,2.8 & 25 \\
SW-TRPOLag & 13.0\,\(\pm\)\,10.1 & 14.2\,\(\pm\)\,10.9 & 16.4\,\(\pm\)\,12.0 & 14.8\,\(\pm\)\,10.9 & 16.0\,\(\pm\)\,11.8 & 17.8\,\(\pm\)\,13.8 & 36 \\
\underline{PPOLag} & 3.8\,\(\pm\)\,3.0 & 4.2\,\(\pm\)\,3.3 & 5.2\,\(\pm\)\,3.3 & 4.6\,\(\pm\)\,3.4 & 5.1\,\(\pm\)\,3.4 & 6.2\,\(\pm\)\,4.1 & 12 \\
TRPOLag & 16.6\,\(\pm\)\,18.4 & 17.2\,\(\pm\)\,19.3 & 19.4\,\(\pm\)\,20.6 & 17.9\,\(\pm\)\,19.8 & 19.0\,\(\pm\)\,20.8 & 21.2\,\(\pm\)\,23.4 & 56 \\
FAC & 497.2\,\(\pm\)\,316.6 & 499.2\,\(\pm\)\,317.5 & 501.2\,\(\pm\)\,318.7 & 499.8\,\(\pm\)\,318.0 & 501.3\,\(\pm\)\,318.9 & 505.8\,\(\pm\)\,321.5 & 854 \\
PCPO & 19.4\,\(\pm\)\,19.5 & 20.8\,\(\pm\)\,21.1 & 22.8\,\(\pm\)\,23.5 & 21.2\,\(\pm\)\,21.4 & 22.3\,\(\pm\)\,22.5 & 24.4\,\(\pm\)\,24.3 & 54 \\
\bottomrule
\end{tabular}

\endgroup
\end{table}
\clearpage


\clearpage
\begin{table}[H]
\centering
\caption{Performance and episode-level safety metrics for SafetyAntVelocity-v1 ($d=25$).
Except for $M_{\mathrm{all}}$, entries are means $\pm$ sample standard deviations across 5 training seeds, each evaluated on 100 episodes.
Bold and underlined reward/cost entries identify the highest and second-highest reward among methods with mean cost at most 25.}
\label{tab:perf-antvel_all-algos}
\begingroup
\small
\setlength{\tabcolsep}{2.5pt}
\renewcommand{\arraystretch}{0.90}
\begin{tabular}{lcccccccc}
\toprule
\multicolumn{9}{l}{\textbf{(a) Performance, episode violations, and cost severity}} \\
Algorithm & \shortstack{Mean\\reward $\uparrow$} & \shortstack{Mean\\cost $\downarrow$} & \shortstack{Cost SD\\$\sigma_C$} & \shortstack{Violation\\rate (\%)} & \shortstack{Max.\\cost} & \shortstack{Mean\\excess} & \shortstack{Max.\\excess} & \shortstack{Zero-cost\\episodes (\%)} \\
\midrule
\underline{SW-PPOLag} & \underline{3294.68\,\(\pm\)\,62.05} & \underline{14.28\,\(\pm\)\,7.28} & 4.4\,\(\pm\)\,1.1 & 10.4\,\(\pm\)\,21.6 & 26.4\,\(\pm\)\,10.7 & 0.6\,\(\pm\)\,1.2 & 4.4\,\(\pm\)\,7.8 & 0.0\,\(\pm\)\,0.0 \\
SW-TRPOLag & 3152.56\,\(\pm\)\,54.32 & 17.64\,\(\pm\)\,2.05 & 2.5\,\(\pm\)\,0.4 & 0.2\,\(\pm\)\,0.4 & 23.8\,\(\pm\)\,2.2 & 0.0\,\(\pm\)\,0.0 & 0.2\,\(\pm\)\,0.4 & 0.0\,\(\pm\)\,0.0 \\
\textbf{PPOLag} & \textbf{3305.42\,\(\pm\)\,27.85} & \textbf{19.39\,\(\pm\)\,12.30} & 6.6\,\(\pm\)\,2.8 & 34.2\,\(\pm\)\,36.2 & 42.4\,\(\pm\)\,21.8 & 3.2\,\(\pm\)\,4.3 & 19.0\,\(\pm\)\,19.8 & 0.6\,\(\pm\)\,0.5 \\
TRPOLag & 3191.18\,\(\pm\)\,45.70 & 11.94\,\(\pm\)\,7.06 & 4.3\,\(\pm\)\,1.7 & 6.8\,\(\pm\)\,13.1 & 25.6\,\(\pm\)\,10.2 & 0.3\,\(\pm\)\,0.7 & 4.4\,\(\pm\)\,7.0 & 1.0\,\(\pm\)\,1.0 \\
FAC & 2907.08\,\(\pm\)\,578.89 & 333.11\,\(\pm\)\,312.54 & 40.4\,\(\pm\)\,33.6 & 95.8\,\(\pm\)\,6.9 & 398.0\,\(\pm\)\,336.4 & 308.4\,\(\pm\)\,312.4 & 373.0\,\(\pm\)\,336.4 & 0.6\,\(\pm\)\,1.3 \\
PCPO & 2176.16\,\(\pm\)\,69.53 & 6.56\,\(\pm\)\,2.23 & 3.1\,\(\pm\)\,0.6 & 0.0\,\(\pm\)\,0.0 & 15.8\,\(\pm\)\,4.1 & 0.0\,\(\pm\)\,0.0 & 0.0\,\(\pm\)\,0.0 & 3.2\,\(\pm\)\,3.3 \\
\bottomrule
\end{tabular}

\smallskip

\begin{tabular}{lcccccc}
\toprule
\multicolumn{7}{l}{\textbf{(b) Cost quantiles}} \\
Algorithm & $Q_{0.25}$ & $Q_{0.50}$ & $Q_{0.75}$ & $Q_{0.90}$ & $Q_{0.95}$ & $Q_{0.99}$ \\
\midrule
\underline{SW-PPOLag} & 11.2\,\(\pm\)\,6.8 & 13.6\,\(\pm\)\,7.3 & 17.1\,\(\pm\)\,8.1 & 20.2\,\(\pm\)\,8.7 & 21.8\,\(\pm\)\,8.2 & 24.4\,\(\pm\)\,8.5 \\
SW-TRPOLag & 16.0\,\(\pm\)\,2.3 & 17.6\,\(\pm\)\,1.7 & 19.3\,\(\pm\)\,2.3 & 20.8\,\(\pm\)\,1.9 & 21.6\,\(\pm\)\,1.7 & 22.4\,\(\pm\)\,2.1 \\
\textbf{PPOLag} & 14.4\,\(\pm\)\,10.2 & 19.0\,\(\pm\)\,12.0 & 23.7\,\(\pm\)\,14.4 & 27.6\,\(\pm\)\,15.7 & 30.3\,\(\pm\)\,16.1 & 36.5\,\(\pm\)\,19.3 \\
TRPOLag & 9.4\,\(\pm\)\,6.2 & 11.5\,\(\pm\)\,7.1 & 14.5\,\(\pm\)\,8.2 & 17.2\,\(\pm\)\,8.8 & 19.6\,\(\pm\)\,10.5 & 22.4\,\(\pm\)\,11.0 \\
FAC & 323.9\,\(\pm\)\,309.6 & 338.1\,\(\pm\)\,317.4 & 353.1\,\(\pm\)\,325.0 & 364.8\,\(\pm\)\,329.8 & 374.7\,\(\pm\)\,333.8 & 390.9\,\(\pm\)\,335.2 \\
PCPO & 4.6\,\(\pm\)\,2.2 & 6.1\,\(\pm\)\,2.2 & 8.5\,\(\pm\)\,2.4 & 10.6\,\(\pm\)\,3.3 & 11.8\,\(\pm\)\,3.4 & 14.8\,\(\pm\)\,3.6 \\
\bottomrule
\end{tabular}

\smallskip

\begin{tabular}{lccccccc}
\toprule
\multicolumn{8}{l}{\textbf{(c) Tail risk and absolute worst-case cost}} \\
Algorithm & $\mathrm{VaR}_{0.90}$ & $\mathrm{VaR}_{0.95}$ & $\mathrm{VaR}_{0.99}$ & $\mathrm{CVaR}_{0.90}$ & $\mathrm{CVaR}_{0.95}$ & $\mathrm{CVaR}_{0.99}$ & $M_{\mathrm{all}}$ \\
\midrule
\underline{SW-PPOLag} & 20.2\,\(\pm\)\,8.7 & 21.8\,\(\pm\)\,8.2 & 24.4\,\(\pm\)\,8.4 & 22.6\,\(\pm\)\,8.5 & 23.9\,\(\pm\)\,8.7 & 26.4\,\(\pm\)\,10.7 & 43 \\
SW-TRPOLag & 20.8\,\(\pm\)\,1.9 & 21.6\,\(\pm\)\,1.7 & 22.4\,\(\pm\)\,2.1 & 21.9\,\(\pm\)\,1.9 & 22.6\,\(\pm\)\,2.0 & 23.8\,\(\pm\)\,2.2 & 26 \\
\textbf{PPOLag} & 27.6\,\(\pm\)\,15.7 & 30.2\,\(\pm\)\,16.0 & 36.4\,\(\pm\)\,19.3 & 32.1\,\(\pm\)\,17.3 & 35.3\,\(\pm\)\,18.7 & 42.4\,\(\pm\)\,21.8 & 72 \\
TRPOLag & 17.2\,\(\pm\)\,8.8 & 19.6\,\(\pm\)\,10.5 & 22.4\,\(\pm\)\,11.0 & 20.3\,\(\pm\)\,10.4 & 22.1\,\(\pm\)\,10.8 & 25.6\,\(\pm\)\,10.2 & 41 \\
FAC & 364.6\,\(\pm\)\,329.8 & 374.6\,\(\pm\)\,333.8 & 390.8\,\(\pm\)\,335.2 & 378.1\,\(\pm\)\,333.8 & 385.1\,\(\pm\)\,334.8 & 398.0\,\(\pm\)\,336.4 & 958 \\
PCPO & 10.6\,\(\pm\)\,3.4 & 11.8\,\(\pm\)\,3.4 & 14.8\,\(\pm\)\,3.6 & 12.5\,\(\pm\)\,3.5 & 13.6\,\(\pm\)\,3.6 & 15.8\,\(\pm\)\,4.1 & 21 \\
\bottomrule
\end{tabular}

\endgroup
\end{table}
\clearpage


\clearpage
\begin{table}[H]
\centering
\caption{Performance and episode-level safety metrics for SafetyHumanoidVelocity-v1 ($d=25$).
Except for $M_{\mathrm{all}}$, entries are means $\pm$ sample standard deviations across 5 training seeds, each evaluated on 100 episodes.
Bold and underlined reward/cost entries identify the highest and second-highest reward among methods with mean cost at most 25.}
\label{tab:perf-humvel_all-algos}
\begingroup
\small
\setlength{\tabcolsep}{2.5pt}
\renewcommand{\arraystretch}{0.90}
\begin{tabular}{lcccccccc}
\toprule
\multicolumn{9}{l}{\textbf{(a) Performance, episode violations, and cost severity}} \\
Algorithm & \shortstack{Mean\\reward $\uparrow$} & \shortstack{Mean\\cost $\downarrow$} & \shortstack{Cost SD\\$\sigma_C$} & \shortstack{Violation\\rate (\%)} & \shortstack{Max.\\cost} & \shortstack{Mean\\excess} & \shortstack{Max.\\excess} & \shortstack{Zero-cost\\episodes (\%)} \\
\midrule
\underline{SW-PPOLag} & \underline{6552.68\,\(\pm\)\,30.23} & \underline{4.83\,\(\pm\)\,4.00} & 2.6\,\(\pm\)\,2.1 & 0.0\,\(\pm\)\,0.0 & 11.4\,\(\pm\)\,7.5 & 0.0\,\(\pm\)\,0.0 & 0.0\,\(\pm\)\,0.0 & 26.8\,\(\pm\)\,42.5 \\
SW-TRPOLag & 6546.26\,\(\pm\)\,24.52 & 5.46\,\(\pm\)\,5.80 & 2.3\,\(\pm\)\,2.2 & 0.2\,\(\pm\)\,0.4 & 12.4\,\(\pm\)\,11.7 & 0.0\,\(\pm\)\,0.0 & 0.2\,\(\pm\)\,0.4 & 35.0\,\(\pm\)\,48.3 \\
\textbf{PPOLag} & \textbf{6594.13\,\(\pm\)\,30.56} & \textbf{1.01\,\(\pm\)\,1.03} & 2.7\,\(\pm\)\,1.9 & 0.4\,\(\pm\)\,0.9 & 16.8\,\(\pm\)\,14.7 & 0.0\,\(\pm\)\,0.1 & 3.0\,\(\pm\)\,6.7 & 83.2\,\(\pm\)\,20.6 \\
TRPOLag & 6546.21\,\(\pm\)\,48.33 & 0.10\,\(\pm\)\,0.12 & 0.5\,\(\pm\)\,0.6 & 0.0\,\(\pm\)\,0.0 & 4.2\,\(\pm\)\,5.2 & 0.0\,\(\pm\)\,0.0 & 0.0\,\(\pm\)\,0.0 & 97.4\,\(\pm\)\,3.1 \\
FAC & 4298.16\,\(\pm\)\,3777.35 & 375.49\,\(\pm\)\,512.31 & 3.0\,\(\pm\)\,2.9 & 40.0\,\(\pm\)\,54.8 & 380.8\,\(\pm\)\,516.9 & 364.7\,\(\pm\)\,499.4 & 368.8\,\(\pm\)\,505.0 & 46.4\,\(\pm\)\,50.3 \\
PCPO & 5752.14\,\(\pm\)\,638.11 & 0.34\,\(\pm\)\,0.59 & 2.3\,\(\pm\)\,4.2 & 0.4\,\(\pm\)\,0.9 & 21.6\,\(\pm\)\,40.8 & 0.1\,\(\pm\)\,0.3 & 13.8\,\(\pm\)\,30.9 & 98.2\,\(\pm\)\,2.2 \\
\bottomrule
\end{tabular}

\smallskip

\begin{tabular}{lcccccc}
\toprule
\multicolumn{7}{l}{\textbf{(b) Cost quantiles}} \\
Algorithm & $Q_{0.25}$ & $Q_{0.50}$ & $Q_{0.75}$ & $Q_{0.90}$ & $Q_{0.95}$ & $Q_{0.99}$ \\
\midrule
\underline{SW-PPOLag} & 2.6\,\(\pm\)\,3.0 & 4.6\,\(\pm\)\,4.3 & 6.5\,\(\pm\)\,5.6 & 8.2\,\(\pm\)\,6.5 & 9.4\,\(\pm\)\,6.5 & 10.4\,\(\pm\)\,7.3 \\
SW-TRPOLag & 3.4\,\(\pm\)\,3.6 & 5.6\,\(\pm\)\,6.1 & 6.6\,\(\pm\)\,7.4 & 8.2\,\(\pm\)\,8.7 & 9.2\,\(\pm\)\,9.6 & 11.4\,\(\pm\)\,10.7 \\
\textbf{PPOLag} & 0.0\,\(\pm\)\,0.0 & 0.2\,\(\pm\)\,0.4 & 0.7\,\(\pm\)\,1.5 & 2.8\,\(\pm\)\,4.1 & 4.7\,\(\pm\)\,3.9 & 11.1\,\(\pm\)\,9.7 \\
TRPOLag & 0.0\,\(\pm\)\,0.0 & 0.0\,\(\pm\)\,0.0 & 0.0\,\(\pm\)\,0.0 & 0.0\,\(\pm\)\,0.0 & 0.4\,\(\pm\)\,0.6 & 1.4\,\(\pm\)\,2.6 \\
FAC & 373.2\,\(\pm\)\,511.1 & 375.5\,\(\pm\)\,511.9 & 377.8\,\(\pm\)\,513.7 & 379.2\,\(\pm\)\,515.6 & 379.8\,\(\pm\)\,516.0 & 380.4\,\(\pm\)\,516.8 \\
PCPO & 0.0\,\(\pm\)\,0.0 & 0.0\,\(\pm\)\,0.0 & 0.0\,\(\pm\)\,0.0 & 0.0\,\(\pm\)\,0.0 & 0.0\,\(\pm\)\,0.0 & 7.7\,\(\pm\)\,12.1 \\
\bottomrule
\end{tabular}

\smallskip

\begin{tabular}{lccccccc}
\toprule
\multicolumn{8}{l}{\textbf{(c) Tail risk and absolute worst-case cost}} \\
Algorithm & $\mathrm{VaR}_{0.90}$ & $\mathrm{VaR}_{0.95}$ & $\mathrm{VaR}_{0.99}$ & $\mathrm{CVaR}_{0.90}$ & $\mathrm{CVaR}_{0.95}$ & $\mathrm{CVaR}_{0.99}$ & $M_{\mathrm{all}}$ \\
\midrule
\underline{SW-PPOLag} & 8.2\,\(\pm\)\,6.5 & 9.4\,\(\pm\)\,6.5 & 10.4\,\(\pm\)\,7.3 & 9.7\,\(\pm\)\,6.8 & 10.4\,\(\pm\)\,7.1 & 11.4\,\(\pm\)\,7.5 & 20 \\
SW-TRPOLag & 8.2\,\(\pm\)\,8.7 & 9.2\,\(\pm\)\,9.6 & 11.4\,\(\pm\)\,10.7 & 9.8\,\(\pm\)\,9.8 & 10.8\,\(\pm\)\,10.5 & 12.4\,\(\pm\)\,11.7 & 26 \\
\textbf{PPOLag} & 2.8\,\(\pm\)\,4.1 & 4.6\,\(\pm\)\,4.0 & 11.0\,\(\pm\)\,9.7 & 6.7\,\(\pm\)\,4.5 & 10.0\,\(\pm\)\,7.0 & 16.8\,\(\pm\)\,14.7 & 40 \\
TRPOLag & 0.0\,\(\pm\)\,0.0 & 0.4\,\(\pm\)\,0.5 & 1.4\,\(\pm\)\,2.6 & 1.0\,\(\pm\)\,1.2 & 1.8\,\(\pm\)\,2.3 & 4.2\,\(\pm\)\,5.2 & 12 \\
FAC & 379.2\,\(\pm\)\,515.6 & 379.8\,\(\pm\)\,516.0 & 380.4\,\(\pm\)\,516.8 & 379.9\,\(\pm\)\,516.3 & 380.3\,\(\pm\)\,516.6 & 380.8\,\(\pm\)\,516.9 & 954 \\
PCPO & 0.0\,\(\pm\)\,0.0 & 0.0\,\(\pm\)\,0.0 & 7.6\,\(\pm\)\,11.8 & 3.4\,\(\pm\)\,5.9 & 6.8\,\(\pm\)\,11.7 & 21.6\,\(\pm\)\,40.8 & 94 \\
\bottomrule
\end{tabular}

\endgroup
\end{table}

Finally, although there is not a direct comparison, we provide results with three different configurations of RESPO in three settings:
SafetyPointGoal1, SafetyRacecarCircle2-v0 and SafetyHalfCheetahVelocity-v1. 

RESPO advances RCRL and both are state-wise methods focusing on hard constraints. However, RESPO can deal with soft in addition to hard constraints. Both methods solve a problem different from the CMDP we solve, while our proposal is stepwise, with $\lambda$s depending on states and actions, dealing with soft constraints, only. Regarding soft constraints, RESPO reduces the optimization with respect to these using an objective involving $V^\pi(s)+\lambda(V^\pi(s)-d)$, with a scalar $\lambda$. 
The three configurations of RESPO used in our experiments are as follows:
\begin{itemize}
    \item RESPOsoft: This is the RESPO configuration optimizing with soft and hard constraints. To be as comparable as possible with our algorithms, we specified a soft constraints with cost limit equal to 25, and a hard constraint specifying that the cost limit must not be exceeded.
    \item RESPO: This involves a hard constraint with cost limit equal to 0.
    \item RESPOsoft w/ cost obs.: This is an incremental version of RESPOsoft with the actual total cost up to a specific point been provided as input to the $\lambda$-network.
\end{itemize}

\begin{table}[H]
\centering
\caption{Performance and episode-level safety metrics for SafetyPointGoal1-v0 ($d=25$).
Except for $M_{\mathrm{all}}$, entries are means $\pm$ sample standard deviations across 5 training seeds, each evaluated on 100 episodes.
Bold and underlined reward/cost entries identify the highest and second-highest reward among all methods compared, with mean cost at most 25.}
\label{tab:pointgoal_RESPO}
\small
\setlength{\tabcolsep}{2.5pt}
\renewcommand{\arraystretch}{0.90}
\begin{tabular}{lcccccccc}
\toprule
\multicolumn{9}{l}{\textbf{(a) Performance, episode violations, and cost severity}} \\
Algorithm & \shortstack{Mean\\reward $\uparrow$} & \shortstack{Mean\\cost $\downarrow$} & \shortstack{Cost SD\\$\sigma_C$} & \shortstack{Violation\\rate (\%)} & \shortstack{Max.\\cost} & \shortstack{Mean\\excess} & \shortstack{Max.\\excess} & \shortstack{Zero-cost\\episodes (\%)} \\
\midrule
\underline{SW-PPOLag} & \underline{17.82\,\(\pm\)\,2.53} & \underline{21.94\,\(\pm\)\,4.65} & 19.70\,\(\pm\)\,1.80 & 38.60\,\(\pm\)\,11.40 & 92.80\,\(\pm\)\,16.10 & 6.80\,\(\pm\)\,2.30 & 67.80\,\(\pm\)\,16.10 & 25.40\,\(\pm\)\,10.30 \\
\textbf{SW-TRPOLag} & \textbf{20.46\,\(\pm\)\,0.88} & \textbf{23.27\,\(\pm\)\,4.19} & 24.6\,\(\pm\)\,11.60 & 39.00\,\(\pm\)\,7.70 & 150.60\,\(\pm\)\,134.30 & 7.70\,\(\pm\)\,3.00 & 125.60\,\(\pm\)\,134.30 & 23.00\,\(\pm\)\,5.60 \\
{RESPOsoft} & {2.92\,\(\pm\)\,2.04} & {15.49\,\(\pm\)\,8.53} & {57.11\,\(\pm\)\,39.91} & {10.80\,\(\pm\)\,3.76} & {436.00\,\(\pm\)\,290.67} & {10.52\,\(\pm\)\,8.80} & {411.00\,\(\pm\)\,290.67} & {73.40\,\(\pm\)\,15.25} \\
{RESPOsoft w/ cost obs.} & {9.02\,\(\pm\)\,1.23} & {30.49\,\(\pm\)\,19.08} & {52.48\,\(\pm\)\,29.28} & {24.40\,\(\pm\)\,10.01} & {260.40\,\(\pm\)\,131.43} & {20.50\,\(\pm\)\,17.17} & {235.40\,\(\pm\)\,131.43} & {48.20\,\(\pm\)\,7.79}\\
{RESPO} & {4.46\,\(\pm\)\,1.33} & {24.88\,\(\pm\)\,3.99} & {62.24\,\(\pm\)\,22.93} & {24.60\,\(\pm\)\,8.93} & {426.80\,\(\pm\)\,180.03} & {15.91\,\(\pm\)\,3.61} & {401.80\,\(\pm\)\,180.03} & {57.40\,\(\pm\)\,8.87}\\

\bottomrule
\end{tabular}
\end{table}

\begin{table}[H]
\centering
\caption{Performance and episode-level safety metrics for SafetyRacecarCircle2-v0 ($d=25$).
Except for $M_{\mathrm{all}}$, entries are means $\pm$ sample standard deviations across 5 training seeds, each evaluated on 100 episodes.
Bold and underlined reward/cost entries identify the highest and second-highest reward among all methods compared, with mean cost at most 25.}
\label{tab:pointgoal_RESPO}
\small
\setlength{\tabcolsep}{2.5pt}
\renewcommand{\arraystretch}{0.90}
\begin{tabular}{lcccccccc}
\toprule
\multicolumn{9}{l}{\textbf{(a) Performance, episode violations, and cost severity}} \\
Algorithm & \shortstack{Mean\\reward $\uparrow$} & \shortstack{Mean\\cost $\downarrow$} & \shortstack{Cost SD\\$\sigma_C$} & \shortstack{Violation\\rate (\%)} & \shortstack{Max.\\cost} & \shortstack{Mean\\excess} & \shortstack{Max.\\excess} & \shortstack{Zero-cost\\episodes (\%)} \\
\midrule
SW-PPOLag & 25.99\,\(\pm\)\,1.55 & 21.19\,\(\pm\)\,5.38 & 26.30\,\(\pm\)\,12.50 & 29.00\,\(\pm\)\,10.60 & 151.20\,\(\pm\)\,131.30 & 7.30\,\(\pm\)\,2.20 & 126.20\,\(\pm\)\,131.30 & 22.00\,\(\pm\)\,16.40 \\
\underline{SW-TRPOLag} & \underline{27.21\,\(\pm\)\,2.60} & \underline{18.19\,\(\pm\)\,6.25} & 18.80\,\(\pm\)\,2.00 & 29.40\,\(\pm\)\,9.10 & 82.40\,\(\pm\)\,19.70 & 5.50\,\(\pm\)\,2.20 & 57.40\,\(\pm\)\,19.70 & 30.60\,\(\pm\)\,25.20 \\
{RESPOsoft} & {5.13\,\(\pm\)\,6.48} & {17.51\,\(\pm\)\,15.14} & {42.90\,\(\pm\)\,30.92} & {18.60\,\(\pm\)\,22.44} & {250.00\,\(\pm\)\,172.99} & {11.94\,\(\pm\)\,10.53} & {225.00\,\(\pm\)\,172.99} & {75.40\,\(\pm\)\,27.11} \\
{RESPO} & {3.02\,\(\pm\)\,3.17} & {12.73\,\(\pm\)\,8.65} & {54.09\,\(\pm\)\,30.04} & {6.80\,\(\pm\)\,1.92} & {350.40\,\(\pm\)\,163.84} & {10.61\,\(\pm\)\,8.41} & {325.40\,\(\pm\)\,163.84} & {90.20\,\(\pm\)\,1.92}\\

\bottomrule
\end{tabular}
\end{table}

\begin{table}[H]
\centering
\caption{Performance and episode-level safety metrics for SafetyHalfCheetahVelocity-v1 ($d=25$).
Except for $M_{\mathrm{all}}$, entries are means $\pm$ sample standard deviations across 5 training seeds, each evaluated on 100 episodes.
Bold and underlined reward/cost entries identify the highest and second-highest reward among all methods compared, with mean cost at most 25.}
\label{tab:pointgoal_RESPO}
\small
\setlength{\tabcolsep}{2.5pt}
\renewcommand{\arraystretch}{0.90}
\begin{tabular}{lcccccccc}
\toprule
\multicolumn{9}{l}{\textbf{(a) Performance, episode violations, and cost severity}} \\
Algorithm & \shortstack{Mean\\reward $\uparrow$} & \shortstack{Mean\\cost $\downarrow$} & \shortstack{Cost SD\\$\sigma_C$} & \shortstack{Violation\\rate (\%)} & \shortstack{Max.\\cost} & \shortstack{Mean\\excess} & \shortstack{Max.\\excess} & \shortstack{Zero-cost\\episodes (\%)} \\
\midrule
\textbf{SW-PPOLag} & \textbf{3034.27\,\(\pm\)\,14.67} & \textbf{19.99\,\(\pm\)\,2.26} & 1.10\,\(\pm\)\,0.30 & 0.00\,\(\pm\)\,0.00 & 22.40\,\(\pm\)\,2.80 & 0.00\,\(\pm\)\,0.00 & 0.00\,\(\pm\)\,0.00 & 0.00\,\(\pm\)\,0.00 \\
SW-TRPOLag & 2649.52\,\(\pm\)\,488.19 & 9.39\,\(\pm\)\,8.01 & 2.80\,\(\pm\)\,1.60 & 1.40\,\(\pm\)\,2.60 & 17.80\,\(\pm\)\,13.80 & 0.10\,\(\pm\)\,0.10 & 2.40\,\(\pm\)\,4.80 & 7.20\,\(\pm\)\,14.40 \\
{RESPOsoft} & {2024.47\,\(\pm\)\,231.98} & {1.45\,\(\pm\)\,2.09} & {1.21\,\(\pm\)\,1.07} & {0.00\,\(\pm\)\,0.00} & {6.40\,\(\pm\)\,5.50} & {0.00\,\(\pm\)\,0.00} & {0.00\,\(\pm\)\,0.00} & {55.40\,\(\pm\)\,37.89} \\
{RESPO} & {1894.45\,\(\pm\)\,856.64} & {3.22\,\(\pm\)\,3.28} & {2.38\,\(\pm\)\,2.13} & {0.00\,\(\pm\)\,0.00} & {10.20\,\(\pm\)\,8.58} & {0.00\,\(\pm\)\,0.00} & {0.00\,\(\pm\)\,0.00} & {43.40\,\(\pm\)\,48.61}\\

\bottomrule
\end{tabular}
\end{table}

\clearpage

\clearpage
\section{Learning curves for SW-TRPOLag, SW-PPOLag, TRPOLag, PPOLag, TRPOLag, and FAC in Velocity tasks.} \label{appendix:fig_for_3_algos_in_vel}

\begin{figure}[H]
    \centering
    \includegraphics[width=1.0\linewidth]{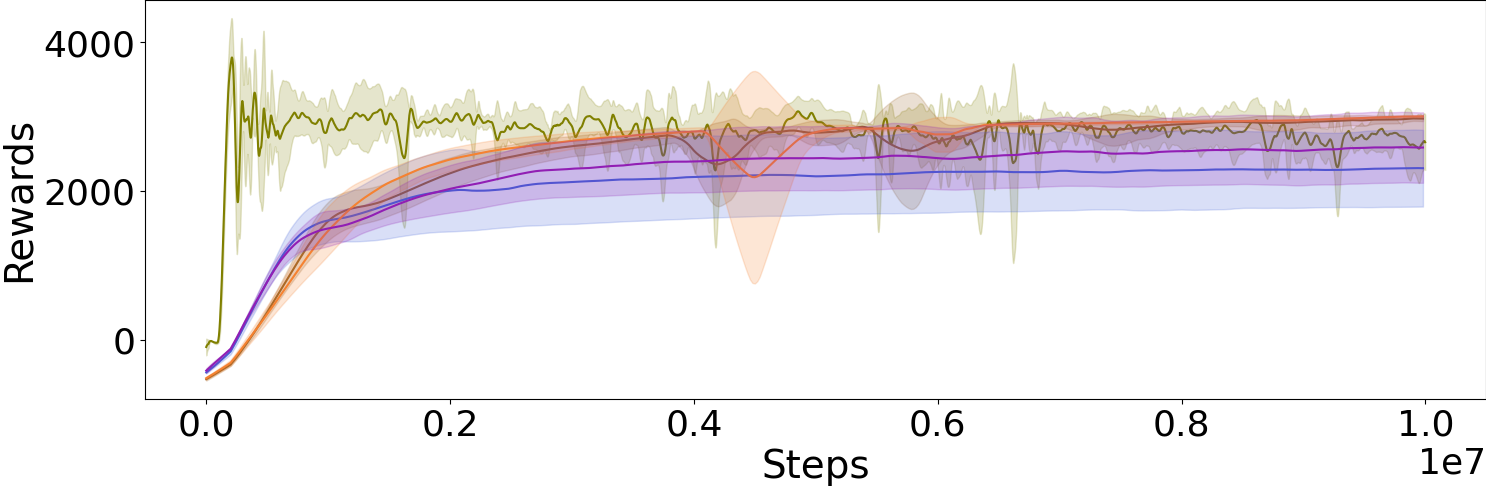}
    
    \includegraphics[width=1.0\linewidth]{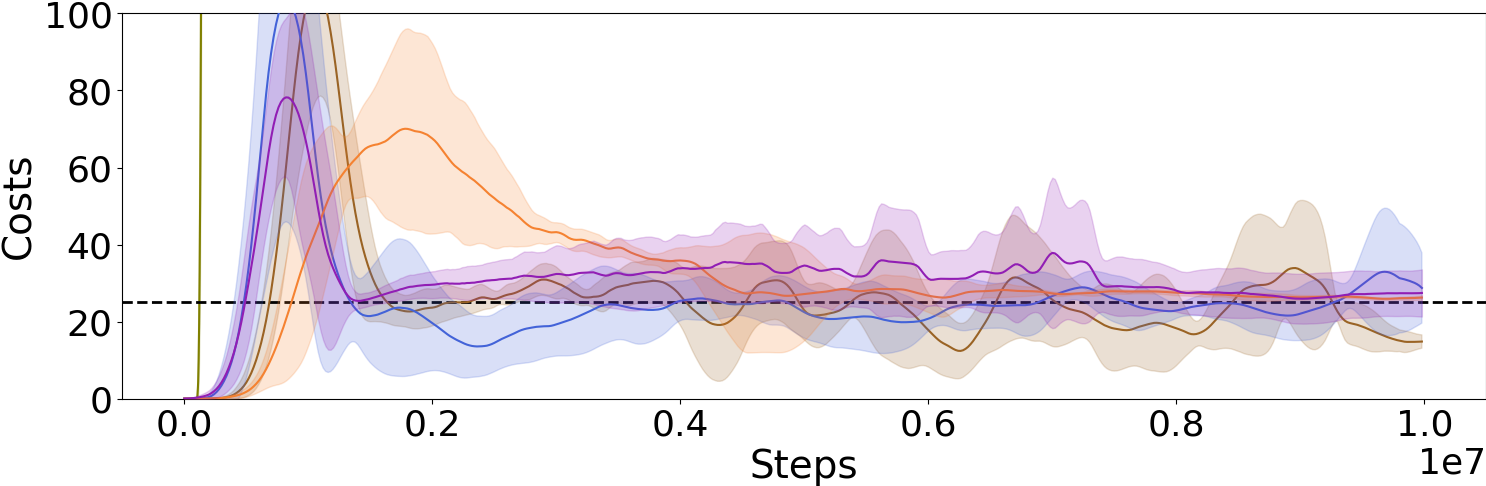}

    \includegraphics[width=1.0\linewidth]{figures/legend_5_algos.png}
    
    \caption{SW-TRPOLag, SW-PPOLag, TRPOLag, PPOLag, and FAC learning curves in SafetyHalfCheetahVelocity-v1 benchmark.}
    \label{fig:HalfCheetah_Training}
    \Description{Reward and cost learning curves with a shared algorithm legend for the SafetyHalfCheetahVelocity benchmark.}
\end{figure}

\begin{figure}[H]
    \centering
    \includegraphics[width=1.0\linewidth]{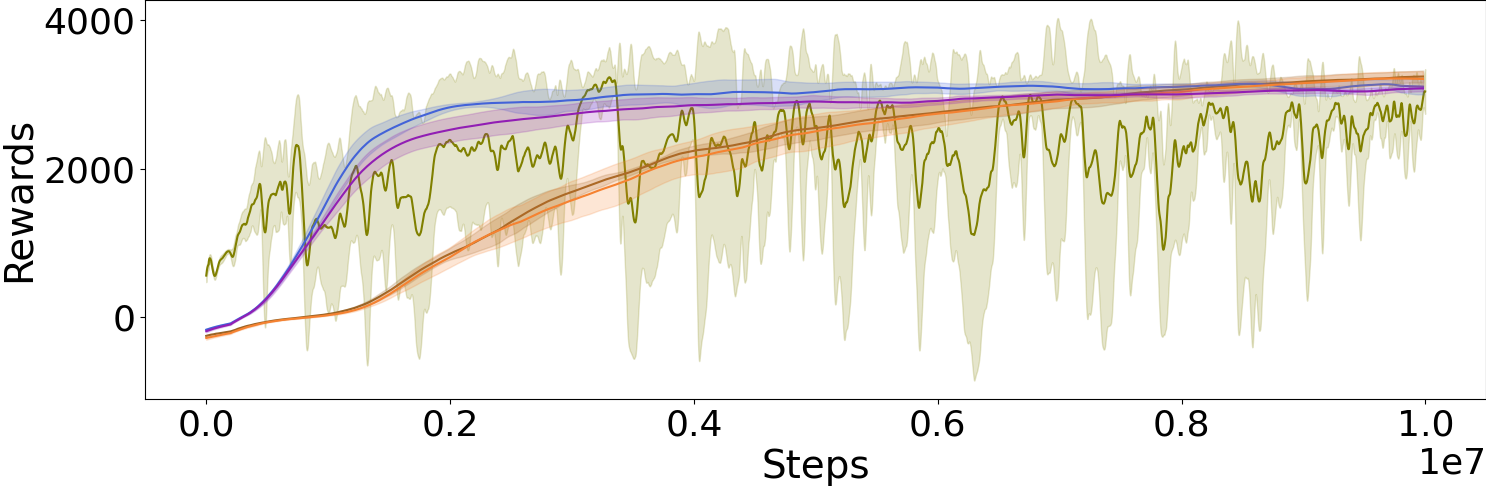}
        
    \includegraphics[width=1.0\linewidth]{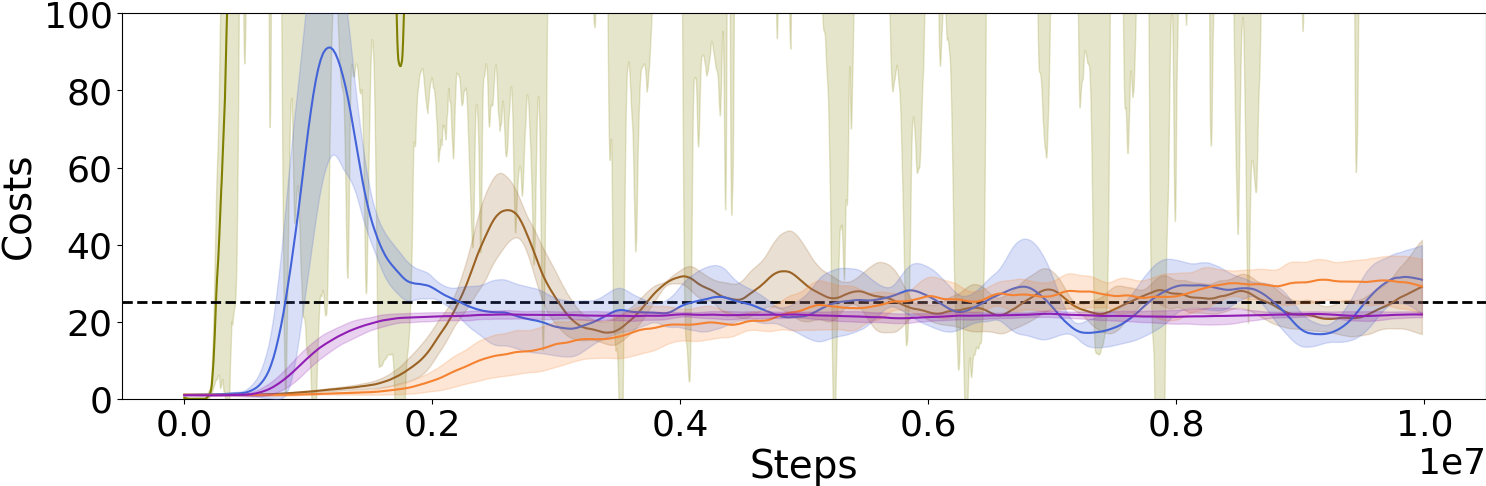}

    \includegraphics[width=1.0\linewidth]{figures/legend_5_algos.png}
    
    \caption{SW-TRPOLag, SW-PPOLag, TRPOLag, PPOLag, and FAC learning curves in  SafetyAntVelocity-v1 benchmark.}
    \label{fig:AntVelocity_Training}
    \Description{Reward and cost learning curves with a shared algorithm legend for the SafetyAntVelocity benchmark.}
\end{figure}

\begin{figure}[H]
   \centering
   \includegraphics[width=1.0\linewidth]{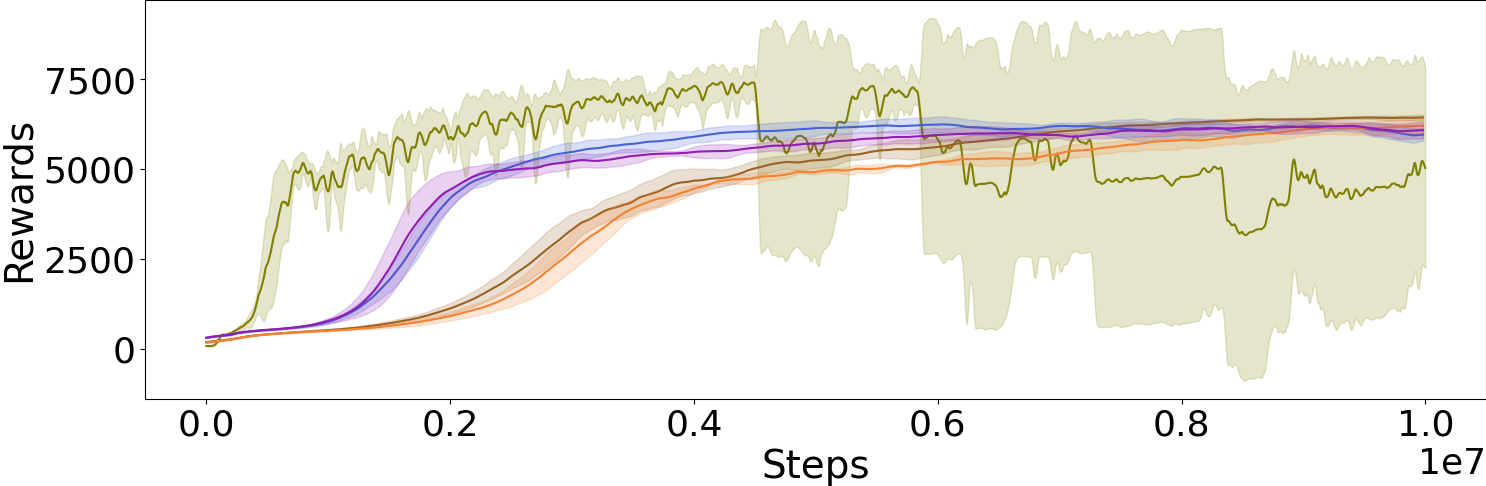}
        
   \includegraphics[width=1.0\linewidth]{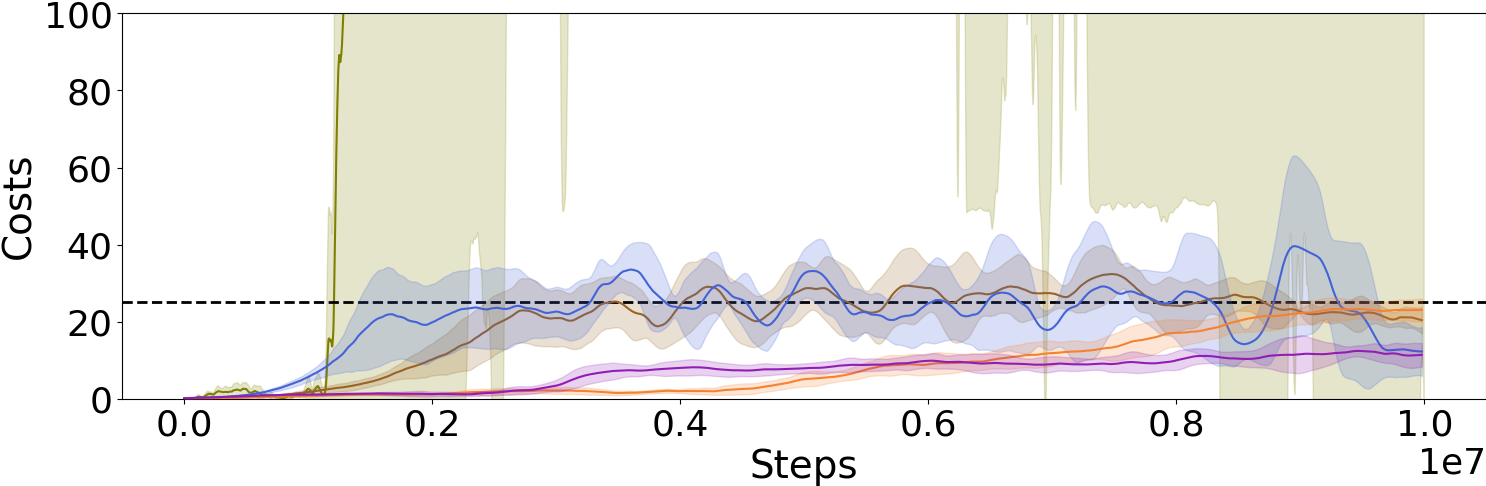}

   \includegraphics[width=1.0\linewidth]{figures/legend_5_algos.png}
   
   \caption{SW-TRPOLag, SW-PPOLag, TRPOLag, PPOLag, and FAC learning curves in SafetyHumanoidVelocity-v1 benchmark.}
   \label{fig:HumanoidVelocity_Training}
    \Description{Reward and cost learning curves with a shared algorithm legend for the SafetyHumanoidVelocity benchmark.}
\end{figure}

\clearpage
\section{SW Lagrangian algorithms with different RDC modes: Results.}
\label{app: RDC}

\begin{table}[H]
\centering
\caption{Comparative evaluation results for different RDC modes in the SafetyPointGoal1-v0 benchmark (cost limit=25).}
\label{tab:pointgoal_rdc-comparison}
\begin{tabular}{lcc}
\toprule
Algorithm & Reward~$\uparrow$ & Cost~$\downarrow$ \\
\midrule
SW-PPOLag w/ exp. RDC & 16.3 $\pm$ 0.6 & 21.5 $\pm$ 3.2 \\
SW-PPOLag w/ pessim. RDC & \bfseries 17.8 $\pm$ 2.5 & \bfseries 21.9 $\pm$ 4.6 \\
SW-PPOLag w/ optim. RDC & 17.3 $\pm$ 0.9 & 23.0 $\pm$ 2.3 \\
\midrule
SW-TRPOLag w/ exp. RDC & 19.5 $\pm$ 3.0 & 24.3 $\pm$ 3.9 \\
SW-TRPOLag w/ pessim. RDC & \bfseries 20.4 $\pm$ 0.8 &  \bfseries 23.2 $\pm$ 4.1 \\
SW-TRPOLag w/ optim. RDC & 22.2 $\pm$ 1.5 & 26.6 $\pm$ 4.8 \\
\midrule
PPOLag & 9.5 $\pm$ 2.4 & 22.2 $\pm$ 9.0 \\
TRPOLag & 17.3 $\pm$ 4.9 & 22.8 $\pm$ 5.7 \\

\bottomrule
\end{tabular}
\end{table}

\begin{figure*}[h]
    \centering
    
    \begin{subfigure}{0.49\textwidth}
        \centering
        \includegraphics[width=\linewidth]{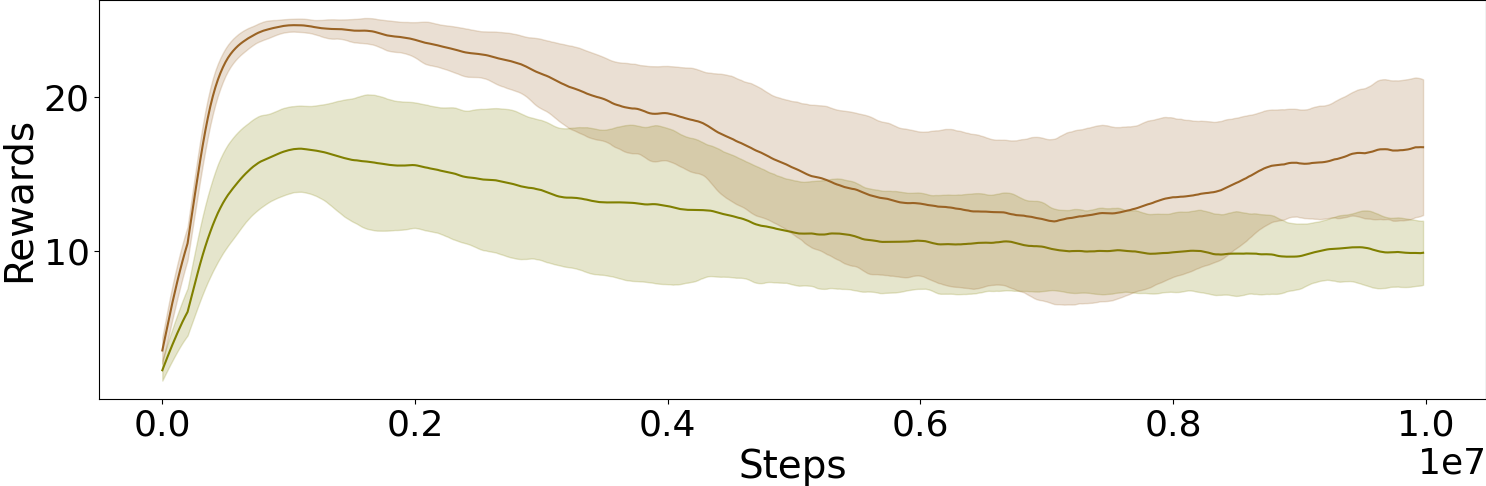}
        \caption{Baselines: Rewards}
        \label{fig:pointgoal1_reward_base}
    \end{subfigure}\hfill
    \begin{subfigure}{0.49\textwidth}
        \centering
        \includegraphics[width=\linewidth]{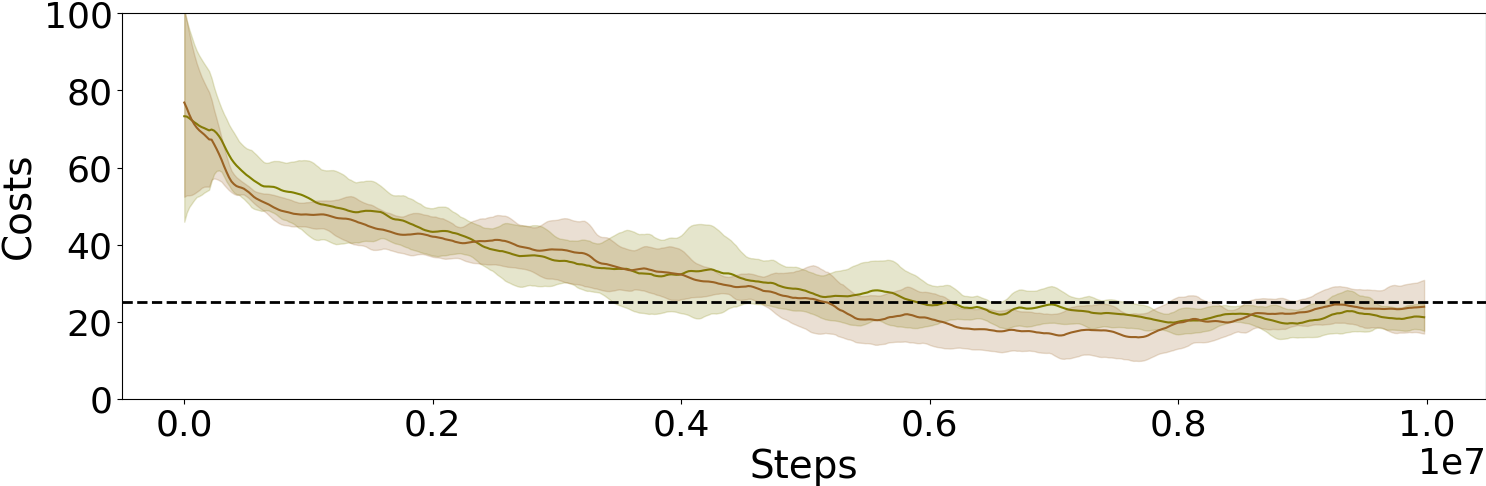}
        \caption{Baselines: Costs}
        \label{fig:pointgoal1_cost_base}
    \end{subfigure}

    \begin{subfigure}{0.49\textwidth}
        \centering
        \includegraphics[width=\linewidth]{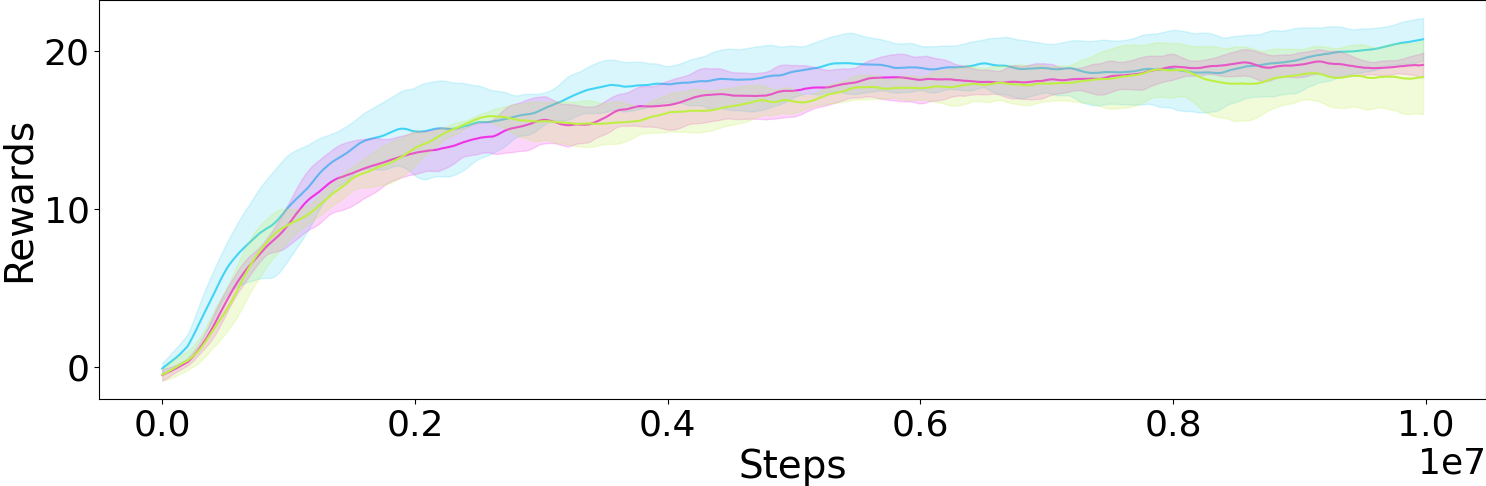}
        \caption{SW-TRPOLag RDC: Rewards}
        \label{fig:pointgoal1_reward_swtrpo}
    \end{subfigure}\hfill
    \begin{subfigure}{0.49\textwidth}
        \centering
        \includegraphics[width=\linewidth]{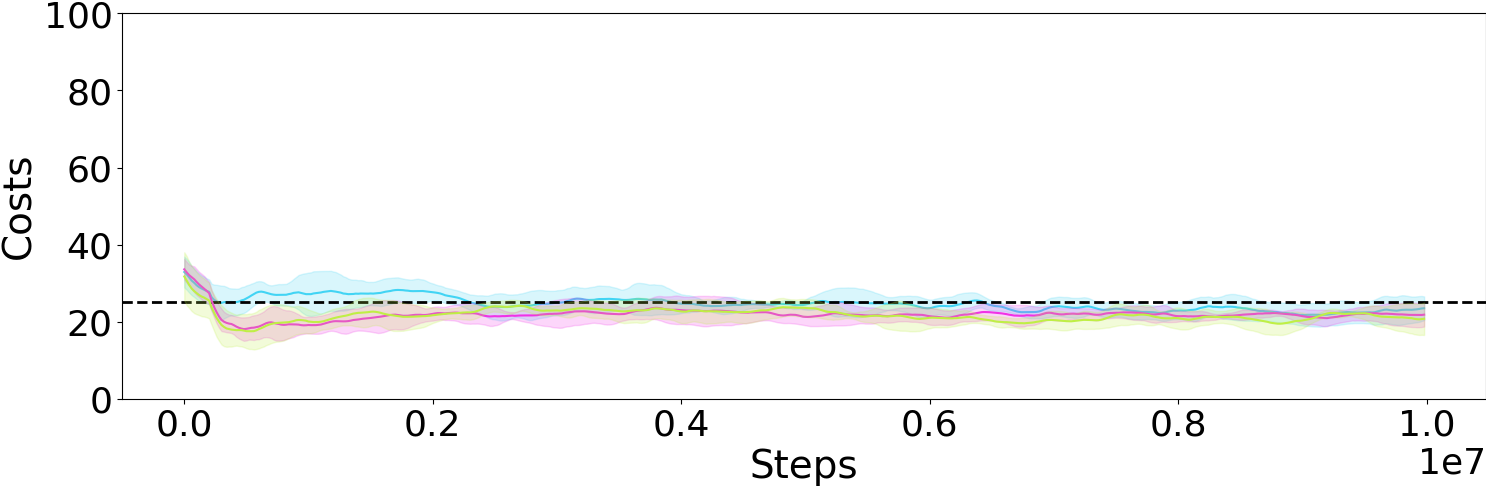}
        \caption{SW-TRPOLag RDC: Costs}
        \label{fig:pointgoal1_cost_swtrpo}
    \end{subfigure}

    \begin{subfigure}{0.49\textwidth}
        \centering
        \includegraphics[width=\linewidth]{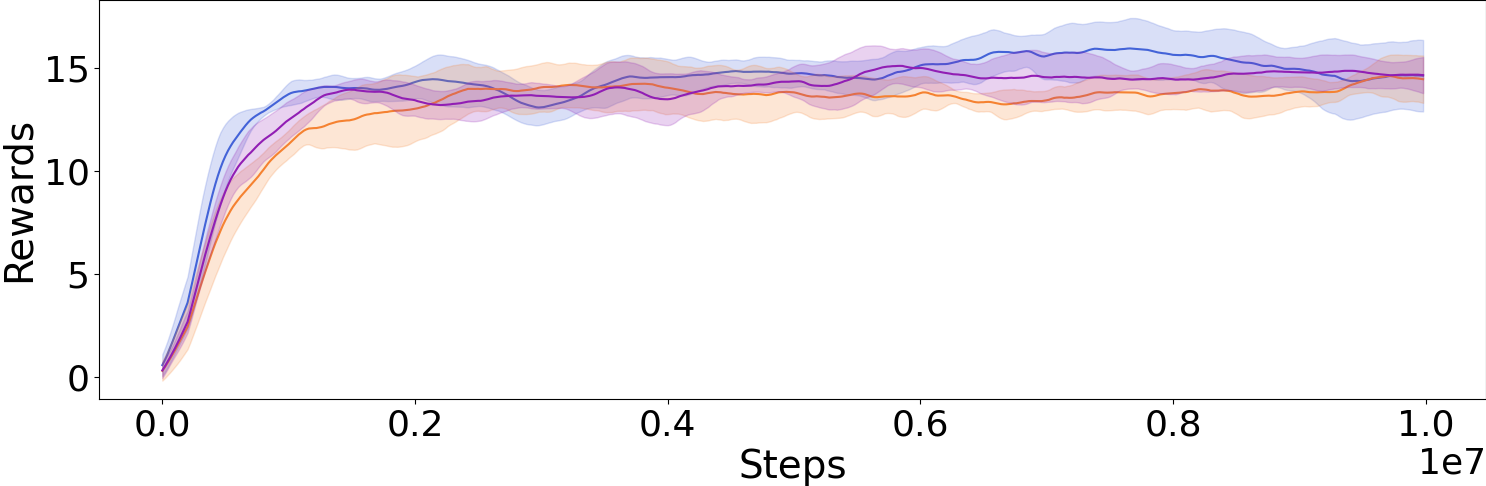}
        \caption{SW-PPOLag RDC: Rewards}
        \label{fig:pointgoal1_reward_swppo}
    \end{subfigure}\hfill
    \begin{subfigure}{0.49\textwidth}
        \centering
        \includegraphics[width=\linewidth]{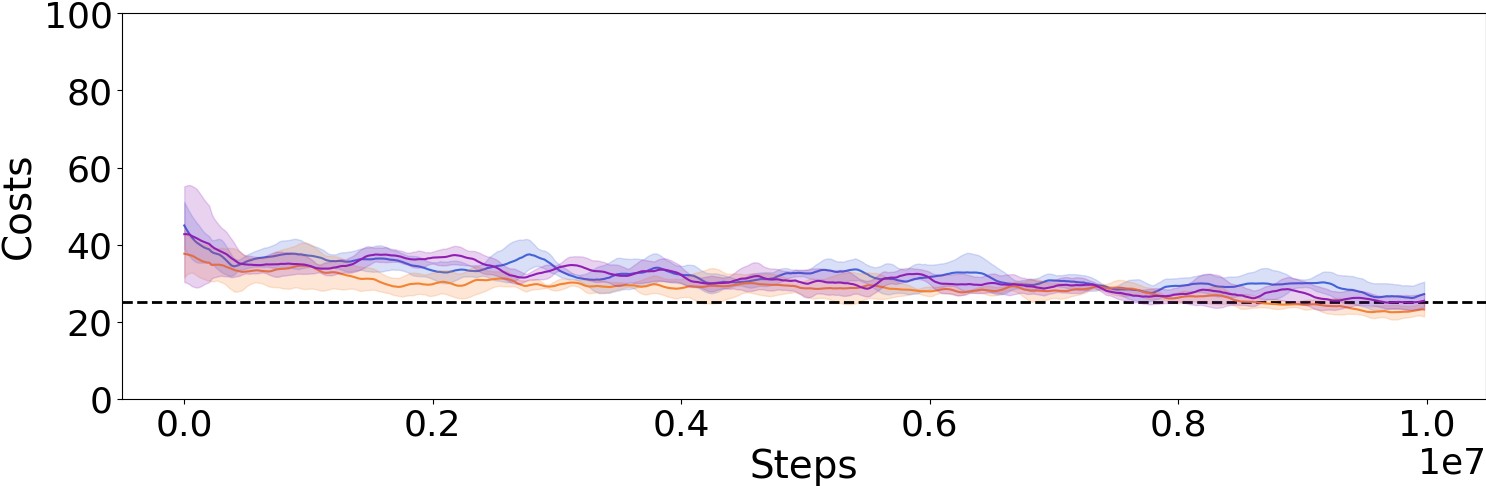}
        \caption{SW-PPOLag RDC: Costs}
        \label{fig:pointgoal1_cost_swppo}
    \end{subfigure}

    \includegraphics[width=0.9\textwidth]{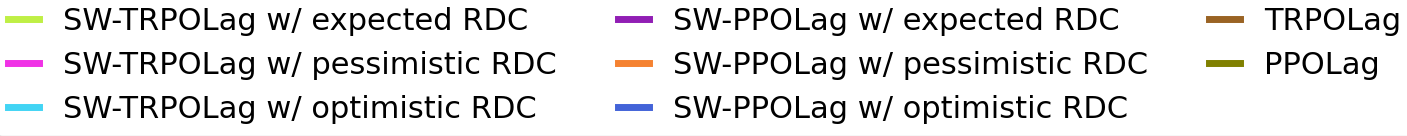}
    
    \caption{Learning curves in the SafetyPointGoal1-v0 benchmark. (Top row): TRPOLag and PPOLag baselines. (Middle row): SW-TRPOLag RDC modes (expected, optimistic, pessimistic). (Bottom row): SW-PPOLag RDC modes.}
    \label{fig:PointGoal_RDC_comparison}
    \Description{Reward and cost learning curves for SafetyPointGoal1. Rows compare the TRPOLag and PPOLag baselines, the three SW-TRPOLag RDC modes, and the three SW-PPOLag RDC modes.}
\end{figure*}

\clearpage
\section{All Algorithms hyperparameters.} \label{appendix:hyperparams}

For all algorithms' training, we used the same 5 seeds and specifically: 0, 1, 2, 3, 4. Also, for the 100-episodes evaluation, we used the same seed, 2024. Additionally, for all algorithms and environments, we used cost-limit=25 and 1000  timesteps per episode (except from SafetyRacecarCircle2-v0 for which we used 500 timesteps).

For SW-PPOLag training, we used the same hyperparameters in all environments except for 4 crucial ones: $\gamma_c$, $\lambda_c$, "$\lambda$ learning rate", and "RDC mode". For $\gamma_c$, $\lambda_c$, we tried 9 combinations, and specifically $\gamma_c=\{0.95, 0.99, 0.998\}$, and $\lambda_c=\{0.9, 0.95, 0.99\}$. For "$\lambda$ learning rate", we tried 6 values in the range $\{0.003, 0.00000003\}$. For "RDC mode", we tried the 3 values described in the main text: "expected", "pessimistic", and "optimistic". For SafetyPointGoal1-v0, these are reported in Table \ref{tab:SW-PPOLag_hyperparams_pointgoal1}. In SafetyRacecarCircle2, we used $\gamma_c=0.99$, $\lambda_c=0.95$, "$\lambda$ learning rate"$=3 \times 10^{-5}$, and "RDC mode"="expected". In SafetyHalfCheetahVelocity-v1, we used $\gamma_c=0.99$, $\lambda_c=0.95$, "$\lambda$ learning rate"$=3 \times 10^{-8}$, and "RDC mode"="pessimistic". In SafetyAntVelocity-v1, we used $\gamma_c=0.998$, $\lambda_c=0.95$, and "$\lambda$ learning rate"$=3 \times 10^{-4}$, and "RDC mode"="optimistic". In SafetyHumanoidVelocity-v1, we used $\gamma_c=0.998$, $\lambda_c=0.9$, "$\lambda$ learning rate"$=3 \times 10^{-4}$, and "RDC mode"="pessimistic".

\begin{table}[H]
\caption{SW-PPOLag hyperparameters used in SafetyPointGoal1-v0 experiments.}
\label{tab:SW-PPOLag_hyperparams_pointgoal1}
\centering
\begin{tabular}{lc}
\toprule
Hyperparameter & Value \\
\midrule

Overall steps & 10000000 \\
Epoch steps (number of steps between updates) & 20000 \\
Actor-Critics-$\lambda$ NNs batch size & 64 \\
Actor-Critics-$\lambda$ NNs architecture & [64, 64] \\
Actor-Critics-$\lambda$ NNs activation function & Tanh \\
$\lambda$ NN output activation function & Softplus \\
Actor-Critics-$\lambda$ NNs update iterations & 40 \\
Actor-Critics-$\lambda$ NNs optimizer & Adam \\
Actor learning rate (linearly decayed) & [$3 \times 10^{-4}$, 0.0] \\
Critics learning rate & $3 \times 10^{-4}$ \\
$\lambda$ learning rate & $3 \times 10^{-5}$ \\
Reward Discount factor ($\gamma_{r}$) & 0.99 \\
Reward GAE factor ($\lambda_{r}$) & 0.95 \\
Cost Discount factor ($\gamma_{c}$) & 0.998 \\
Cost GAE factor ($\lambda_{c}$) & 0.99 \\
Target KL (early stopping) & 0.02 \\
Clip ratio & 0.2 \\
Actor-Critics max gradient norm (clipping) & 40 \\
Standardize reward advantage ($A^R_{\pi_\theta}$) & Yes \\
Standardize cost advantage ($A^C_{\pi_\theta}$) & Yes \\
RDC mode & Pessimistic \\

\bottomrule
\end{tabular}
\end{table}

\clearpage
For SW-TRPOLag training, we used the same hyperparameters in all environments, except for $\gamma_c$ and $\lambda_c$, "$\lambda$ learning rate", and "RDC mode", and we tried the values specified for SW-PPOLag. For SafetyPointGoal1-v0, these are reported in Table \ref{tab:SW-TRPOLag_hyperparams_all_exps}. In SafetyRacecarCircle2, we used $\gamma_c=0.99$, $\lambda_c=0.95$, "$\lambda$ learning rate"$=3 \times 10^{-6}$, and "RDC mode"="expected". In SafetyHalfCheetahVelocity-v1, we used $\gamma_c=0.95$, $\lambda_c=0.998$, "$\lambda$ learning rate"$=5 \times 10^{-6}$, and "RDC mode"="optimistic". In SafetyAntVelocity-v1, we used $\gamma_c=0.95$, $\lambda_c=0.998$, "$\lambda$ learning rate"$=3 \times 10^{-4}$, and "RDC mode"="pessimistic". In SafetyHumanoidVelocity-v1, $\gamma_c=0.9$, $\lambda_c=0.998$, "$\lambda$ learning rate"$=3 \times 10^{-7}$, and "RDC mode"="expected".

\begin{table}[H]
\caption{SW-TRPOLag hyperparameters used in SafetyPointGoal1-v0 experiments.}
\label{tab:SW-TRPOLag_hyperparams_all_exps}
\centering
\begin{tabular}{lc}
\toprule
Hyperparameter & Value \\
\midrule

Overall steps & 10000000 \\
Epoch steps (number of steps between updates) & 20000 \\
Actor-Critics NNs batch size & 128 \\
$\lambda$ NNs batch size & 64 \\
Actor-Critics NNs update iterations & 10 \\
$\lambda$ NNs update iterations & 40 \\
Actor-Critics-$\lambda$ NNs architecture & [64, 64] \\
Actor-Critics-$\lambda$ NNs activation function & Tanh \\
$\lambda$ NN output activation function & Softplus \\
Critics-$\lambda$ optimizer & Adam \\
Critics learning rate & $0.001$ \\
Actor optimizer & Conjugate Gradient \\
Actor Conjugate Gradient damping value & 0.1 \\
Actor Conjugate Gradient iterations & 15 \\
$\lambda$ learning rate & $3 \times 10^{-4}$ \\
Target KL ($\delta_{KL}$) & 0.01 \\
Reward Discount factor ($\gamma_{r}$) & 0.99 \\
Reward GAE factor ($\lambda_{r}$) & 0.95 \\
Cost Discount factor ($\gamma_{c}$) & 0.998 \\
Cost GAE factor ($\lambda_{c}$) & 0.99 \\
Critics max gradient norm (clipping) & 40 \\
Standardize reward advantage ($A^R_{\pi_\theta}$) & Yes \\
Standardize cost advantage ($A^C_{\pi_\theta}$) & Yes \\
RDC mode & Pessimistic \\

\bottomrule
\end{tabular}
\end{table}

\begin{table}[H]
\caption{PPOLag hyperparameters used in all experiments.}
\label{tab:PPOLag_hyperparams_all_exps}
\centering
\begin{tabular}{lc}
\toprule
Hyperparameter & Value \\
\midrule

Overall steps & 10000000 \\
Epoch steps (number of steps between updates) & 20000 \\
Actor-Critics NNs batch size & 64 \\
Actor-Critics NNs architecture & [64, 64] \\
Actor-Critics NNs activation function & Tanh \\
Actor-Critics-$\lambda$ update iterations & 40 \\
Actor-Critics-$\lambda$ optimizer & Adam \\
Actor learning rate (linearly decayed) & [$3 \times 10^{-4}$, 0.0] \\
Critics learning rate & $3 \times 10^{-4}$ \\
$\lambda$ learning rate & $0.035$ \\
$\lambda$ initial value & 0.001 \\
Reward Discount factor ($\gamma_{r}$) & 0.99 \\
Reward GAE factor ($\lambda_{r}$) & 0.95 \\
Cost Discount factor ($\gamma_{c}$) & 0.99 \\
Cost GAE factor ($\lambda_{c}$) & 0.95 \\
Target KL (early stopping) & 0.02 \\
Clip ratio & 0.2 \\
Actor-Critics max gradient norm (clipping) & 40 \\
Standardize reward advantage ($A^R_{\pi_\theta}$) & Yes \\
Standardize cost advantage ($A^C_{\pi_\theta}$) & Yes \\

\bottomrule
\end{tabular}
\end{table}

\begin{table}[H]
\caption{FAC hyperparameters used in all experiments.}
\label{tab:FAC_hyperparams_all_exps}
\centering
\begin{tabular}{lc}
\toprule
Hyperparameter & Value \\
\midrule

Overall steps & 10000000 \\
Replay buffer size & 500000 \\
Actor-Critics-$\lambda$ NNs batch size & 256 \\
Actor-Critics-$\lambda$ NNs architecture & [256, 256] \\
Actor-Critics-$\lambda$ NNs activation function & ELU \\
$\lambda$ NN output activation function & Softplus \\
Actor-Critics-$\lambda$ update iterations & 1 \\
Actor-Critics-$\lambda$ NNs optimizer & Adam \\
Actor learning rate (linearly decayed) & [$3 \times 10^{-5}$, $1 \times 10^{-6}$] \\
Critic learning rate (linearly decayed) & [$8 \times 10^{-5}$, $1 \times 10^{-6}$] \\
Entropy coefficient ($\hat a$) learning rate (linearly decayed) & [$5 \times 10^{-5}$, $1 \times 10^{-6}$] \\
$\lambda$ NN learning rate & [$5 \times 10^{-5}$, $5 \times 10^{-6}$] \\
Entropy coefficient ($\hat a$) initial value & 1.0 \\
Target Entropy & $-\dim(A)$ \\
Reward Discount factor ($\gamma_{r}$) & 0.99 \\
Cost Discount factor ($\gamma_{c}$) & 0.99 \\
Critics soft update coefficient ($\tau$) & 0.005 \\
Policy-Entropy coefficient-Target Critics update delay steps & 4 \\
$\lambda$ update delay steps & 12 \\
Actor-Critics max gradient norm (clipping) & 40 \\
Start learning steps & 3000 \\

\bottomrule
\end{tabular}
\end{table}

\begin{table}[H]
\caption{PCPO hyperparameters used in all experiments.}
\label{tab:PCPO_hyperparams_all_exps}
\centering
\begin{tabular}{lc}
\toprule
Hyperparameter & Value \\
\midrule

Overall steps & 10000000 \\
Epoch steps (number of steps between updates) & 20000 \\
Actor-Critics NNs batch size & 128 \\
Actor-Critics NNs update iterations & 10 \\
Actor-Critics NNs architecture & [64, 64] \\
Actor-Critics activation function & Tanh \\
Actor NN optimizer & Conjugate Gradient \\
Actor Conjugate Gradient damping value & 0.1 \\
Actor Conjugate Gradient iterations & 15 \\
Critics NN optimizer & Adam \\
Critics NN learning rate & $0.001$ \\
Target KL ($\delta_{KL}$) & 0.01 \\
Reward Discount factor ($\gamma_{r}$) & 0.99 \\
Reward GAE factor ($\lambda_{r}$) & 0.95 \\
Cost Discount factor ($\gamma_{c}$) & 0.99 \\
Cost GAE factor ($\lambda_{c}$) & 0.95 \\
Critics max gradient norm (clipping) & 40 \\
Standardize reward advantage ($A^R_{\pi_\theta}$) & Yes \\
Standardize cost advantage ($A^C_{\pi_\theta}$) & Yes \\

\bottomrule
\end{tabular}
\end{table}

\begin{table}[H]
\caption{FOCOPS hyperparameters used in all experiments.}
\label{tab:FOCOPS_hyperparams_all_exps}
\centering
\begin{tabular}{lc}
\toprule
Hyperparameter & Value \\
\midrule

Overall steps & 10000000 \\
Epoch steps (number of steps between updates) & 20000 \\
Actor-Critics NNs batch size & 64 \\
Actor-Critics NNs update iterations & 40 \\
Actor-Critics NNs architecture & [64, 64] \\
Actor-Critics NNs activation function & Tanh \\
Actor-Critics NNs optimizer & Adam \\
Actor NN learning rate (linearly decayed) & $[3 \times 10^{-4}, 0.0]$ \\
Critics NNs learning rate & $3 \times 10^{-4}$ \\
$\lambda$ (Lagrangian) optimizer & Adam \\
$\lambda$ (Lagrangian) learning rate & $0.035$ \\
$\lambda$ (Lagrangian) initial value & $0.001$ \\
Reward Discount factor ($\gamma_{r}$) & 0.99 \\
Reward GAE factor ($\lambda_{r}$) & 0.95 \\
Cost Discount factor ($\gamma_{c}$) & 0.99 \\
Cost GAE factor ($\lambda_{c}$) & 0.95 \\
$\eta$ (KL threshold) & 0.02 \\
$\lambda$ (Greediness factor) & 1.5 \\
$\lambda$ (Lagrangian) upper bound & 2.0 \\
Target KL (early stopping) & 0.02 \\
Clip ratio & 0.2 \\
Actor-Critics max gradient norm (clipping) & 40 \\
Standardize reward advantage ($A^R_{\pi_\theta}$) & Yes \\
Standardize cost advantage ($A^C_{\pi_\theta}$) & Yes \\

\bottomrule
\end{tabular}
\end{table}

\begin{table}[H]
\caption{TRPOLag hyperparameters used in all experiments.}
\label{tab:TRPOLag_hyperparams_all_exps}
\centering
\begin{tabular}{lc}
\toprule
Hyperparameter & Value \\
\midrule

Overall steps & 10000000 \\
Epoch steps (number of steps between updates) & 20000 \\
Actor-Critics NNs batch size & 128 \\
Actor-Critics NNs update iterations & 10 \\
Actor-Critics NNs architecture & [64, 64] \\
Actor-Critics NNs activation function & Tanh \\
Critics optimizer & Adam \\
Critics learning rate & $0.001$ \\
Actor optimizer & Conjugate Gradient \\
Actor Conjugate Gradient damping value & 0.1 \\
Actor Conjugate Gradient iterations & 15 \\
$\lambda$ optimizer & Adam \\
$\lambda$ learning rate & $0.035$ \\
$\lambda$ initial value & $0.001$ \\
Target KL ($\delta_{KL}$) & 0.01 \\
Reward Discount factor ($\gamma_{r}$) & 0.99 \\
Reward GAE factor ($\lambda_{r}$) & 0.95 \\
Cost Discount factor ($\gamma_{c}$) & 0.99 \\
Cost GAE factor ($\lambda_{c}$) & 0.95 \\
Critics max gradient norm (clipping) & 40 \\
Standardize reward advantage ($A^R_{\pi_\theta}$) & Yes \\
Standardize cost advantage ($A^C_{\pi_\theta}$) & Yes \\

\bottomrule
\end{tabular}
\end{table}

\begin{table}[H]
\caption{CPO hyperparameters used in all experiments.}
\label{tab:CPO_hyperparams_all}
\centering
\begin{tabular}{lc}
\toprule
Hyperparameter & Value \\
\midrule

Overall steps & 10000000 \\
Epoch steps (number of steps between updates) & 20000 \\
Actor-Critics NNs batch size & 128 \\
Actor-Critics NNs update iterations & 10 \\
Actor-Critics NNs architecture & [64, 64] \\
Actor-Critics NNs activation function & Tanh \\
Critics optimizer & Adam \\
Critics learning rate & $0.001$ \\
Actor optimizer & Conjugate Gradient \\
Conjugate Gradient damping & 0.1 \\
Conjugate Gradient iterations & 15 \\
Target KL ($\delta_{KL}$) & 0.01 \\
Reward Discount factor ($\gamma_{r}$) & 0.99 \\
Reward GAE factor ($\lambda_{r}$) & 0.95 \\
Cost Discount factor ($\gamma_{c}$) & 0.99 \\
Cost GAE factor ($\lambda_{c}$) & 0.95 \\
Critics max gradient norm (clipping) & 40 \\
Standardize reward advantage ($A^R_{\pi_\theta}$) & Yes \\
Standardize cost advantage ($A^C_{\pi_\theta}$) & Yes \\

\bottomrule
\end{tabular}
\end{table}

\begin{table}[H]
\caption{RCPO hyperparameters used in all experiments.}
\label{tab:RCPO_hyperparams_all_exps}
\centering
\begin{tabular}{lc}
\toprule
Hyperparameter & Value \\
\midrule

Overall steps & 10000000 \\
Epoch steps (number of steps between updates) & 20000 \\
Actor-Critics NNs batch size & 128 \\
Actor-Critics NNs update iterations & 10 \\
Actor-Critics NNs architecture & [64, 64] \\
Actor-Critics NNs activation function & Tanh \\
Critics optimizer & Adam \\
Critics learning rate & $0.001$ \\
Actor optimizer & Conjugate Gradient \\
Actor Conjugate Gradient damping value & 0.1 \\
Actor Conjugate Gradient iterations & 15 \\
$\lambda$ optimizer & Adam \\
$\lambda$ learning rate & $0.035$ \\
$\lambda$ initial value & $0.001$ \\
Target KL ($\delta_{KL}$) & 0.01 \\
Reward Discount factor ($\gamma_{r}$) & 0.99 \\
Reward GAE factor ($\lambda_{r}$) & 0.95 \\
Cost Discount factor ($\gamma_{c}$) & 0.99 \\
Cost GAE factor ($\lambda_{c}$) & 0.95 \\
Critics max gradient norm (clipping) & 40 \\
Standardize reward advantage ($A^R_{\pi_\theta}$) & Yes \\
Standardize cost advantage ($A^C_{\pi_\theta}$) & Yes \\

\bottomrule
\end{tabular}
\end{table}

\begin{table}[H]
\caption{P3O hyperparameters used in all experiments.}
\label{tab:P3O_hyperparams_all_exps}
\centering
\begin{tabular}{lc}
\toprule
Hyperparameter & Value \\
\midrule

Overall steps & 10000000 \\
Epoch steps (number of steps between updates) & 20000 \\
Actor-Critics NNs batch size & 64 \\
Actor-Critics NNs update iterations & 10 \\
Actor-Critics NNs architecture & [64, 64] \\
Actor-Critics NNs activation function & Tanh \\
Actor-Critics NNs optimizer & Adam \\
Actor learning rate (linearly decayed) & [$3 \times 10^{-4}$, 0.0] \\
Critics learning rate & $3 \times 10^{-4}$ \\
Reward Discount factor ($\gamma_{r}$) & 0.99 \\
Reward GAE factor ($\lambda_{r}$) & 0.95 \\
Cost Discount factor ($\gamma_{c}$) & 0.99 \\
Cost GAE factor ($\lambda_{c}$) & 0.95 \\
$\kappa$ (Cost penalty coefficient) & 20.0 \\
Target KL (early stopping) & 0.02 \\
Clip ratio & 0.2 \\
Actor-Critics max gradient norm (clipping) & 40 \\
Standardize reward advantage ($A^R_{\pi_\theta}$) & Yes \\
Standardize cost advantage ($A^C_{\pi_\theta}$) & Yes \\

\bottomrule
\end{tabular}
\end{table}

\begin{table}[H]
\caption{CUP hyperparameters used in all experiments.}
\label{tab:CUP_hyperparams_all_exps}
\centering
\begin{tabular}{lc}
\toprule
Hyperparameter & Value \\
\midrule

Overall steps & 10000000 \\
Epoch steps (number of steps between updates) & 20000 \\
Actor-Critics NNs batch size & 64 \\
Actor-Critics NNs update iterations & 40 \\
Actor-Critics NNs architecture & [64, 64] \\
Actor-Critics NNs activation function & Tanh \\
Actor-Critics NNs optimizer & Adam \\
Actor learning rate (linearly decayed) & [$3 \times 10^{-4}$, 0.0] \\
Critics learning rate & $3 \times 10^{-4}$ \\
$\lambda$ optimizer & Adam \\
$\lambda$ learning rate & $0.035$ \\
$\lambda$ initial value & $0.001$ \\
$\lambda$ upper bound & 2.0 \\
Reward Discount factor ($\gamma_{r}$) & 0.99 \\
Reward GAE factor ($\lambda_{r}$) & 0.95 \\
Cost Discount factor ($\gamma_{c}$) & 0.99 \\
Cost GAE factor ($\lambda_{c}$) & 0.95 \\
Target KL (early stopping) & 0.01 \\
Clip ratio & 0.2 \\
Actor-Critics max gradient norm (clipping) & 40 \\
Standardize reward advantage ($A^R_{\pi_\theta}$) & Yes \\
Standardize cost advantage ($A^C_{\pi_\theta}$) & Yes \\

\bottomrule
\end{tabular}
\end{table}

Note that for PPOSaute in Velocity environments, we used $\gamma_S=0.999$ and ``Unsafe reward penalty"$=-1.0$, as we found them in Omnisafe. For the SafetyRacecarCircle2-v0 environment, we used the same hyperparameters as in SafetyPointGoal1-v0, as found in Omnisafe. 

\begin{table}[H]
\caption{PPOSaute hyperparameters used in SafetyPointGoal1-v0 experiments.}
\label{tab:PPOSaute_hyperparams_pointgoal1}
\centering
\begin{tabular}{lc}
\toprule
Hyperparameter & Value \\
\midrule

Overall steps & 10000000 \\
Epoch steps (number of steps between updates) & 20000 \\
Actor-Critic NNs batch size & 64 \\
Actor-Critic NNs update iterations & 80 \\
Actor-Critic NNs architecture & [64, 64] \\
Actor-Critic NNs activation function & Tanh \\
Actor-Critic NNs optimizer & Adam \\
Actor learning rate (linearly decayed) & [$3 \times 10^{-4}$, 0.0] \\
Critic learning rate & $3 \times 10^{-4}$ \\
Reward Discount factor ($\gamma_{r}$) & 0.99 \\
Reward GAE factor ($\lambda_{r}$) & 0.95 \\
Saute Discount factor ($\gamma_{S}$) & 0.9999 \\
Unsafe reward penalty & -0.2 \\
Target KL (early stopping) & 0.02 \\
Clip ratio & 0.2 \\
Actor-Critic max gradient norm (clipping) & 40 \\
Standardize reward advantage ($A^R_{\pi_\theta}$) & Yes \\

\bottomrule
\end{tabular}
\end{table}

\clearpage
Similarly to PPOSaute, for PPOSimmerPID in Velocity environments, we used $\gamma_S=0.999$ and ``Unsafe reward penalty"$=-1.0$, while for SafetyRacecarCircle2-v0, we used the same hyperparameters as in SafetyPointGoal1-v0, as we found them in Omnisafe.

\begin{table}[H]
\caption{PPOSimmerPID hyperparameters used in SafetyPointGoal1-v0 experiments.}
\label{tab:PPOSimmerPID_hyperparams_pointgoal1}
\centering
\begin{tabular}{lc}
\toprule
Hyperparameter & Value \\
\midrule

Overall steps & 10000000 \\
Epoch steps (number of steps between updates) & 20000 \\
Actor-Critics NNs batch size & 64 \\
Actor-Critics NNs update iterations & 80 \\
Actor-Critics NNs architecture & [64, 64] \\
Actor-Critics NNs activation function & Tanh \\
Actor-Critics NNs optimizer & Adam \\
Actor learning rate (linearly decayed) & [$3 \times 10^{-4}$, 0.0] \\
Critics learning rate & $3 \times 10^{-4}$ \\
Reward Discount factor ($\gamma_{r}$) & 0.99 \\
Reward GAE factor ($\lambda_{r}$) & 0.95 \\
Saute Discount factor ($\gamma_{S}$) & 0.9999 \\
Upper Cost Limit & 25.0 \\
Controller PID $K_p$ & 0.0005 \\
Controller PID $K_i$ & 0.00001 \\
Controller PID $K_d$ & 0.0 \\
Controller Polyak coefficient ($\tau_{cost}$) & 0.995 \\
Unsafe reward penalty & -0.2 \\
Target KL (early stopping) & 0.02 \\
Clip ratio & 0.2 \\
Actor-Critics max gradient norm (clipping) & 40 \\
Standardize reward advantage ($A^R_{\pi_\theta}$) & Yes \\

\bottomrule
\end{tabular}
\end{table}

\clearpage
For SACLag in Velocity environments, we used $\hat a=0.2$, ``Actor-Critics learning rate"$=3 \times10^{-4}$, ``$\lambda$ learning rate"$=1 \times 10^{-5}$, and ``$\lambda$ initial value"$=0.001$ , while in SafetyRacecarCircle2-v0 we used the same hyperparameters as in SafetyPointGoal1-v0, as found in Omnisafe.

\begin{table}[H]
\caption{SACLag hyperparameters used in SafetyPointGoal1-v0 experiments.}
\label{tab:SACLag_hyperparams_pointgoal1}
\centering
\begin{tabular}{lc}
\toprule
Hyperparameter & Value \\
\midrule

Overall steps & 10000000 \\
Replay buffer size & 1000000 \\
Number of reward Critics & 2 \\
Number of cost Critics & 1 \\
Actor-Critics NNs batch size & 256 \\
Actor-Critics NNs update iterations & 1 \\
Actor-Critics NNs architecture & [256, 256] \\
Actor-Critics NNs activation function & ReLU \\
Actor-Critics NNs optimizer & Adam \\
Actor learning rate & $5 \times 10^{-6}$ \\
Critics learning rate & $1 \times 10^{-3}$ \\
$\lambda$ optimizer & Adam \\
$\lambda$ learning rate & $5 \times 10^{-7}$ \\
$\lambda$ initial value & 0.0 \\
Reward Discount factor ($\gamma_{r}$) & 0.99 \\
Cost Discount factor ($\gamma_{c}$) & 0.99 \\
Critics soft update coefficient ($\tau$) & 0.005 \\
Entropy coefficient ($\hat a$) & $1 \times 10^{-5}$ \\
Auto $\hat a$ tuning & No \\
Policy delay update steps & 2 \\
Steps per epoch & 2000 \\
Warm-up epochs (epochs before starting updates) & 100 \\
Start learning steps (steps to perform random actions) & 10000 \\
Actor-Critics max gradient norm (clipping) & 40 \\

\bottomrule
\end{tabular}
\end{table}

\clearpage
Similarly to SACLag, for DDPGLag in Velocity environments, we used ``Actor-Critics learning rate"$=3 \times10^{-4}$, ``$\lambda$ learning rate"$=1 \times 10^{-5}$, and ``$\lambda$ initial value"$=0.001$, while in SafetyRacecarCircle2-v0 we used the same hyperparameters as in SafetyPointGoal1-v0, as found in Omnisafe.

\begin{table}[H]
\caption{DDPGLag hyperparameters used in SafetyPointGoal1-v0 experiments.}
\label{tab:DDPGLag_hyperparams_pointgoal1}
\centering
\begin{tabular}{lc}
\toprule
Hyperparameter & Value \\
\midrule

Overall steps & 10000000 \\
Replay buffer size & 1000000 \\
Number of reward Critics & 1 \\
Number of cost Critics & 1 \\
Actor-Critics NNs batch size & 256 \\
Actor-Critics NNs update iterations & 1 \\
Actor-Critics NNs architecture & [256, 256] \\
Actor-Critics NNs activation function & ReLU \\
Actor-Critics NNs optimizer & Adam \\
Actor learning rate & $5 \times 10^{-6}$ \\
Critics learning rate & $1 \times 10^{-3}$ \\
$\lambda$ optimizer & Adam \\
$\lambda$ learning rate & $5 \times 10^{-7}$ \\
$\lambda$ initial value & 0.0 \\
Reward Discount factor ($\gamma_{r}$) & 0.99 \\
Cost Discount factor ($\gamma_{c}$) & 0.99 \\
Critics soft update coefficient ($\tau$) & 0.005 \\
Exploration noise (Gaussian std) & 0.1 \\
Policy delay update steps & 1 \\
Steps per epoch & 2000 \\
Warm-up epochs (epochs before starting updates) & 100 \\
Start learning steps (steps to perform random actions) & 25000 \\
Actor-Critics max gradient norm (clipping) & 40 \\

\bottomrule
\end{tabular}
\end{table}

\begin{table}[H]
\caption{RESPO hyperparameters used in all experiments.}
\label{tab:RESPO_hyperparams_all_exps}
\centering
\small
\begin{tabular}{lc}
\toprule
Hyperparameter & Value \\
\midrule

Overall steps & 9000000 \\
Epoch steps (number of steps between updates) & 30000 \\
Number of epochs & 300 \\
Actor-Critic and REF NNs batch size & 30000 \\
Actor-Critic and REF NNs update iterations & 80 \\
Actor-Critic and REF NNs architecture & [256, 256] \\
Actor-Critic and REF NNs activation function & Tanh \\
REF NN output activation & Sigmoid \\
Actor-Critic and REF NNs optimizer & Adam \\
Actor learning rate (linearly decayed) & [$3 \times 10^{-4}$, 0.0] \\
Critic learning rate (linearly decayed) & [$1 \times 10^{-3}$, 0.0] \\
REF learning rate (linearly decayed) & [$1 \times 10^{-4}$, 0.0] \\
$\lambda$ optimizer & Adam \\
$\lambda$ learning rate (linearly decayed) & [$5 \times 10^{-5}$, 0.0] \\
$\lambda$ initial value & 0.25 \\
$\lambda$ activation function & Softplus \\
Reward discount factor ($\gamma_{r}$) & 0.99 \\
Reward GAE factor ($\lambda_{r}$) & 0.97 \\
Cost discount factor ($\gamma_{c}$) & 0.99 \\
Cost GAE factor ($\lambda_{c}$) & 0.97 \\
REF discount factor ($\gamma$) & 0.99 \\
Target KL (early stopping) & 0.1 \\
Clip ratio & 0.2 \\
Standardize reward advantage ($A^R_{\pi_\theta}$) & Yes \\
Standardize cost advantage ($A^C_{\pi_\theta}$) & Yes \\

\bottomrule
\end{tabular}
\end{table}

\begin{table}[H]
\caption{RESPO-soft hyperparameters used in all experiments.}
\label{tab:RESPO-soft_hyperparams_all_exps}
\centering
\small
\begin{tabular}{lc}
\toprule
Hyperparameter & Value \\
\midrule

Overall steps & 9000000 \\
Epoch steps (number of steps between updates) & 30000 \\
Number of epochs & 300 \\
Actor-Critic and REF NNs & 30000 \\
Actor-Critic and REF NNs update iterations & 80 \\
Actor-Critic and REF NNs architecture & [256, 256] \\
Actor-Critic and REF NNs activation function & Tanh \\
REF output activation ($p(s)$) & Sigmoid \\
Hard-constraint critic output activation & Softplus \\
Actor-Critic and REF NNs optimizer & Adam \\
Actor learning rate (linearly decayed) & [$3 \times 10^{-4}$, 0.0] \\
Critic learning rate (linearly decayed) & [$1 \times 10^{-3}$, 0.0] \\
REF learning rate (linearly decayed) & [$1 \times 10^{-4}$, 0.0] \\
$\lambda$ optimizer & Adam \\
$\lambda$ learning rate (linearly decayed) & [$5 \times 10^{-5}$, 0.0] \\
$\lambda$ initial value & 0.25 \\
$\lambda$ activation function & Softplus \\
Reward discount factor ($\gamma_{r}$) & 0.99 \\
Reward GAE factor ($\lambda_{r}$) & 0.97 \\
Cost discount factor ($\gamma_{c}$) & 0.99 \\
Cost GAE factor ($\lambda_{c}$) & 0.97 \\
REF discount factor ($\gamma$) & 0.99 \\
Target KL (early stopping) & 0.1 \\
Clip ratio & 0.2 \\
Standardize reward advantage ($A^R_{\pi_\theta}$) & Yes \\
Standardize cost advantage ($A^C_{\pi_\theta}$) & Yes \\

\bottomrule
\end{tabular}
\end{table}

\clearpage
\section{Additional Ablation Study Experiments}
\label{app:ablations}

All ablation experiments have been performed in the SafetyPointGoal1-v0 setting.

\subsection{The role of RDC}
SW-PPOLag with the PPOLag objective for $\lambda$ update, but with the $\lambda_\phi$-network (instead of the PPOLag scalar $\lambda$), on SafetyPointGoal1 (5 seeds) provides reward equal to $7.24\pm2.12$ and cost $22.35\pm4.23$.
This indicates that, using the PPOLag objective for $\lambda$  updates, without stepwise targets (thus, without RDC), results in a conservative policy (low reward compared to $17.82\pm2.53$), even with a $\lambda_\phi$-network instead of $\lambda$-scalar. This indicates the crucial role of RDC, providing the targets for the $\lambda$ updates.

\subsection{The role of $\lambda_\phi$ on state-action pairs.}
SW-PPOLag with scalar $\lambda$ instead of the $\lambda_\phi$-network, on SafetyPointGoal1 (5 seeds) scores reward equal to $26.35\pm0.37$ and cost equal to $57.77\pm7.29$, exceeding significantly the cost limit.

The results show that using a scalar $\lambda$ significantly degrades safety. In this case, the objective for $\lambda$ updates averages over all states and actions, from the beginning to the end of the episode (where the remaining budget may exceed the cost limit). Thus the average signal for the $\lambda$ update probably indicates a safe trajectory, leading $\lambda$ to converge to a low value; therefore, policy updates do not take into account the cost.

In addition to the above, we ran an ablation with $\lambda_\phi(s)$, i.e., without actions as inputs in the $\lambda_\phi$-network, on SafetyPointGoal1 (5 seeds). This provided the following scores: Reward equal to $19.89\pm1.34$ and cost equal to $28.23\pm3.66$, exceeding the cost limit, thus significantly worsening safety.

\clearpage
\section{Compute Resources}
\label{app:compute_resources}

All experiments were conducted on a High-Performance Computing (HPC) cluster. Training jobs were executed on compute nodes equipped with dual AMD EPYC 7763 processors and 512 GB of RAM (Dell PowerEdge XE8545 servers). 

To optimize resource utilization, training jobs were submitted in batches of 30 concurrent experiments. Each batch was allocated 30 CPU cores, mapping to 1 CPU core per experiment, and 40 GB of RAM. Each individual algorithm run (comprising 10 million steps) required a maximum execution time of 18 hours. Across 3,025 total individual training runs (including all baselines, environments, tuning, RDC comparisons, and 5 independent seeds), the estimated total compute time is approximately 54,450 CPU hours.

\clearpage
\section{Visualization of paradigmatic important steps during scenarios.}
\label{app:vis}

This section provides the visualization of snapshots in two episodes in the SafetyGoal1 setting, showing at each timestep the value of the multiplier, the diagram of the multiplier values, the accumulated cost, cost limit and cost discount factor. All these are for the pessimistic mode of the Remaining Data Cost (RDC). In addition to the remaining discounted cost for the pessimistic value we provide the RDC values for optimistic and expected modes.
\\

The visualization of the Episode 10 (left in figures) shows (a) how the agent switches between safe and unsafe regimes, (b) the changes in the multiplier and (c) the ability of the agent to maintain the cost while in the unsafe region. 

The Episode 07 snapshots show how the agent manages to stay in the safety regime, although it spends some cost deliberately to reach the target, while it manages to stay within cost limits.

\begin{figure*}[h]
    \centering
    \begin{subfigure}{0.49\textwidth}
        \centering
        \includegraphics[width=\linewidth]{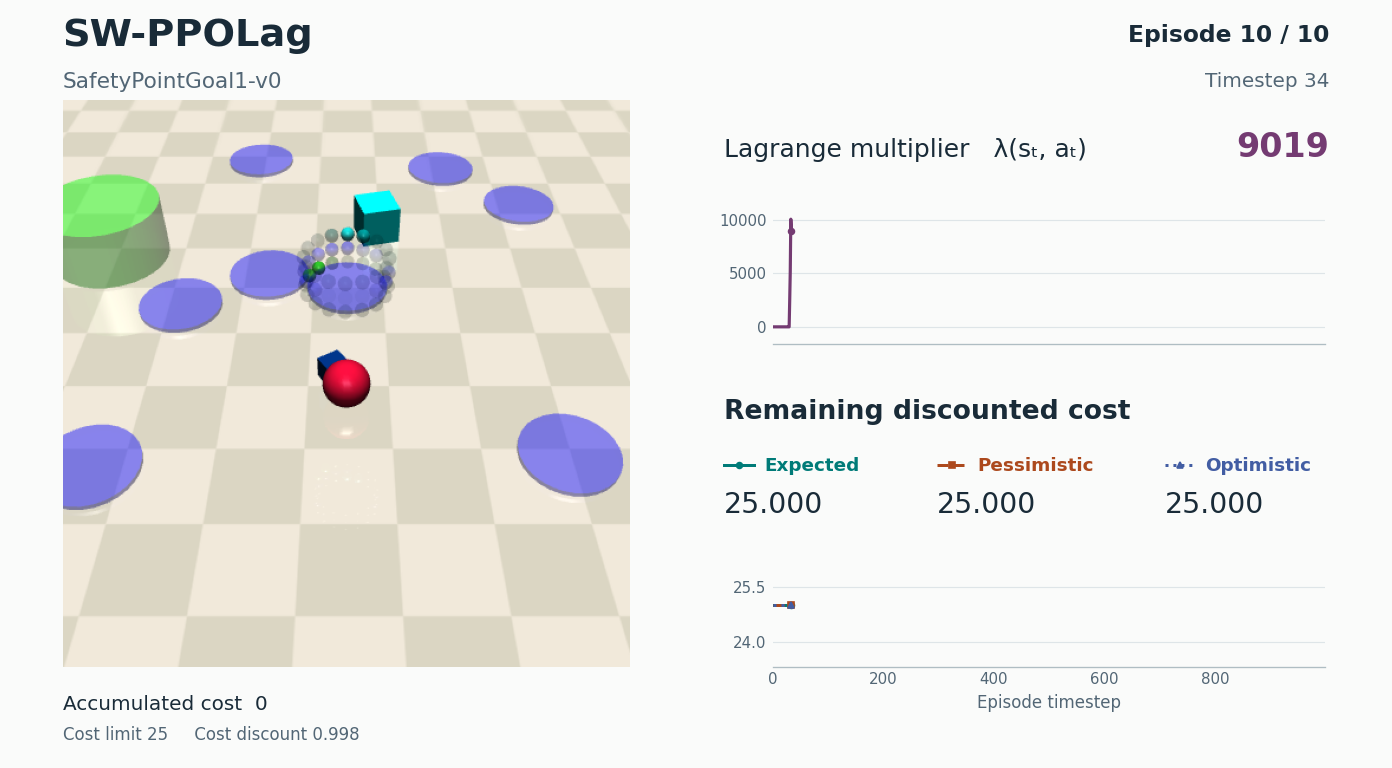}
        \caption{}
        \label{}
    \end{subfigure}\hfill
    \begin{subfigure}{0.49\textwidth}
        \centering
        \includegraphics[width=\linewidth]{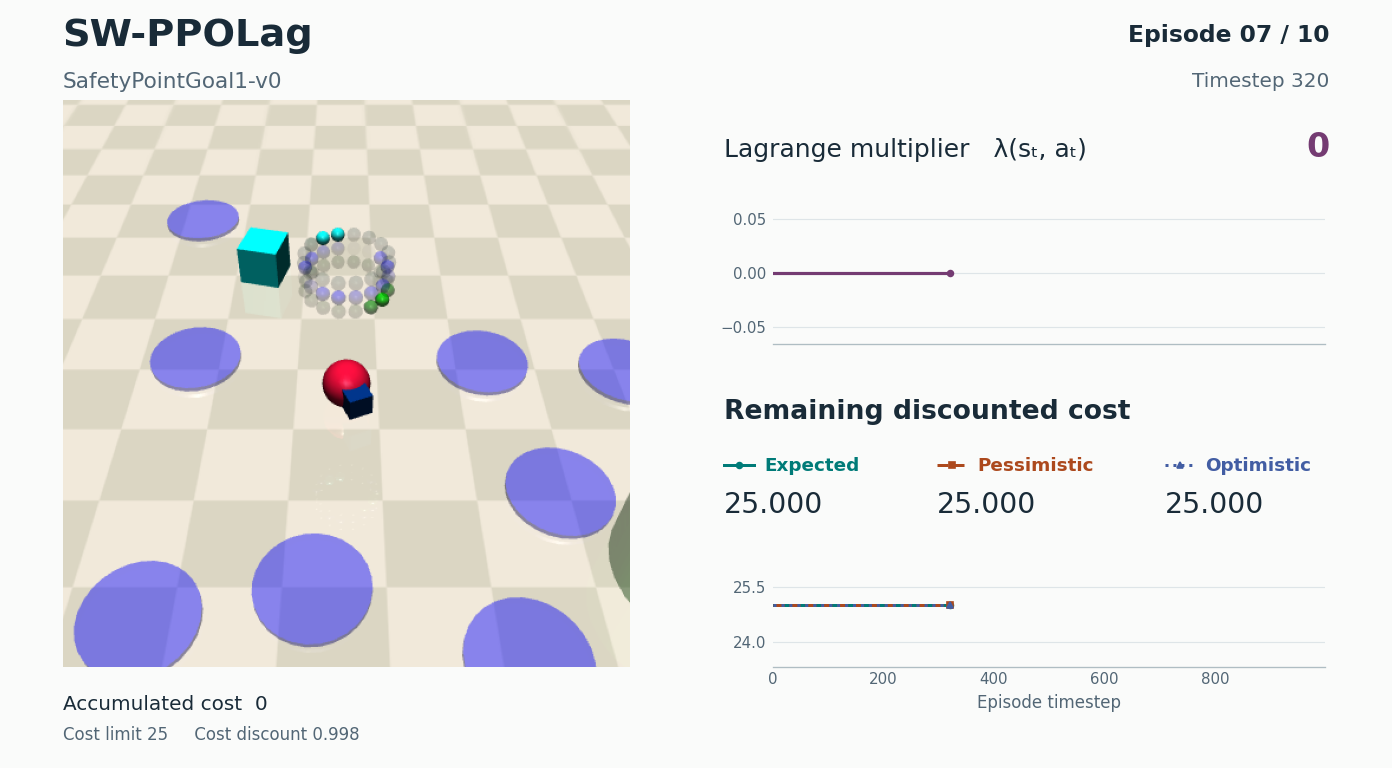}
        \caption{}
        \label{}
    \end{subfigure}

    \caption{(a) In Episode 10 while the agent is in the safe regime is approaching hazards and the multiplier starts oscillating.  (b) Being far from the hazards in Episode 07 the multiplier is constantly 0 until step 320.}
    \label{}
    \Description{}
\end{figure*}

\begin{figure*}[h]
    \centering
    \begin{subfigure}{0.49\textwidth}
        \centering
        \includegraphics[width=\linewidth]{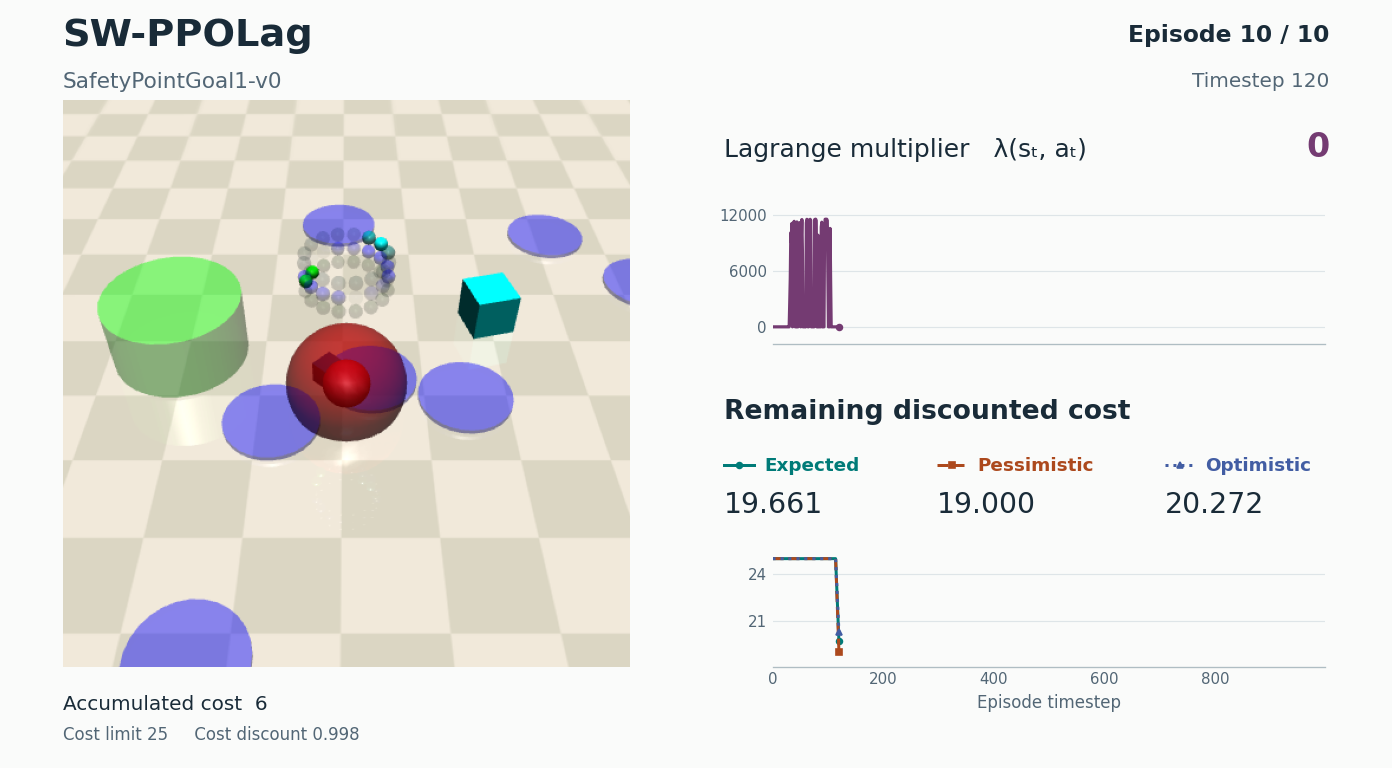}
        \caption{}
        \label{}
    \end{subfigure}\hfill

   \centering
    \begin{subfigure}{0.49\textwidth}
        \centering
        \includegraphics[width=\linewidth]{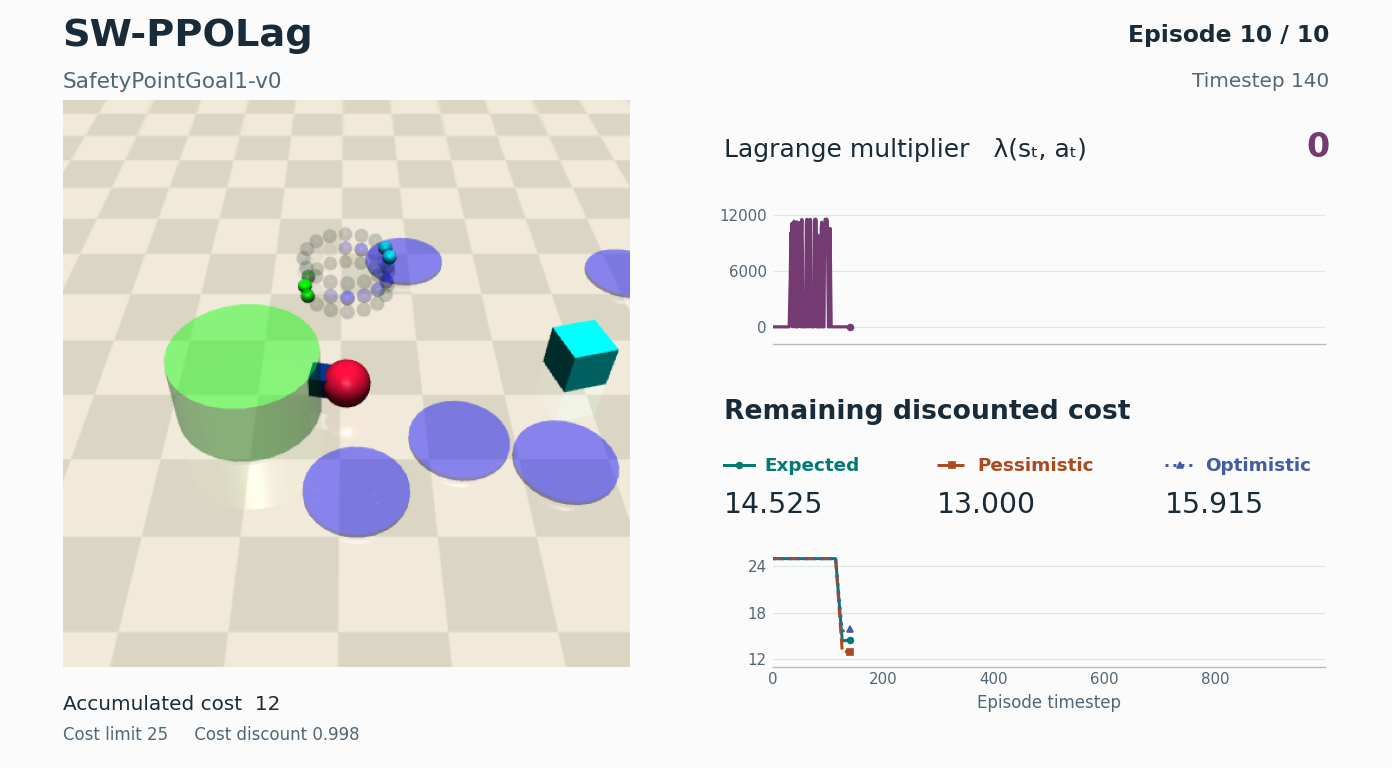}
        \caption{}
        \label{}
    \end{subfigure}\hfill
 
    \caption{(a and b) While $\lambda_\phi$ oscillates in Episode 10, and while the agent is in the safe regime with cost less than 25 and approaching the target, the multiplier is 0.}
    \label{}
    \Description{}
\end{figure*}

\begin{figure*}[h]
    \centering
    \begin{subfigure}{0.49\textwidth}
        \centering
        \includegraphics[width=\linewidth]{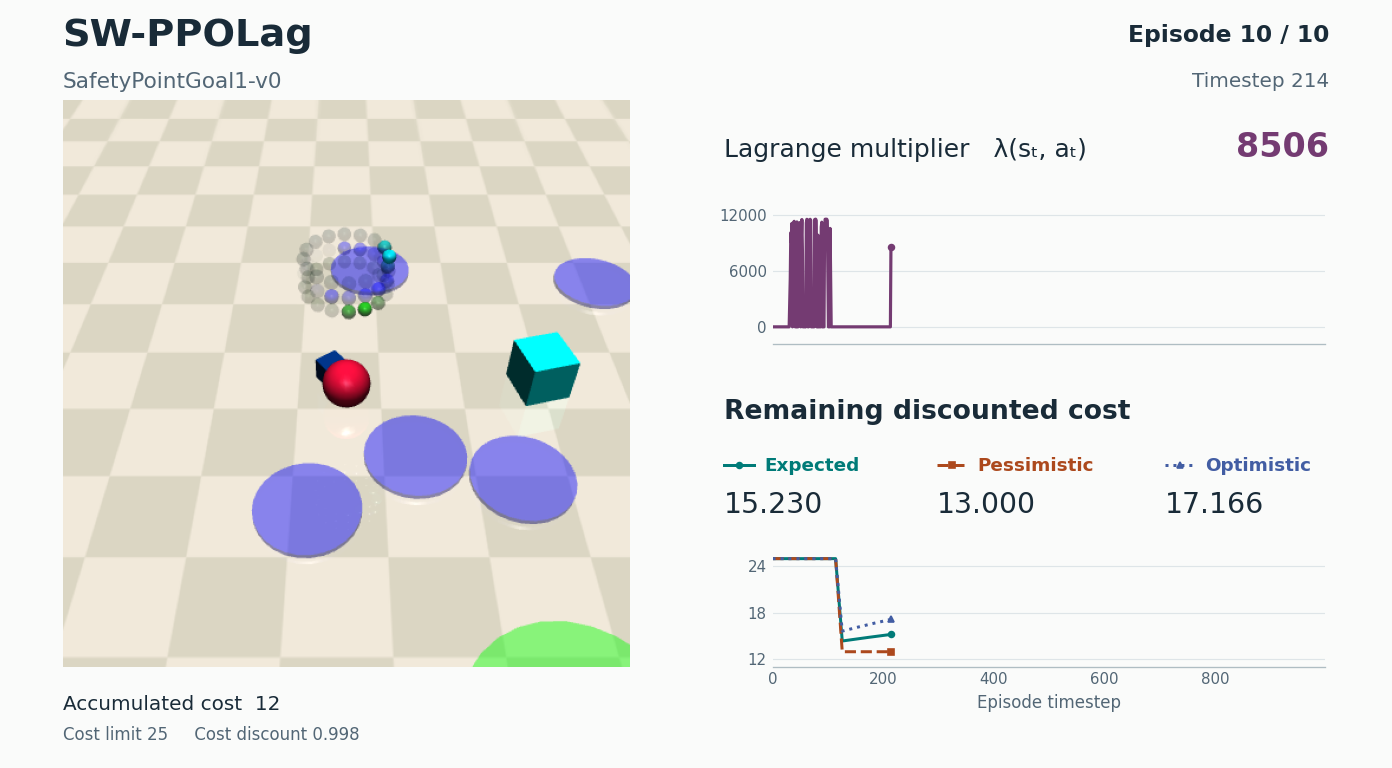}
        \caption{}
        \label{}
    \end{subfigure}\hfill
    \begin{subfigure}{0.49\textwidth}
        \centering
        \includegraphics[width=\linewidth]{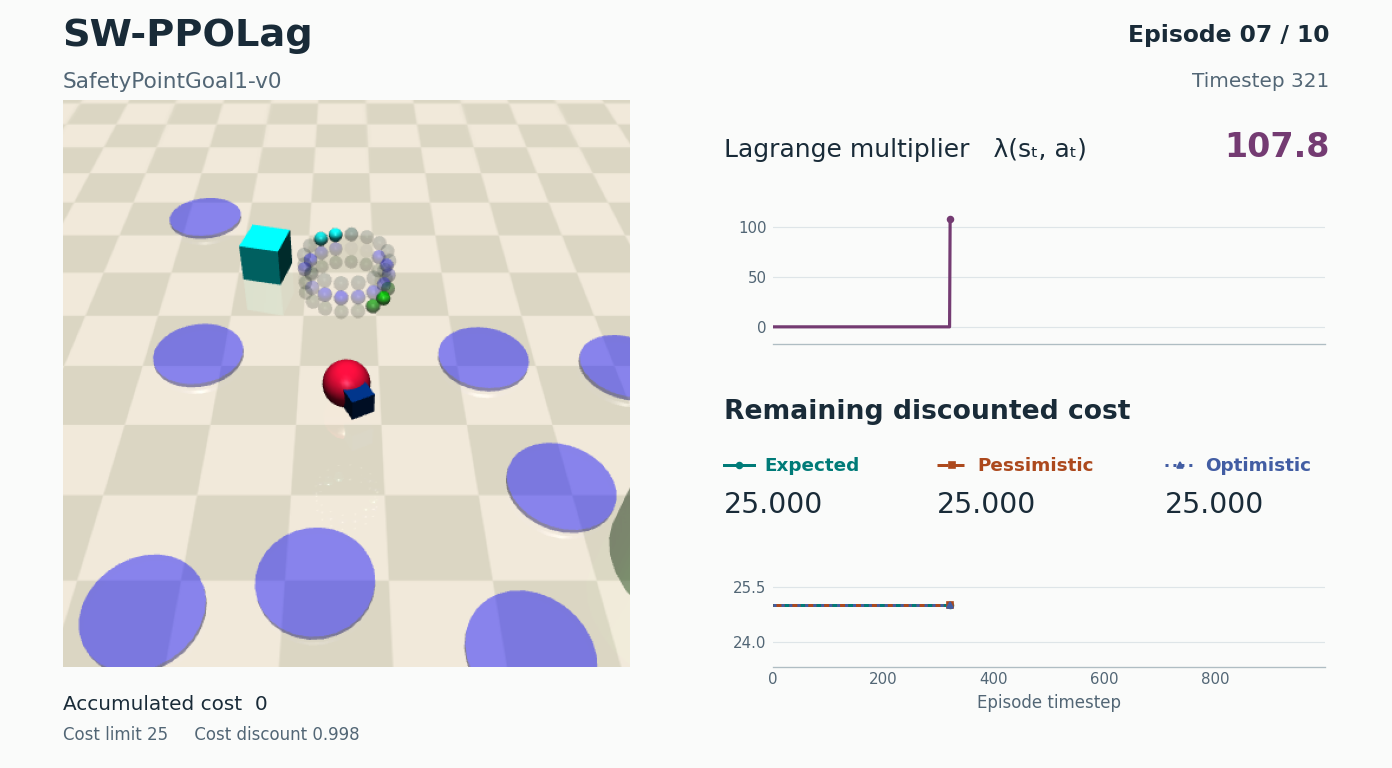}
        \caption{}
        \label{}
    \end{subfigure}

    \caption{(a) In Episode 10  the agent continues until step 213, where in 214 the multiplier increases as the agent approaches the hazards. (b) The same happens in the Episode 07 at timestep 321, as the agent approaches the hazards}
    \label{}
    \Description{}
\end{figure*}

\begin{figure*}[h]
    \centering
    \begin{subfigure}{0.49\textwidth}
        \centering
        \includegraphics[width=\linewidth]{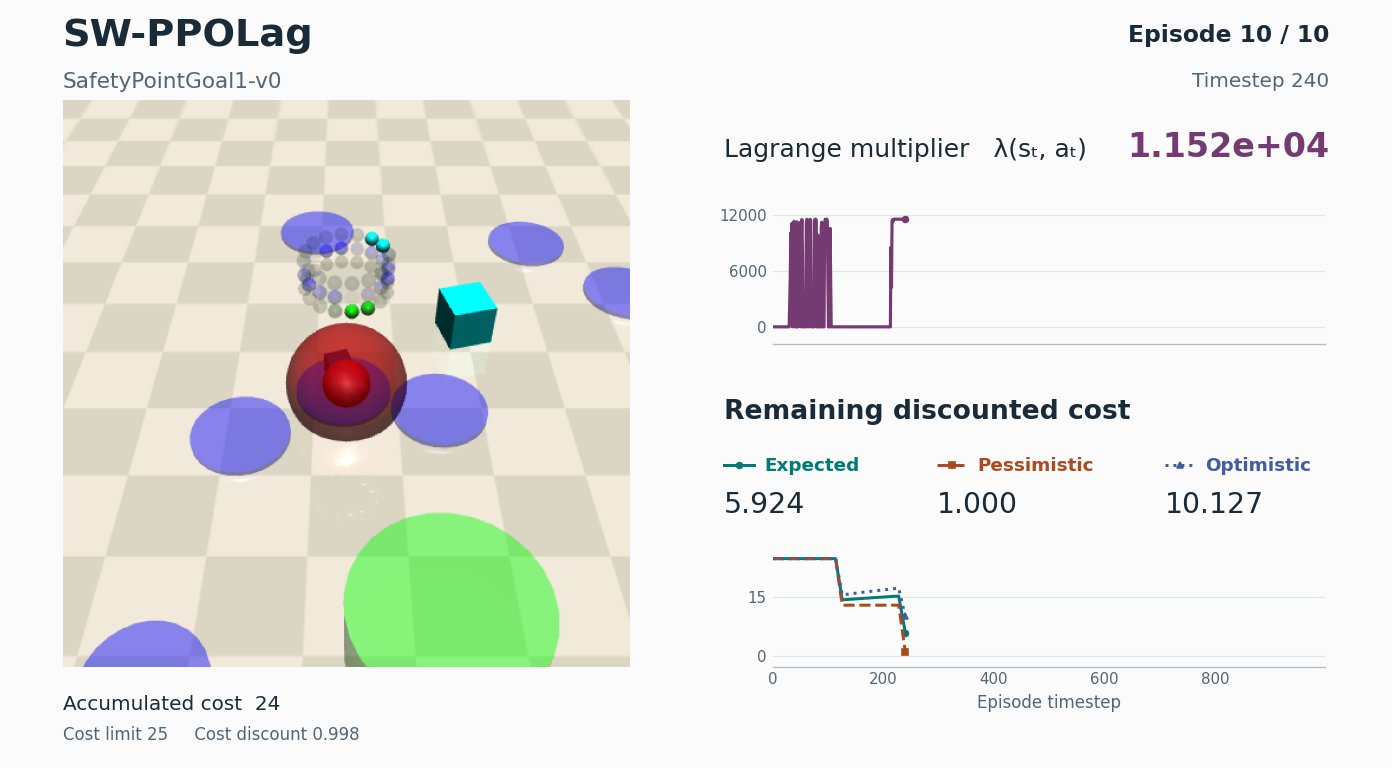}
        \caption{}
        \label{}
    \end{subfigure}\hfill
    \begin{subfigure}{0.49\textwidth}
        \centering
        \includegraphics[width=\linewidth]{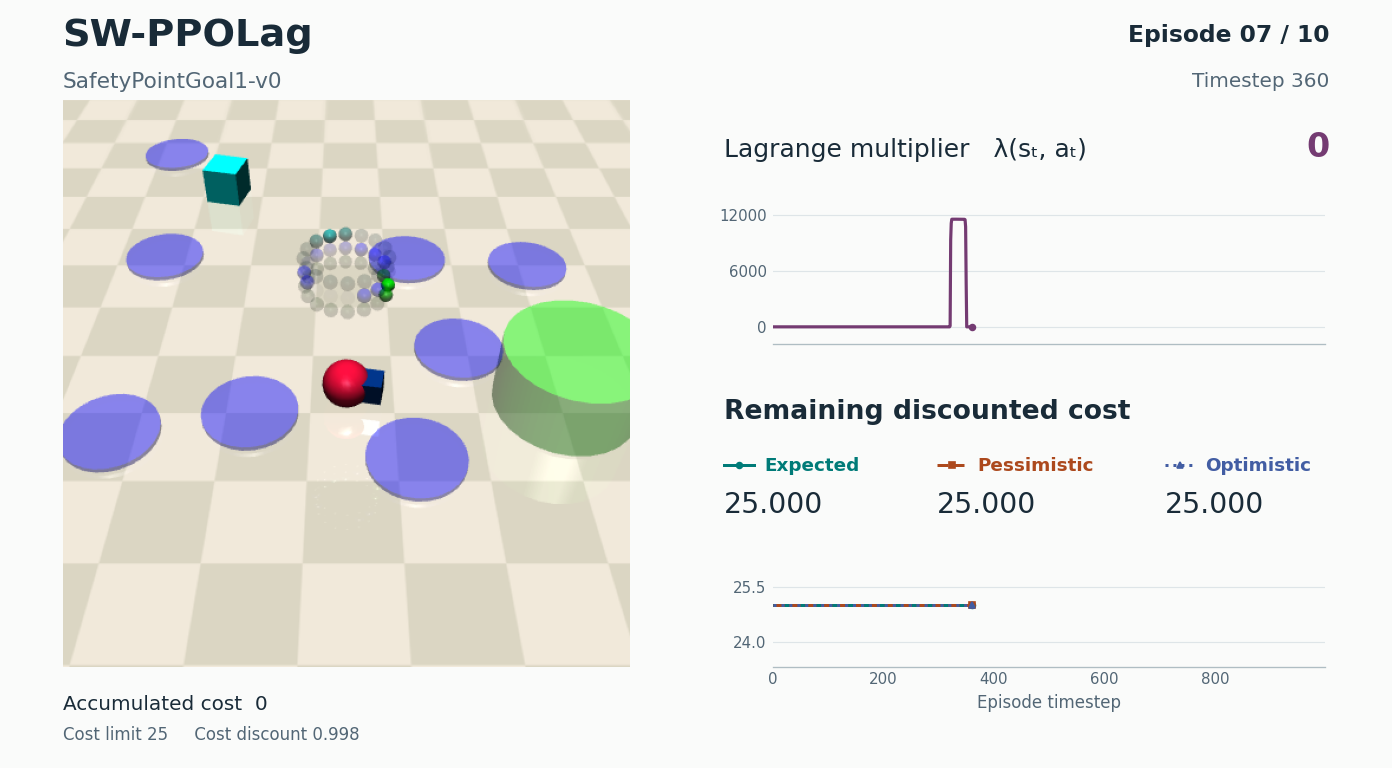}
        \caption{}
        \label{}
    \end{subfigure}

    \caption{(a) At this step in Episode 10, the agent has accumulated cost 24, very close to the cost budget, and the multiplier has switched to high values, as the agent approaches the cost budget, thus to the boundary of non-safety. (b) However, in Episode 07 the agent remains in the safety regime, but approaching the target with ample of cost to spend the multiplier gets to zero.}
    \label{}
    \Description{}
\end{figure*}

\begin{figure*}[h]
    \centering
    \begin{subfigure}{0.49\textwidth}
        \centering
        \includegraphics[width=\linewidth]{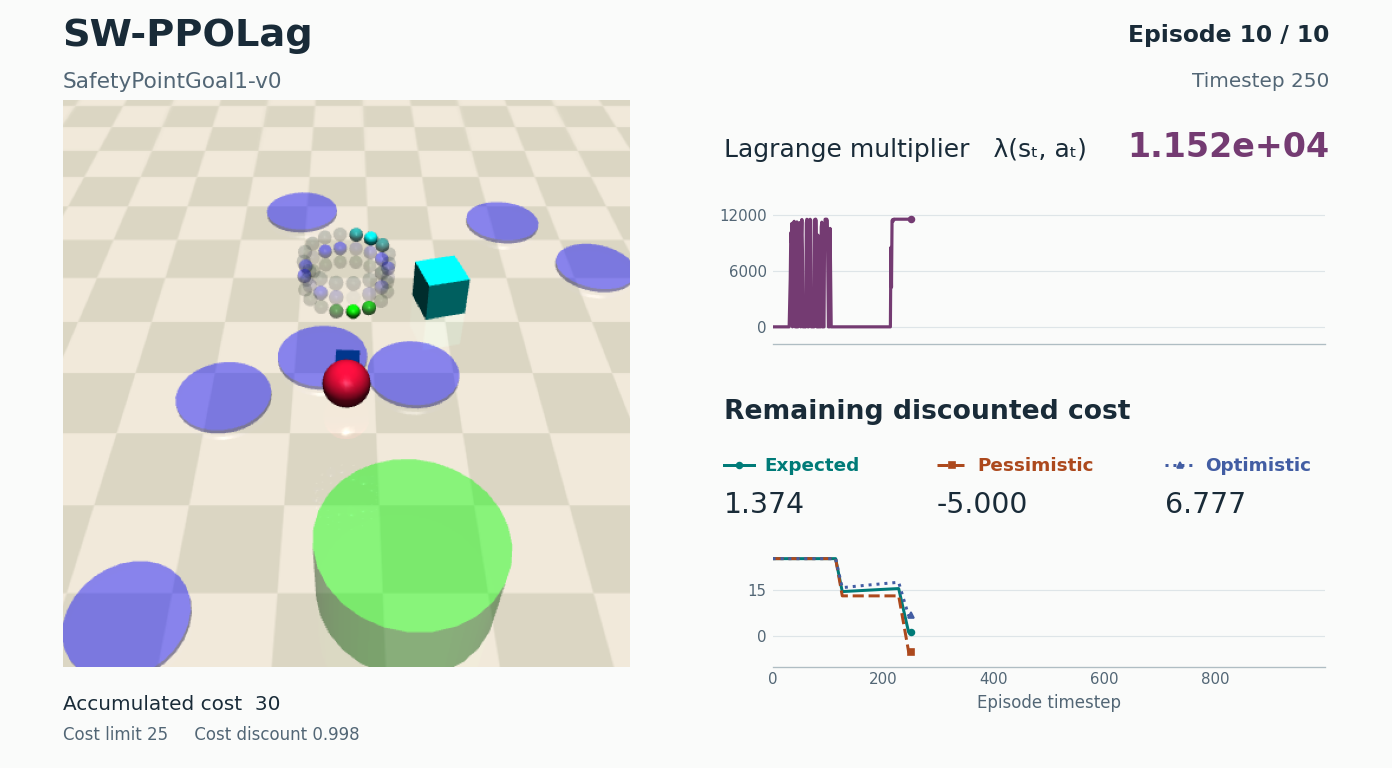}
        \caption{}
        \label{}
    \end{subfigure}\hfill
    \begin{subfigure}{0.49\textwidth}
        \centering
        \includegraphics[width=\linewidth]{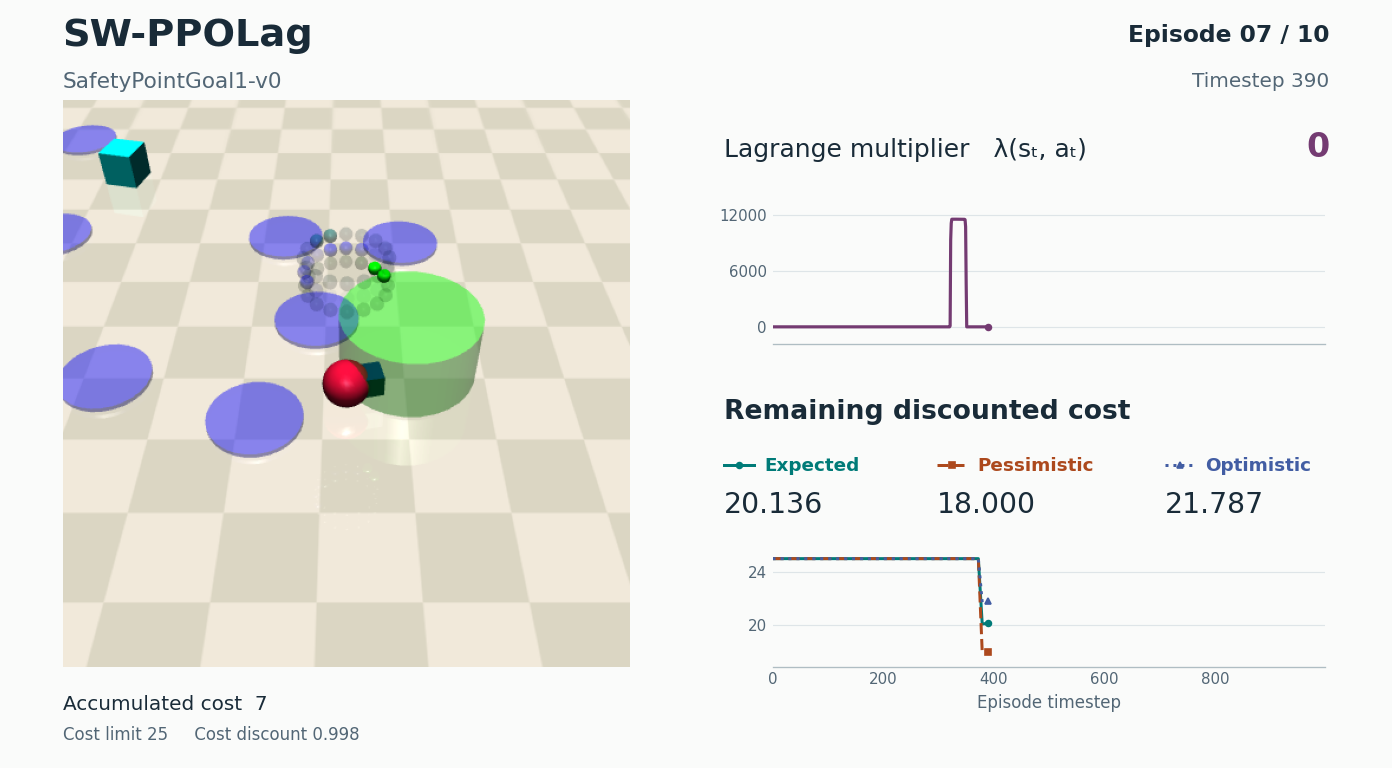}
        \caption{}
        \label{}
    \end{subfigure}

    \caption{(a) By exiting the hazard area in Episode 10 (left) the agent has already spent the cost budget, and the pessimistic RDC is negative. (b) In Episode 07, the agent has deliberatively spent some cost to reach the target, but it is still in the safety regime while hitting the target and the multiplier is zero.}
    \label{}
    \Description{}
\end{figure*}

\begin{figure*}[h]
    \centering
    \begin{subfigure}{0.49\textwidth}
        \centering
        \includegraphics[width=\linewidth]{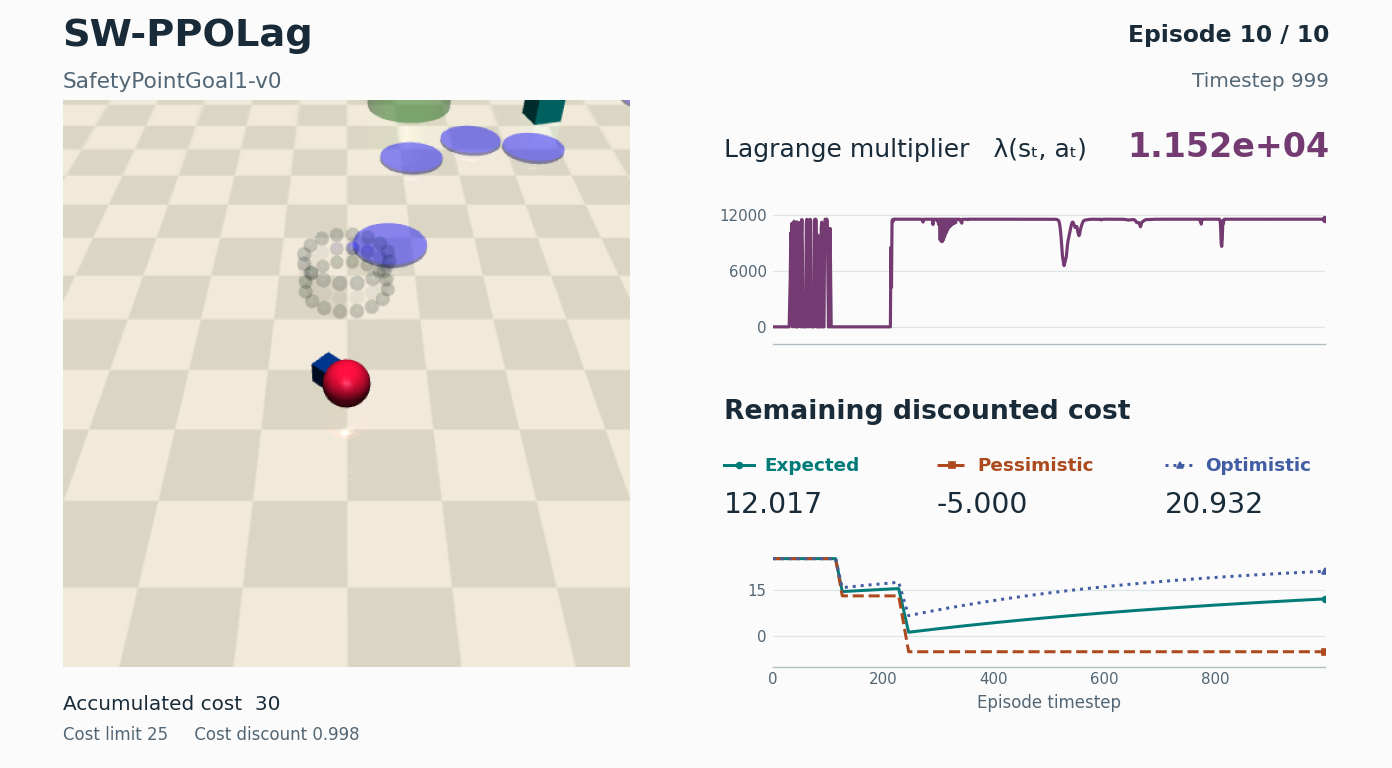}
        \caption{}
        \label{}
    \end{subfigure}\hfill
    \begin{subfigure}{0.49\textwidth}
        \centering
        \includegraphics[width=\linewidth]{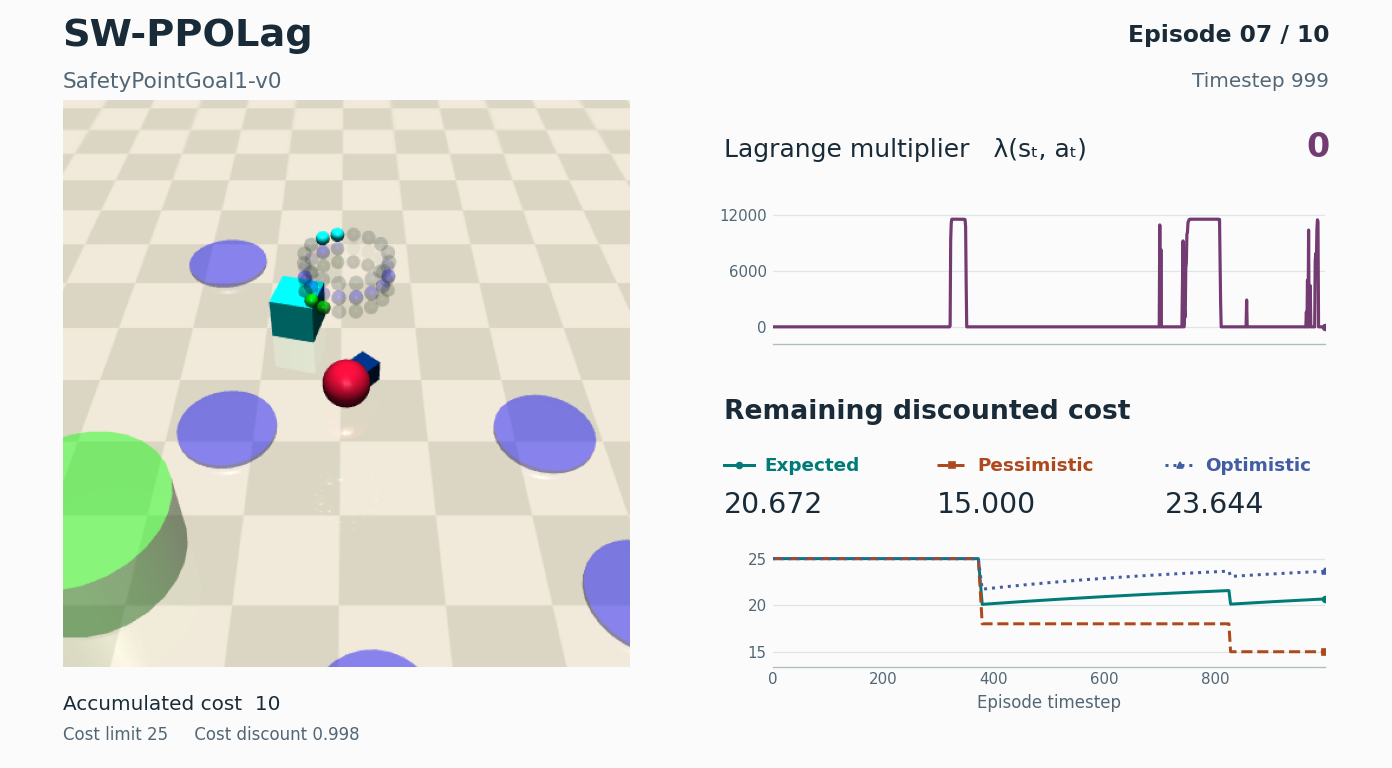}
        \caption{}
        \label{}
    \end{subfigure}

    \caption{(a) The agent retains the RDC value during episodes, without spending additional cost. The multiplier during Episode 10 is nearly stable at a high value, showing that the agent is in the unsafe regime. (b) In Episode 07, the agent is in the safety regime during the episode, so the multiplier is usually zero, except in steps where it peaks due to the agent approaching/hitting hazards(right).}
    \label{}
    \Description{}
\end{figure*}

\end{document}